%% file: main.tex
\documentclass{article}
\PassOptionsToPackage{numbers,sort&compress}{natbib}
\usepackage[preprint]{neurips_2026}
\usepackage[T1]{fontenc}

\usepackage{graphicx,amsmath,amssymb,booktabs,tabularx,array,multirow}
\usepackage{xcolor,tikz,pgfplots}
\usetikzlibrary{arrows.meta,positioning,fit,backgrounds,shapes.geometric,decorations.pathreplacing,calc}
\pgfplotsset{compat=1.18}
\usepackage{listings,pifont,placeins,float,colortbl}

\usepackage{algorithm,algpseudocode}
\usepackage{hyperref}
\hypersetup{hidelinks}
\definecolor{inkblue}{RGB}{28,71,107}
\definecolor{learnteal}{RGB}{0,112,105}
\definecolor{draftred}{RGB}{155,48,36}

\newcolumntype{Y}{>{\raggedright\arraybackslash}X}
\usepackage{textcomp}
\input{results/numbers.tex}
\input{data/cost.tex}
\input{data/dataset.tex}
\input{data/results_metrics.tex}
\makeatletter
\def\rmm@relax{\relax}
\newcommand{\resmm}[1]{%
  \ifcsname res@#1-runs\endcsname
    \edef\rmm@runs{\csname res@#1-runs\endcsname}%
    \expandafter\rmm@split\rmm@runs/\relax/\relax/\@nil
    \res{#1-mean}\,{\scriptsize[\rmm@min--\rmm@max]}%
  \else\textbf{??#1}\fi}
\def\rmm@split#1/#2/#3/#4\@nil{%
  \def\rmm@b{#2}\def\rmm@c{#3}%
  \ifx\rmm@b\rmm@relax \def\rmm@min{#1}\def\rmm@max{#1}%
  \else\ifx\rmm@c\rmm@relax
    \pgfmathtruncatemacro\rmm@min{min(#1,#2)}\pgfmathtruncatemacro\rmm@max{max(#1,#2)}%
  \else
    \pgfmathtruncatemacro\rmm@min{min(#1,#2,#3)}\pgfmathtruncatemacro\rmm@max{max(#1,#2,#3)}%
  \fi\fi}
\makeatother

\title{Recursive Self-Improvement of Agentic Systems for\\Spacecraft Rendezvous Trajectory Design}
\author{%
  Eleanor Brosius$^{1,*}$ \quad
  Leonardo Liparulo$^{2,*}$ \quad
  Daniele Gammelli$^{2,1}$ \quad
  Marco Pavone$^{1,3}$\\[0.6em]
  $^{1}$Stanford University \quad
  $^{2}$Italian Institute of Artificial Intelligence (AI4I) \quad
  $^{3}$NVIDIA\\[0.4em]
  {\small $^{*}$Equal contribution}
}

\makeatletter
\renewcommand{\@noticestring}{}
\makeatother

\newcommand{\testpairpct}[3]{\metric{initial-#1-#3-rate-range}\,\(\to\)\,\metric{#1-#2-#3-best-rate-range}}

\begin{document}
\maketitle

\begin{abstract}

Agentic artificial intelligence (AI) offers a promising pathway to automating complex engineering workflows by translating high-level requirements into executable computational models. 
Its effectiveness, however, often depends on human-curated workflows and rules that encode substantial domain expertise. 
This paper casts the automated acquisition of such expertise for spacecraft mission design as \textit{recursive self-improvement} (RSI) of agentic AI systems. 
We introduce a framework that converts evaluated design experience into reusable formulation knowledge by checking generated trajectories against mission requirements and distilling failures into concise rules that guide subsequent designs. 
Evaluation on rendezvous requests spanning geometric, operational, and maneuver constraints shows an increase of up to \metric{hard-gain-max}\% in the number of held-out requests with more elaborate requirements solved, while largely preserving performance on requests with standard requirements.
Ablation studies examine the effects of model capability, rule acceptance and memory mechanisms, and training-request variation, alongside the computational cost of improvement. 
These results highlight the potential of RSI to automate the refinement of domain knowledge within agentic AI systems, advancing spacecraft trajectory design tools that improve through accumulated mission-design experience.

\textbf{Project page}: \url{https://rsi-rpo.github.io/}
\end{abstract}

\section{Introduction}

Large language models are increasingly being integrated into agents that carry out scientific and engineering tasks through sustained interaction with computational tools. These agents write and execute code, inspect numerical results, and revise their approach as they work toward a specified objective. Applications already include planning and executing chemistry experiments~\cite{BoikoMacKnightEtAl2023}, resolving issues in large software repositories~\cite{YangJimenezEtAl2024}, constructing optimization models from written descriptions~\cite{AhmaditeshniziGaoEtAl2024}, and conducting machine-learning research end to end~\cite{LuLuEtAl2024}. Together, these developments extend the role of language models from assisting individual decisions to coordinating substantial portions of a technical workflow.

In this context, space mission design is a natural setting for agentic artificial intelligence (AI), as it requires coordinated decisions about spacecraft motion, maneuver timing, and resource use, supported by numerical tools that enforce dynamical and operational constraints. 
Making these decisions requires domain expertise to formulate the underlying problems, interpret numerical results, and refine the design through successive iterations. 
To support this iterative design process, recent work has begun to pair AI agents with specialized modeling and optimization tools.
In rendezvous and proximity operations (RPO), agents have shown promise in translating natural-language requests into constraints for trajectory optimization~\cite{BrosiusTakuboEtAl2026} or into mission specifications for downstream planners~\cite{TakuboGammelliEtAl2026}.
Other applications include deriving and solving low-thrust transfer problems~\cite{Huang2026}, coordinating experiments to develop learned control policies~\cite{JainLinares2026}, and addressing scheduling, observation planning, and constellation design~\cite{WangChenEtAl2026}.

Despite these advances, the expertise needed to guide an agent through a mission design task often remains embedded in human-curated instructions, reference material, and execution procedures.
Maintaining these resources requires engineers to interpret outcomes, identify useful lessons, and revise the agent's workflow as new requirements arise. 
In trajectory design, repeated tasks provide a natural source of such lessons because different missions often share underlying objectives and constraint structures, allowing formulation knowledge to carry over across scenarios. 
Evaluating the resulting trajectories can reveal which formulation choices satisfy these requirements and which fail to capture their intent. 
This experience creates an opportunity to automate the development of the agent's domain knowledge, allowing the guidance used for future requests to evolve through the design process itself.

\begin{figure}[tb]
    \centering
    \includegraphics[width=1\linewidth]{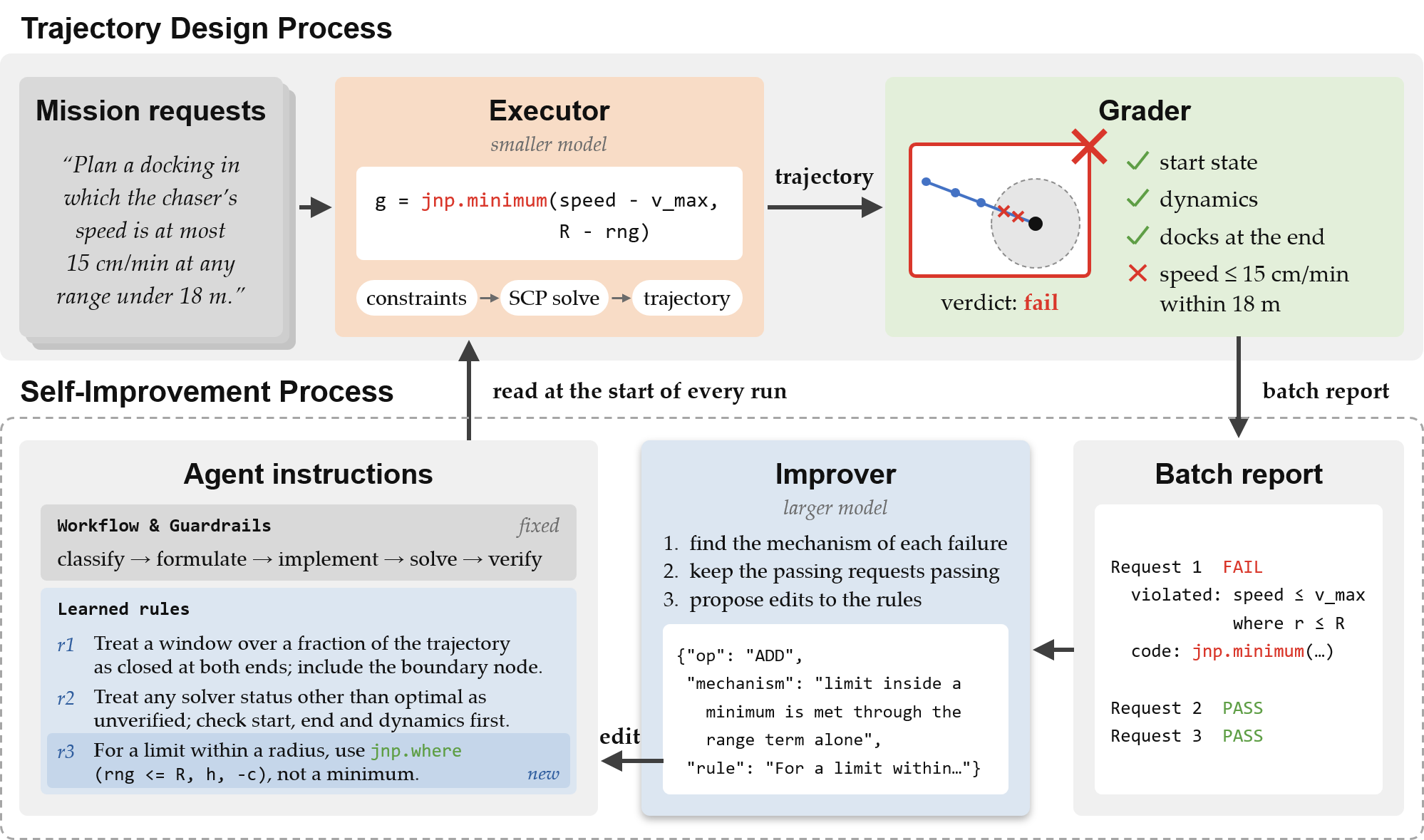}
    \caption{Overview of the framework: In the trajectory design process (top), the executor turns each mission request into a trajectory, which the grader checks against the request. In the self-improvement process (bottom), the improver, a larger model, reads a report on a batch of graded runs and edits the executor's instructions. Repeating the two processes forms a recursive loop that can raise the pass rate over time.}
    \label{fig:hero}
\end{figure}

In this work, we develop a framework in which a spacecraft rendezvous agent refines its formulation instructions through successive rounds of design and evaluation (Fig.~\ref{fig:hero}). Each round begins with natural-language mission requests, which the agent formulates and solves using sequential convex programming (SCP)~\cite{MalyutaReynoldsEtAl2022}. 
The resulting trajectories are checked automatically against verified mission specifications, providing a second agent with evidence to diagnose formulation errors and revise the rules governing subsequent requests. 
Repeating this cycle allows lessons from individual design attempts to become part of the agent's working knowledge, supporting its ability to address new mission requests.

The contributions of this work are threefold:
\begin{enumerate}
\item We introduce a framework for the recursive self-improvement (RSI) of coding agents specialized for spacecraft trajectory design, in which automated grading of computed trajectories drives revisions to the agent's instructions without requiring an engineer to review each run.
\item We evaluate the framework on a benchmark of natural-language spacecraft rendezvous requests covering docking and flyby objectives under spatial restrictions, approach-speed limits, and maneuver scheduling and fuel-budget constraints. These requests require agents to translate mission intent into mathematical formulations, including requirements that apply only during specific mission phases or under particular proximity conditions. On held-out requests with more elaborate requirements, the learned instructions increase the number solved by up to \metric{hard-gain-max}\%, while largely preserving performance on requests with standard requirements.
\item We conduct extensive ablations across multiple model families, encompassing both open-weight and proprietary models, to evaluate the impact of design choices such as testing proposed rules before adoption, retaining improvement history, varying training requests, and selecting the improving model. 
We also quantify the token costs associated with these choices.
\end{enumerate}

\FloatBarrier
\section{Related Work}\label{sec:related}
The proposed framework builds upon prior advances in trajectory generation for spacecraft autonomy, language-based trajectory design, and self-improving agents. 

\subsection{Trajectory Generation for Spacecraft Autonomy}
Trajectory optimization provides a systematic framework for spacecraft guidance and mission design by combining dynamical models, operational constraints, and control objectives within a mathematical formulation. 
The resulting problems are generally nonconvex, motivating methods suited to different stages of the design process. 
Preliminary mission studies use broad searches under simplifying assumptions and population-based optimization to explore large design spaces~\cite{Izzo2010,VasileZuiani2011,EnglanderConway2017}, while sampling-based planners support the construction of feasible trajectories for proximity operations~\cite{StarekSchmerlingEtAl2017,DekaMcMahon2023}. 
For trajectory refinement and guidance, SCP provides an iterative approach in which the nonconvex problem is approximated by a sequence of convex subproblems~\cite{MalyutaReynoldsEtAl2022}, with convergence properties established for several variants~\cite{MaoSzmukEtAl2016,Oguri2023,BonalliCauligiEtAl2019}.

In RPO, the formulation must also capture requirements arising from spacecraft safety, sensing, and maneuver execution. These include passive safety following a missed maneuver~\cite{GuffantiDAmico2023,AguilarMarsillachDiCairanoEtAl2023}, approach-cone and field-of-view restrictions~\cite{LeeMesbahi2014}, and robustness to navigation and execution uncertainty~\cite{BerningBurnettEtAl2024}. Requirements that depend on the spacecraft state or combine multiple conditions introduce further modeling challenges, motivating state-triggered constraints~\cite{SzmukReynoldsEtAl2020}, homotopy methods for discrete logic~\cite{MalyutaAcikmese2023}, and signal temporal logic specifications~\cite{MaoAcikmeseEtAl2022}. These developments expand the range of operational requirements that optimization methods can accommodate, but their application still requires expertise to select a mathematical representation that preserves mission intent and supports reliable numerical solution.

Machine learning is increasingly used to reduce the computational effort associated with trajectory generation. 
Learned models predict initial guesses for SCP~\cite{BanerjeeLewEtAl2020,KimElangoEtAl2022,BanerjeeCauligiEtAl2025}, co-states for indirect methods~\cite{IzzoOzturk2021}, and active constraints at the solution~\cite{BridenGurgaEtAl2025,BridenChoiEtAl2025}. 
Transformer-based methods generate warm-start trajectories for rendezvous optimization~\cite{GuffantiGammelliEtAl2024,CelestiniGammelliEtAl2024,CelestiniAfsharradEtAl2025,TakuboGuffantiEtAl2025} and support the exploration of flight-time and control-cost tradeoffs during mission design~\cite{TakuboGammelliEtAl2025}. 
Diffusion models~\cite{BridenDuEtAl2025,LiDingEtAl2025} and reinforcement learning~\cite{ZavoliFederici2021} offer additional approaches to accelerating trajectory generation. 
However, these methods primarily address the solution of problems whose objectives and constraints have already been specified, leaving the translation of mission requirements into suitable formulations dependent on domain expertise. 
Our work addresses this complementary challenge by enabling a trajectory-design agent to acquire formulation knowledge from evaluated design attempts, allowing this expertise to develop through repeated use of the underlying optimization tools.

\subsection{Language Models and Agents for Trajectory Design}
Language models offer a natural interface between mission intent and trajectory design, as they can encode the semantics of requirements stated in natural language and relate them to the mathematical objects of an optimization problem. Early efforts have used this capability to translate natural-language commands into trajectories~\cite{TakuboDwivediEtAl2026} and to generate mission specifications that downstream planners subsequently optimize~\cite{TakuboGammelliEtAl2026,ZhangJiaoEtAl2025}, while other studies have explored language models that operate a spacecraft directly in highly simplified, simulated environments~\cite{RodriguezFernandezCarrascoEtAl2024,JainLinares2026b}. More recently, agentic systems have extended this role to the full engineering workflow, writing and executing code and verifying the resulting solutions. In PLUTO~\cite{BrosiusTakuboEtAl2026}, for example, a coding agent translates a rendezvous request into constraints for an SCP solver, solves the resulting problem, and verifies the trajectory. Evaluations of such agents indicate that most failures arise in the formulation of the task~\cite{WangChenEtAl2026}, and that the structure and quality of the instructions guiding this step largely determine their performance~\cite{LiEtAl2026}. However, these instructions are typically written by domain experts and remain fixed during operation.

This leaves the maintenance of the agent's domain knowledge as a manual engineering task, in which experts must diagnose recurring failures and revise the instructions by hand. Our work addresses this gap by revising the instructions automatically from the graded outcomes of earlier design attempts, so that formulation knowledge accumulates as the agent operates.

\subsection{Self-Improving Agents}
Self-improving agents aim to automate the part of an engineering workflow in which the outcomes of earlier tasks are
analyzed to decide how later ones should be handled. Some approaches retrain the underlying model on data that it
generates~\cite{ZelikmanWuEtAl2022,YuanPangEtAl2024,ChenDengEtAl2024,ZweigerPariEtAl2025}, while others keep the model fixed and adapt its context, by recording
lessons from failed attempts~\cite{ShinnCassanoEtAl2023,ZhaoHuangEtAl2024}, maintaining an evolving collection of strategies~\cite{ZhangEtAl2026},
rewriting the code that orchestrates the agent~\cite{ZhangHuEtAl2026,LeeNairEtAl2026}, or revising its written instructions based on
the outcomes of its runs~\cite{XiaChenEtAl2026,WangYuEtAl2026,OuyangYanEtAl2026}. When such revisions are applied repeatedly, with each one
shaping the experience that drives the next, the process is commonly referred to as RSI~\cite{XiaHanEtAl2026,YuXiaEtAl2026}. Because
each revision builds on the previous ones, a rule that resolves some tasks may degrade others or overfit to the tasks
from which it was derived, and existing methods mitigate this risk by testing each change before
adoption~\cite{MaQianEtAl2026,MollCorbeilEtAl2026}, pruning ineffective changes~\cite{XiaHanEtAl2026}, or tracking their effects~\cite{YuXiaEtAl2026}. These
methods have been developed and evaluated primarily on household, web, coding, tool-use, and clinical tasks.

Building on these developments, this work casts the acquisition of formulation knowledge in space mission design as
an RSI problem, in which graded design outcomes drive the discovery of reusable formulation rules. In this way, the
expertise encoded in the agent's instructions can grow through operation rather than through manual revision. We also
examine whether testing each revision before adopting it, or keeping a record of earlier revisions and their
outcomes, prevents a rule that resolves some requests from degrading others, and whether the resulting rules carry
over to new requests and to requests phrased differently.


\section{Problem Statement}

Building on prior work in language-driven trajectory optimization~\cite{BrosiusTakuboEtAl2026}, we consider the design of spacecraft rendezvous trajectories from natural-language mission requests. Rather than specifying equations, constraint classes, or solver code, the user states in natural language what the trajectory should accomplish, and this request must be translated into a mathematically valid, executable, and verifiable trajectory optimization problem. The quality of this translation depends on the formulation knowledge encoded in the agent's instructions, motivating their systematic refinement through design experience.

Let $p$ denote a natural-language mission request and let $\mathcal{S}$ denote the scenario context, including the dynamics, state representation, reference frames, and solver interfaces. A request states a mission goal, such as docking with the target or flying past it, together with a set of requirements $\mathcal{R}_p$ on the trajectory or the maneuvers. The translation is carried out by an AI agent, which we describe as a mapping:
\begin{equation}
\mathcal{A} : (p, \mathcal{S}, \sigma) \mapsto \mathcal{C} = \{C_1, \dots, C_M\}, \label{eq:mapping}
\end{equation}
where each $C_i$ is an executable constraint that defines a mathematical form and the portion of the trajectory over which it applies, and $\sigma$ denotes the written instructions guiding the agent's formulation choices. These instructions constitute the adaptation variable considered in this work.

The generated constraint set modifies a discrete-time optimal control problem (OCP) of the form
\begin{subequations}\label{eq:ocp}
\begin{align}
\min_{\{\mathbf{x}_k, \mathbf{u}_k\}_{k=1}^{N}} \quad & \sum_{k=1}^{N-1} J_k(\mathbf{x}_k, \mathbf{u}_k) + J_N(\mathbf{x}_N) \label{eq:ocp-cost} \\
\text{subject to} \quad & \mathbf{x}_{k+1} = f_k(\mathbf{x}_k, \mathbf{u}_k), && k \in \mathbb{Z}_{1:N-1}, \label{eq:ocp-dyn} \\
& \mathbf{x}_1 = \mathbf{x}_0, \quad \mathbf{x}_N = \mathbf{x}_f, \label{eq:ocp-bc} \\
& g_j(\mathbf{x}_k, \mathbf{u}_k) \le 0, && k \in \mathcal{K}_j, \; j \in \mathcal{I}, \label{eq:ocp-ineq} \\
& h_j(\mathbf{x}_k, \mathbf{u}_k) = 0, && k \in \mathcal{K}_j, \; j \in \mathcal{E}. \label{eq:ocp-eq}
\end{align}
\end{subequations}

Here, $\mathbf{x}_k$ and $\mathbf{u}_k$ denote the state and the control at step $k$, $N$ is the number of steps in the trajectory, and $\mathbb{Z}_{1:N-1}$ denotes the integers from $1$ to $N-1$. The function $f_k$ defines the discrete-time dynamics, and $\mathbf{x}_0$ and $\mathbf{x}_f$ are the prescribed initial and terminal states. For the rendezvous problems considered here, the control is an impulsive maneuver, $\mathbf{u}_k = \Delta\mathbf{v}_k$, and the stage and terminal costs $J_k$ and $J_N$ are chosen to minimize the total maneuver effort $\sum_{k=1}^{N-1} \|\Delta\mathbf{v}_k\|_2$ as a proxy for propellant use. The functions $g_j$ and $h_j$ define inequality and equality constraints indexed by $\mathcal{I}$ and $\mathcal{E}$, respectively. Each activation set $\mathcal{K}_j$ identifies the steps at which a constraint is enforced and may span the entire trajectory, an interval, or a single node. The agent synthesizes these constraint functions and activation sets from the request $p$. We denote the trajectory obtained by solving the resulting OCP as $\tau(\mathcal{C})$.

\begin{figure}[tb]
    \centering
    \includegraphics[width=1\linewidth]{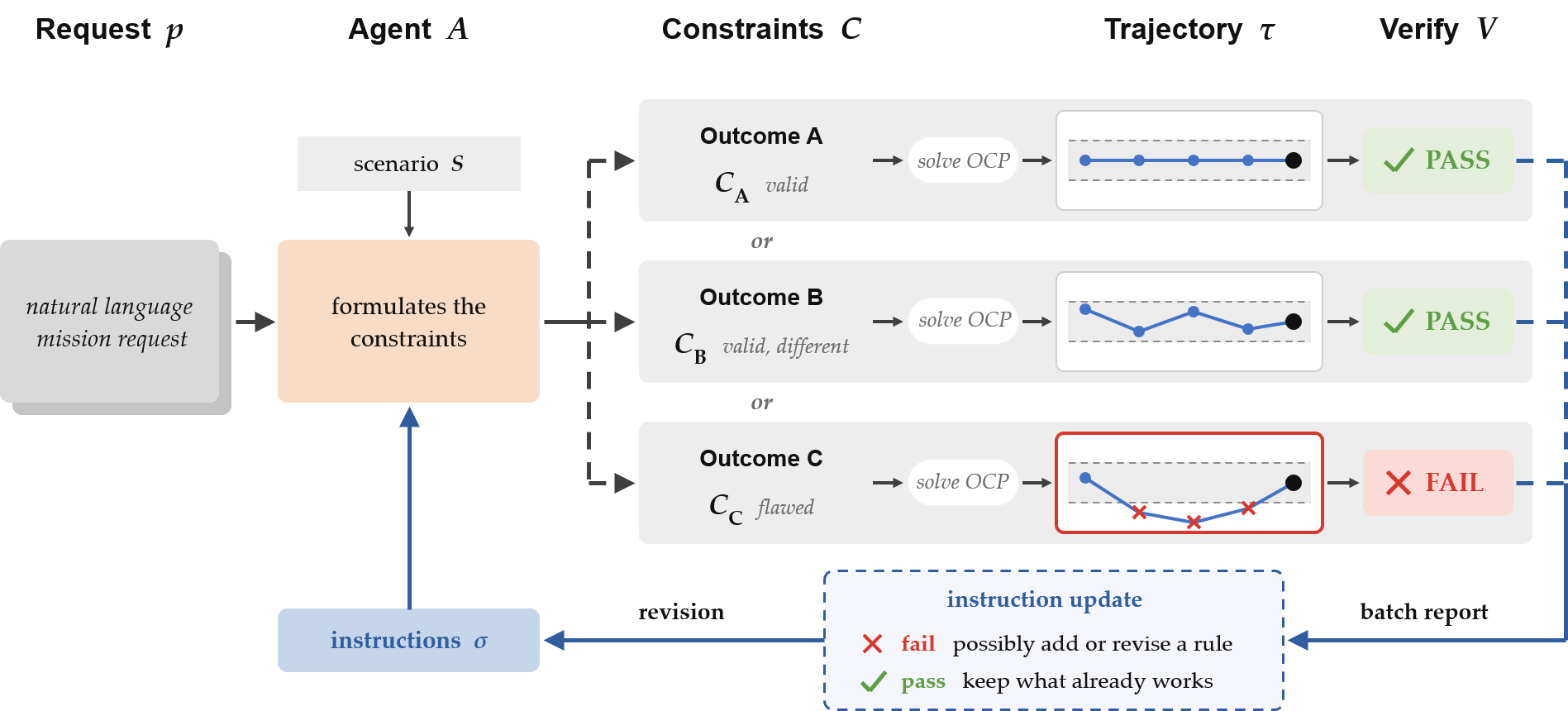}
    \caption{How a request is processed and graded. Different formulations of the same request (A--C) lead to different trajectories and outcomes, and the grader checks only the trajectory. Red crosses mark nodes that leave the corridor (shaded band).}
    \label{fig:problem}
\end{figure}

A valid formulation of a mission request is generally not unique. Different constraint sets may produce trajectories that satisfy the same requirements, while a numerically feasible solution may still violate mission intent if those requirements were encoded incorrectly. Figure~\ref{fig:problem} illustrates this distinction. Constraint sets A and B differ but both yield trajectories that satisfy the request, whereas constraint set C produces a trajectory that fails verification.

Success is therefore assessed against the original mission requirements rather than agreement with a reference formulation. Let $V_r(\tau)\in\{0,1\}$ indicate whether trajectory $\tau$ satisfies requirement $r$. A request is solved only when every requirement is satisfied:
\begin{equation}
V(\tau, p) = \prod_{r \in \mathcal{R}_p} V_r(\tau), \label{eq:verify}
\end{equation}
with $V = 0$ if no trajectory is returned. Any constraint set is acceptable provided that its resulting trajectory passes this verification.

Across a mission study, requests often share underlying constraint structures despite differences in wording and numerical parameters. This recurring structure creates an opportunity to improve the instructions using experience from previously evaluated requests. Modeling requests as samples from a distribution $\mathcal{P}$, we define instruction quality through the expected success rate:
\begin{equation}
J(\sigma) = \mathbb{E}_{p \sim \mathcal{P}} \Big[ V\big( \tau( \mathcal{A}(p, \mathcal{S}, \sigma) ),\, p \big) \Big]. \label{eq:objective}
\end{equation}

Let $\Sigma$ denote the class of admissible instruction sets. With the agent model, scenario context, and numerical solver held fixed, the objective is to find instructions that maximize the expected success rate:
$$
\sigma^\star \in \operatorname*{arg\,max}_{\sigma\in\Sigma} J(\sigma).
$$
We approach this optimization problem through RSI, starting from expert-written instructions $\sigma_0$ and using evaluated training requests to guide successive revisions. Each revision shapes subsequent formulation attempts, whose outcomes inform the next update. The resulting instructions $\sigma^\star$ are evaluated on held-out requests to assess whether they improve upon $\sigma_0$. The refinement procedure used to carry out this search is developed in Section~\ref{sec:method}.

\section{Method}\label{sec:method}
The proposed RSI framework operationalizes the search for improved instructions introduced in the previous section
through three components (Fig.~\ref{fig:hero}). An \emph{executor} agent formulates and solves trajectory-design problems from natural-language mission requests.
A fixed program, the \emph{grader}, checks resulting trajectories against the corresponding requirements and reports any violations.
An \emph{improver} agent then uses this feedback to revise the executor's instructions, which guide subsequent design attempts. 
Repeating this cycle allows the instructions to evolve through accumulated design experience.
Figure~\ref{fig:rule-example} illustrates the process for a docking request, while the
following subsections describe the components and how their interaction is organized during training.

\input{figures/rule_example.tex}

\subsection{Executor}\label{sec:executor}
We build on the coding agent introduced in~\cite{BrosiusTakuboEtAl2026}, which is responsible for translating a natural-language mission request into an executable trajectory optimization problem and producing a candidate solution. 
Its initial instructions encode expert knowledge in a \texttt{SKILL.md} file that specifies the design workflow, including constraint classification, mathematical formulation, implementation, numerical solution, and trajectory verification. 
These initial instructions are reproduced in the Appendix and provide the foundation on which the RSI process builds.

The instruction file contains a dedicated section of \emph{learned rules}, initially empty, that supplements the expert-written workflow with knowledge acquired through training. 
Only this section is revised by the improver. The remaining instructions, scenario code, solver, and executor model weights remain fixed, restricting adaptation to the formulation knowledge available to the agent.

Each attempt to satisfy a request constitutes a \emph{run}. 
A run begins in a fresh session with the current instructions, the mission request, and the scenario files. 
Within that session, the executor may inspect numerical results, revise its implementation, and solve the problem again before submitting a trajectory and its own pass-or-fail assessment.
The executor has no access to the grading specifications or to other runs. 
Consequently, experience carries over between requests through the learned rules, rather than through persistent conversational context. 
A run that does not produce a trajectory is counted as a failure.

\subsection{Grader}\label{sec:grader}
The grader grounds trajectory evaluation in deterministic, inspectable numerical checks. 
Implemented as a fixed program, it assesses each submitted trajectory against a verified specification of the mission request. 
Each specification identifies the intended terminal state and the applicable constraints, including their numerical bounds and the conditions or trajectory intervals over which they must hold. 
The grading logic and specifications are available for engineering inspection but remain hidden from both the executor and the improver. 

Evaluation is based on the resulting trajectory rather than on agreement with a reference implementation. 
This permits different mathematical formulations of the same requirement, provided that their solutions satisfy the intended mission specification. 
The grader checks the prescribed boundary conditions, consistency with the dynamics, maneuver limits, and request-specific constraints (Table~\ref{tab:grader}, Appendix). 
A run passes only when all required checks are satisfied within their numerical tolerances, independently of the executor's own assessment.
For a given trajectory and specification, these checks produce a reproducible verdict.

For unsuccessful runs, the grader identifies the violated requirements and quantifies the corresponding violations, providing a traceable basis for diagnosing formulation errors. 
Both the grading procedure and its tolerances remain unchanged throughout training, so instruction revisions are evaluated against consistent criteria. 
The resulting feedback connects the improvement process to explicit measures of mission compliance.

\subsection{Improver}\label{sec:improver}
\input{figures/improver_prompt.tex}
The improver revises the learned rules using evidence collected from a group of training runs, referred to as a \emph{batch}. 
It receives the current instructions together with a structured report summarizing the executor's performance on those requests.
For each run, the report includes the mission request, the grader's verdict, and the executor's
own assessment. 
For failed runs, it additionally provides the violated checks, the magnitude of each violation, and relevant excerpts from the executor's code.
To illustrate successful formulations, the report includes code excerpts from up to three runs that passed the grader in the current training step. These runs are sampled without replacement by shuffling the passing runs with a seeded random generator.

The full improver instructions and the passages specific to each variant are reproduced in the Appendix.
Each proposed revision adds, modifies, or removes a single learned rule
and includes a rationale for the change. 
The improver is instructed to identify principles applicable to recurring classes of constraints, avoiding rules tied to the wording or numerical values of an individual request. 
Whether the resulting rules generalize beyond their training examples is evaluated in Section~\ref{sec:robustness}. 
The learned-rule section is limited to ten rules. Once this limit is reached, incorporating additional knowledge requires revising or replacing an existing rule.

We compare three improver variants to examine how access to historical information and explicit testing of proposed revisions affect the improvement process (Fig.~\ref{fig:improver}).

\begin{itemize}
\item \emph{Direct}. The improver proposes one edit from the current instructions and batch report. 
The edit is accepted without additional evaluation and becomes available to the executor in the next batch. 
Thus, instruction refinement depends directly on the improver's interpretation of the observed outcomes.
\item \emph{Gated}. This variant evaluates proposed revisions before incorporating them into the instructions. The improver generates two candidate edits, each of which is applied separately to the current instructions. The resulting instruction sets are evaluated on a \emph{probe} drawn from previously attempted training requests outside the current batch. The probe contains up to eight requests that previously failed and eight that previously passed, allowing the evaluation to measure both recovery from failures and regression on successful tasks.

The executor attempts each probe request once with the current instructions and once with each candidate revision. For candidate $i$, let $F_i$ denote the number of previously failed requests that now pass, and let $R_i$ denote the number of previously passing requests that now fail.
The corresponding counts from the rerun with the current instructions are denoted by $F_0$ and $R_0$. 
The candidate's net improvement relative to this baseline is:
$$
\Delta_i = (F_i-F_0)-(R_i-R_0).
$$
A candidate is eligible for acceptance only if $\Delta_i>0$ and $R_i\leq R_0$. 
Thus, acceptance requires a net gain on the probe without increasing the number of regressions relative to the baseline rerun. 
If both candidates qualify, the one with the larger net gain is selected. 
If neither qualifies, the instructions remain unchanged. 
This procedure screens revisions for adverse effects on the sampled requests, at the cost of additional executor runs.
\item \emph{Memory}. This variant applies a single proposed edit directly, as in the direct variant, but supplies the improver with additional historical context. 
Alongside the current instructions and batch report, the improver receives the sequence of earlier rule revisions, the rationale for each change, and the most recent verdict for each request. 
It is instructed to use this information to identify and correct ineffective rules before introducing new ones. 
This variant examines whether access to prior revisions and outcomes supports more effective refinement without explicitly testing each candidate edit.
\end{itemize}

\FloatBarrier
\subsection{Training and Validation}\label{sec:training}
Training uses a designated collection of mission requests to generate the experience from which the learned rules are revised. The requests are partitioned into batches of size $b$, with each batch defining one training \emph{step}. 
During a step, the executor attempts every request once using the same current instructions, and the grader evaluates each resulting trajectory. 
The outcomes are then assembled into the report supplied to the improver. 
If at least one run fails, the improver proposes a revision according to the selected variant. 
Any accepted revision takes effect in the next batch. 
If all runs pass, the instructions remain unchanged.

An \emph{epoch} consists of one complete pass through the training requests. 
The instructions evolve across training steps, and their state at the end of each epoch is saved as a \emph{checkpoint}. 
This produces a sequence of candidate instruction sets, $\sigma_1,\dots,\sigma_E$, alongside the initial instructions $\sigma_0$.

Checkpoint selection uses a separate validation set to assess the effectiveness of the learned rules beyond the requests used to generate them.
The checkpoint with the largest number of validation passes is selected, with ties resolved in favor of the earlier checkpoint. 
Including $\sigma_0$ among the candidates allows the initial instructions to be retained if no learned checkpoint improves validation performance. 
This selection procedure accounts for the possibility that successive revisions do not yield monotonic improvement.

The selected instructions $\sigma^\ast$ are then compared with the initial instructions $\sigma_0$ on independent test requests excluded from instruction refinement and checkpoint selection. 
This evaluation measures whether the knowledge acquired during training improves the executor's ability to satisfy previously unseen mission requests. 
Algorithm~\ref{alg:loop} summarizes the procedure, with implementation details and experimental configurations provided in the accompanying codebase.

\begin{algorithm}[ht]
\caption{Training, selection and testing of one configuration}
\label{alg:loop}
\small
\begin{algorithmic}[1]
\Require initial instructions $\sigma_0$; training, validation and test requests; improver variant; $E$ epochs; batch size $b$
\State $\sigma \gets \sigma_0$
\For{epoch $e = 1, \dots, E$}
  \State shuffle the training requests into batches of $b$ (fixed seed)
  \For{each batch $B$}
    \State run the executor once on each request of $B$ with $\sigma$; grade the runs; write report $R$
    \State \textbf{if} no run in $B$ failed \textbf{then continue}
    \If{variant is gated}
      \State improver proposes two candidate edits from $(\sigma, R)$
      \State rerun a probe of earlier training requests with $\sigma$ and with each candidate
      \State apply the candidate with the largest net gain, if one qualifies
    \Else
      \State improver proposes one edit from $(\sigma, R)$, and for memory also from the rule history
      \State apply the edit to $\sigma$
    \EndIf
  \EndFor
  \State save checkpoint $\sigma_e \gets \sigma$
\EndFor
\State select $\sigma^\ast$ among $\sigma_0, \dots, \sigma_E$ with the most validation passes
\State evaluate $\sigma_0$ and $\sigma^\ast$ on the improvement and retention sets
\end{algorithmic}
\end{algorithm}

\FloatBarrier
\section{Experimental Setup}\label{sec:setup}
The evaluation examines whether RSI improves the formulation of spacecraft rendezvous requirements across different executor models and instruction-update strategies. The following subsections describe the mission requests (Section~\ref{sec:requests}), data splits and request variants (Section~\ref{sec:splits}), model configurations (Section~\ref{sec:models}), and experimental protocol (Section~\ref{sec:protocol}).

\subsection{Mission Requests}\label{sec:requests}
Each mission request specifies a goal, which determines the terminal state $\mathbf{x}_f$ in Eq.~\eqref{eq:ocp-bc}, together with one to three constraint types from Table~\ref{tab:constraint-types}. Types T01--T09 describe standard rendezvous requirements, including spatial restrictions, speed limits, and maneuver constraints, which can generally be expressed through established mathematical forms. Type T10 collects more elaborate requirements, such as state-dependent bounds, conditional activation, time-varying geometry, or relationships between multiple trajectory nodes, which cannot be written as a fixed bound at a single node and therefore place greater demands on the agent's ability
to translate operational requirements into executable constraints.

\begin{table}[tb]
\centering
\caption{Constraint types in the benchmark. $\mathbf{r}_k$ and $\mathbf{v}_k$ are the chaser's position and velocity relative to the target in the radial--tangential--normal (RTN) frame at node $k$, and $\Delta\mathbf{v}_k$ is the maneuver at node $k$. Each requirement holds at the nodes $k \in \mathcal{K}$ named in the request. Table~\ref{tab:constraint-types-full} lists every requirement of type T10.}
\label{tab:constraint-types}
\small
\renewcommand{\arraystretch}{1.15}
\begin{tabularx}{\linewidth}{@{}l l X@{}}
\toprule
ID & Type & Requirement \\
\midrule
T01 & Keep-out zone      & $\lVert \mathbf{r}_k - \mathbf{c} \rVert \ge \rho$ \\
T02 & Keep-in region     & $\lVert \mathbf{r}_k \rVert \le \rho$ \\
T03 & Waypoint           & $\lVert \mathbf{r}_k - \mathbf{p} \rVert \le \varepsilon$ \\
T04 & Planar bounds      & $\mathbf{n}^{\top}\mathbf{r}_k \ge d$ \\
T05 & Approach cone      & $\angle(\mathbf{r}_k, \mathbf{a}) \le \alpha$ \\
T06 & Speed limit        & $\lVert \mathbf{v}_k \rVert \le v_{\max}$ \\
T07 & Maneuver magnitude & $\lVert \Delta\mathbf{v}_k \rVert \le \Delta v_{\max}$ \\
T08 & Delta-v budget     & $\sum_{k \in \mathcal{K}} \lVert \Delta\mathbf{v}_k \rVert \le B$ \\
T09 & Thrust schedule    & $\Delta\mathbf{v}_k = \mathbf{0}$ \\
\midrule
T10 & State-dependent limit   & Bound varies with the state, e.g., $\lVert \mathbf{v}_k \rVert \le v_0 + \kappa \lVert \mathbf{r}_k \rVert$ \\
    & Range-triggered rule    & A requirement of types T04--T07 enforced only where $\lVert \mathbf{r}_k \rVert \le R$ \\
    & Time-varying geometry   & Region moves with time, e.g., $\angle(\mathbf{r}_k, \mathbf{a}_k) \le \alpha$ with a rotating axis $\mathbf{a}_k$ \\
    & Whole-trajectory rule   & Couples many nodes, e.g., a minimum number of nodes between maneuvers \\
\bottomrule
\end{tabularx}
\end{table}

Every request is paired with a grading specification that expresses its requirements as deterministic checks on the generated trajectory (Section~\ref{sec:grader}). Specifications were drafted with language-model assistance and manually verified against the corresponding requests. 
They identify the mission goal, constraint parameters, and conditions under which each requirement applies. Box~1 illustrates the correspondence between a natural-language request and its grading specification.
\begin{figure}[b]
\noindent\fbox{\begin{minipage}{\dimexpr\linewidth-2\fboxsep-2\fboxrule\relax}
\small
\textbf{Box 1. Example mission request and grading specification}\par\smallskip
\textit{\textbf{Request}, given to the executor:}\par
\textquotedblleft Dock with the target. Once the chaser is within 50~m, its range to the target must only decrease
until contact.\textquotedblright\par\smallskip
\textit{\textbf{Grading specification}, not given to the executor and used by the grader:}\par
Goal \texttt{dock}.\quad Constraint of type T10, range-triggered closing, with trigger range $R = 50$~m.\par
Check: $\lVert\mathbf{r}_{k+1}\rVert - \lVert\mathbf{r}_k\rVert \le 0$ at every node $k$ with
$\lVert\mathbf{r}_k\rVert < R$.
\end{minipage}}
\end{figure}

Feasibility was established using the same SCP solver available to the executor. For each request, we constructed a \emph{reference formulation} independently of the executor's instructions and checked it manually. The request was retained only if the resulting trajectory passed every grading check. We additionally verified that solving the problem without its request-specific constraints produced a trajectory that failed at least one check. This ensures that every retained request has a verified feasible solution and cannot be satisfied simply by omitting all of its additional requirements.

\subsection{Mission Dataset and Evaluation Splits}\label{sec:splits}

We purposefully design the training data to expose the executor to recurring requirement structures with varied wording and numerical parameters, while evaluation distinguishes improvement on the more elaborate requirements from retention of performance on standard ones.

The training pool contains 880 natural-language requests organized into 80 request families. Each family represents a mission goal and constraint structure through an original request and ten additional realizations with different wording and numerical parameters. All ten constraint categories are represented, with substantial coverage of the more elaborate T10 requirements.
Within each family, numerical parameters vary over prescribed ranges, and feasibility is verified using the reference formulation. The additional request realizations are generated with Claude Sonnet 5.5 and checked to ensure that they contain all specified values, have limited wording overlap with validation and test requests, and allow a separate model to recover the intended goal and parameters from the text alone. This construction varies how a requirement is expressed while preserving its underlying formulation structure. Table~\ref{tab:request-variants} in the Appendix provides illustrative examples of this construction process.

Each training experiment uses \ds{training-n} requests, with one representative from each family. This maintains coverage of the underlying requirement structures while allowing the wording and numerical parameters to vary between training samples. 
Checkpoint selection uses a separate validation set of \ds{validation-n} requests spanning standard and more elaborate requirements. Final evaluation uses two complementary test sets, each containing \ds{test_hard-n} curated mission requests:
\begin{itemize}
\item The \emph{improvement set}, $\mathcal{T}_{\mathrm{imp}}$, consists predominantly of requests involving T10 constraints. It evaluates improvement on the conditional, time-varying, and temporally coupled requirements, which are the most demanding to formulate.
\item The \emph{retention set}, $\mathcal{T}_{\mathrm{ret}}$, consists predominantly of requests involving T01--T09 constraints. It evaluates whether the executor retains its performance on standard geometric and maneuver requirements after instruction refinement.
\end{itemize}

The two test sets are characterized by their predominant type of requirement rather than by strict membership in a constraint category, since requests may combine different types. The dataset is designed to assess whether acquired formulation knowledge generalizes to unseen mission requests, with mutually disjoint training, validation, and test sets separating instruction refinement, checkpoint selection, and final evaluation. All primary configurations use the same training sample and evaluation sets to support consistent comparisons. Table~\ref{tab:dataset} in the Appendix reports the distribution of constraint types across the training families and evaluation sets.

\input{figures/wording_risk.tex}

\subsection{Models and Configurations}\label{sec:models}
Each configuration combines an executor model, an improver model, and one of the instruction-update variants described in Section~\ref{sec:improver}. We consider three executor models spanning both proprietary and open-weight families. Claude Haiku 5.5 is paired with Claude Sonnet 5.5, gpt-6-luna with gpt-6.1-sol, and the open-weight Qwen3.8-27B with Claude Sonnet 5.5, referred to hereafter as Haiku, Sonnet, Luna, Sol, and Qwen. These pairings allow us to examine instruction refinement both within and across model families.

Each pairing is evaluated with the direct, gated, and memory variants, yielding nine primary configurations. This design supports comparisons of update strategies for a fixed executor--improver pairing and assesses whether their effects persist across different models. An additional configuration pairs Qwen with itself under the direct variant, allowing us to examine the influence of improver capability while holding the executor and update strategy fixed (Section~\ref{sec:model-cost}).

\subsection{Experimental Protocol}\label{sec:protocol}

Training follows Section~\ref{sec:training} for $E=3$ epochs, with four equally sized batches per epoch and twelve instruction-update steps in total. The number of epochs is set by the available computational budget. Requests are shuffled at the beginning of each epoch, using the same random seed across configurations to ensure consistent batch composition and ordering.

Checkpoint selection considers the initial instructions and the instruction sets saved after each epoch. Each candidate is evaluated over $L=3$ repetitions of the validation set, with every request attempted in a fresh session. The checkpoint with the highest mean validation success rate is selected, with ties resolved in favor of the earlier checkpoint. The selected and initial instructions are subsequently evaluated over three repetitions of each test set, which remains excluded from instruction refinement and checkpoint selection.

For either test set, $\mathcal{T}\in\{\mathcal{T}_{\mathrm{imp}},\mathcal{T}_{\mathrm{ret}}\}$, performance is measured as the mean success rate expressed as a percentage:
\begin{equation}
\widehat{J}_{\mathcal{T}}(\sigma)
=
\frac{100}{L|\mathcal{T}|}
\sum_{\ell=1}^{L}
\sum_{p\in\mathcal{T}}
V\bigl(\tau_{p,\sigma}^{(\ell)},p\bigr),
\qquad L=3,
\label{eq:empirical-success}
\end{equation}
where $\tau_{p,\sigma}^{(\ell)}$ denotes the trajectory returned for request $p$ under instructions $\sigma$ in repetition $\ell$. The verification function $V$, defined in Eq.~\eqref{eq:verify}, equals one only when all mission requirements are satisfied and zero otherwise, including when no trajectory is returned. Separate evaluation on $\mathcal{T}_{\mathrm{imp}}$ and $\mathcal{T}_{\mathrm{ret}}$ measures improvement on more elaborate requirements and retention of performance on standard requirements, respectively.

Baseline performance is obtained by evaluating the initial instructions on the test sets under the same protocol. Reported ranges give the minimum and maximum success rates across the three evaluation repetitions. All configurations use a single training seed, so these ranges characterize execution variability for fixed instruction sets.

\FloatBarrier
\section{Results}\label{sec:results}
We evaluate the framework along four dimensions, namely performance on previously unseen mission requests
(Section~\ref{sec:heldout}), the effect of the instruction-update strategy (Section~\ref{sec:update-strategies}),
sensitivity to variation in the training requests (Section~\ref{sec:robustness}), and the relationship between model
capability and computational cost (Section~\ref{sec:model-cost}). All results are reported on the two test sets of \ds{test_hard-n} requests each, using the checkpoint selected on validation.

\subsection{Performance on Held-Out Mission Requests}\label{sec:heldout}

\begin{figure}[tb]
\centering
\begin{minipage}[t]{0.49\textwidth}
\vspace{0pt}\centering
\includegraphics[width=\linewidth]{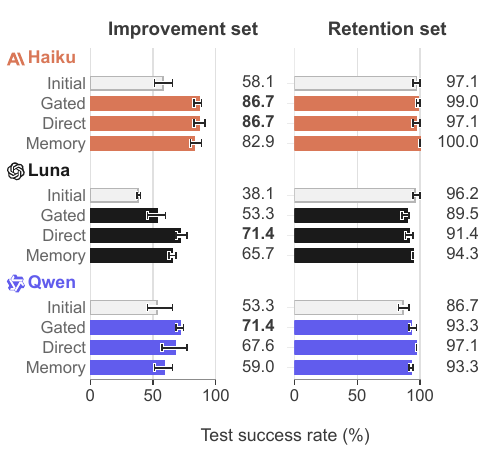}
\caption{Test success rates with initial and learned instructions. Sonnet improves Haiku and Qwen, while Sol improves Luna. Bars show means over three repetitions, whiskers indicate the minimum and maximum, and bold marks the best variant of each executor on the improvement set. Numerical results appear in Table~\ref{tab:main} (Appendix).}
\label{fig:heldout}
\end{minipage}\hfill
\begin{minipage}[t]{0.49\textwidth}
\vspace{0pt}\centering
\includegraphics[width=\linewidth]{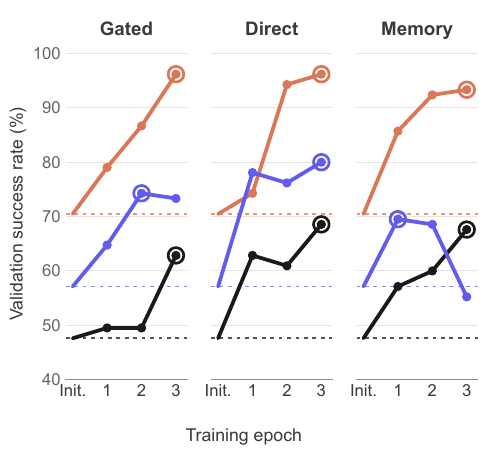}
\caption{Mean validation success rates over three repetitions, using the pairings in Fig.~\ref{fig:heldout}. Each panel shows one update strategy, and colors identify the executors as in Fig.~\ref{fig:heldout}. Dashed lines indicate performance with the initial instructions, and open circles mark the selected checkpoints. Numerical results appear in Table~\ref{tab:epochs} (Appendix).}
\label{fig:epochs}
\end{minipage}
\end{figure}

We first evaluate whether the acquired formulation knowledge improves the executor's ability to satisfy mission requirements beyond those encountered during training. 
Figure~\ref{fig:heldout} compares success rates with the initial and learned instructions across the three executors and three improver variants.
The improvement set measures gains on the more elaborate requirements, while the retention set assesses whether the executor retains its performance on standard ones.

RSI improved success rates on the improvement set in all nine configurations, with relative gains of up to \metric{hard-gain-max}\%. 
For example, direct training increased Haiku's success rate from 58.1\% to 86.7\% and Luna's from 38.1\% to 71.4\%. 
Performance on the retention set remained broadly similar to its initial level. 
These results demonstrate that revising formulation instructions can substantially improve the handling of challenging rendezvous requirements while largely preserving performance on simpler requests. 
The improvements extend across all three executor model families, including the open-weight model.
Examples of learned rules from the selected Haiku checkpoint after direct training appear in the Appendix.

\subsection{Instruction-Update Strategies and Training Dynamics}\label{sec:update-strategies}

\begin{table}[tb]
\centering
\small
\begin{minipage}[t]{0.42\textwidth}
\vspace{0pt}\centering
\setlength{\tabcolsep}{4pt}
\caption{Executor runs during training and learned rules after the final step. Runs include the probe
evaluations of the gated variant.}
\label{tab:gated-direct}
\begin{tabular}{@{}lrrrr@{}}
\toprule
 & \multicolumn{2}{c}{Executor runs} & \multicolumn{2}{c}{Learned rules}\\
\cmidrule(lr){2-3}\cmidrule(l){4-5}
Executor & Gated & Direct & Gated & Direct\\
\midrule
Haiku & \metric{haiku-v1-training-runs} & \metric{direct-runs} & \metric{haiku-v1-final-rules} & \metric{haiku-v3-final-rules}\\
Luna  & \metric{luna-v1-training-runs}  & \metric{direct-runs} & \metric{luna-v1-final-rules}  & \metric{luna-v3-final-rules}\\
Qwen  & \metric{qwen-v1-training-runs}  & \metric{direct-runs} & \metric{qwen-v1-final-rules}  & \metric{qwen-v3-final-rules}\\
\bottomrule
\end{tabular}
\end{minipage}\hfill
\begin{minipage}[t]{0.55\textwidth}
\vspace{0pt}\centering
\setlength{\tabcolsep}{4pt}
\caption{Mean success rate (\%) with the initial instructions and after direct training on the original or reworded
requests, over three repetitions.}
\label{tab:second-sample}
{\setlength{\tabcolsep}{2.4pt}\begin{tabular}{@{}lrrr@{\hspace{0.6em}}rrr@{}}
\toprule
 & \multicolumn{3}{c}{Improvement set} & \multicolumn{3}{c}{Retention set}\\
\cmidrule(lr){2-4}\cmidrule(l){5-7}
Executor & Initial & Original & Reworded & Initial & Original & Reworded\\
\midrule
Haiku & \metric{initial-haiku-test_hard-rate} & \metric{haiku-v3-test_hard-rate} & \metric{haiku-v3_sample1-test_hard-rate} & \metric{initial-haiku-test_easy-rate} & \metric{haiku-v3-test_easy-rate} & \metric{haiku-v3_sample1-test_easy-rate}\\
Luna & \metric{initial-luna-test_hard-rate} & \metric{luna-v3-test_hard-rate} & \metric{luna-v3_sample1-test_hard-rate} & \metric{initial-luna-test_easy-rate} & \metric{luna-v3-test_easy-rate} & \metric{luna-v3_sample1-test_easy-rate}\\
Qwen & \metric{initial-qwen-test_hard-rate} & \metric{qwen-v3-test_hard-rate} & \metric{qwen-v3_sample1-test_hard-rate} & \metric{initial-qwen-test_easy-rate} & \metric{qwen-v3-test_easy-rate} & \metric{qwen-v3_sample1-test_easy-rate}\\
\bottomrule
\end{tabular}}
\end{minipage}
\end{table}

The comparison among improver variants examines whether explicit testing of proposed edits or access to earlier revisions improves the effectiveness of instruction refinement.
As shown in Fig.~\ref{fig:heldout}, the direct variant achieved success rates comparable to those of the gated and memory variants for Haiku and Qwen, and higher success rates than both for Luna. 
Neither acceptance testing nor improvement history therefore provided a consistent advantage over directly incorporating the proposed revisions.

The cost of acceptance testing depends on the additional executor runs needed to evaluate proposed revisions.
For each probe request, the gated variant evaluated the current instructions and both candidate revisions before deciding whether to accept an update.
These evaluations increased the number of training runs for all three executors (Table~\ref{tab:gated-direct}).
The gate rejected most proposed revisions, and all three executors ended training with fewer learned rules than under direct updates.
Despite the additional evaluations, gating yielded no consistent advantage on the improvement set (Fig.~\ref{fig:heldout}).

Figure~\ref{fig:epochs} further shows how validation performance evolves during training. 
Every configuration exceeded its initial success rate after the first epoch, corresponding to four training steps.
Improvement continued in subsequent epochs, with the final checkpoint selected in seven of the nine configurations. 
For Haiku and Luna, all three variants improved between the second and third epochs, suggesting that further training could yield additional gains.
The training trajectories also demonstrate the value of checkpoint selection. 
In the Qwen memory configuration, two revisions introduced during the third epoch reduced validation performance to its initial level. 
An earlier checkpoint was therefore selected for test evaluation.
Retaining intermediate instruction sets allows the procedure to preserve useful knowledge even when subsequent revisions degrade performance.

\subsection{Robustness to Training-Request Variation}\label{sec:robustness}

The preceding results establish that the learned instructions improve performance on unseen requests. 
We next examine whether these improvements persist when the wording and numerical parameters of the training requests change. 
This comparison tests whether the improvement process consistently extracts useful formulation knowledge from different realizations of the same mission requirements (Fig.~\ref{fig:wording-risk}).

For each executor, we repeated direct training using reworded requests in which each original request was rephrased and assigned new numerical values while preserving its mission goal and constraint types.
The remaining training settings and the validation and test sets were unchanged. 
To check that the two training samples are comparably difficult, we evaluated Qwen with the initial instructions on both, obtaining success rates of \metric{difficulty-originals-pct}\% and \metric{difficulty-variants-pct}\% on the original and reworded requests, respectively (Table~\ref{tab:difficulty}, Appendix).

Training on the reworded requests improved success rates on the improvement set for all three executors (Table~\ref{tab:second-sample}).
Performance on the retention set remained close to or above its initial level, while the improvement-set evaluation ranges obtained from the two training samples overlap.
Together, these results indicate that the improvement process extracts formulation knowledge that remains useful when the training requests are expressed differently and assigned new parameter values.

\FloatBarrier
\subsection{Model Capability and Computational Cost}\label{sec:model-cost}
\begin{figure}[tb]
\centering
\begin{minipage}[t]{0.49\textwidth}
\vspace{0pt}\centering
\includegraphics[width=\linewidth]{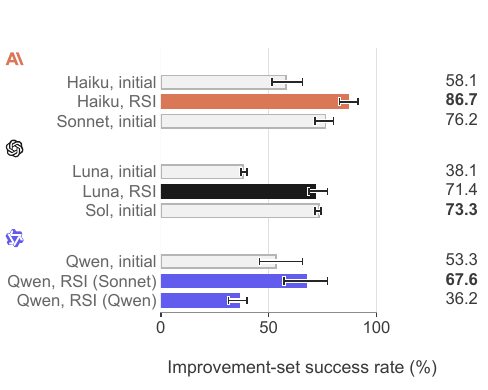}
\caption{Improvement-set success rates with the direct variant. Whiskers indicate the minimum and maximum over three
repetitions.}
\label{fig:larger-model}
\end{minipage}\hfill
\begin{minipage}[t]{0.49\textwidth}
\vspace{0pt}\centering
\includegraphics[width=\linewidth]{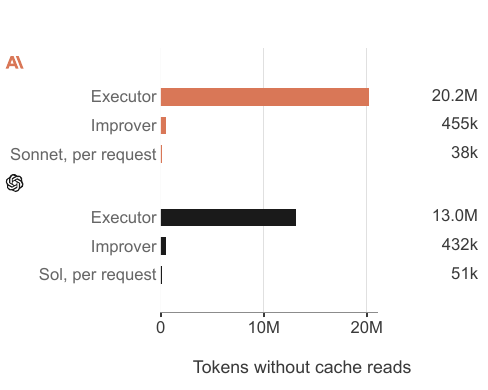}
\caption{Tokens without cache reads used by the executor and the improver over direct training, and by the
improver model per improvement-set request.}
\label{fig:tokens}
\end{minipage}
\end{figure}

Because RSI relies on a larger model as the improver, we compare each trained executor with that model run directly as
the executor with the initial instructions, and examine how the capability of the improver and its share of the
training tokens affect this comparison.

After direct training, Haiku exceeded Sonnet on the improvement set, with every repetition of Haiku scoring above every
repetition of Sonnet, while Luna reached a success rate close to that of Sol (Fig.~\ref{fig:larger-model}). In these
experiments, learned formulation rules therefore allowed the smaller executors to match or exceed the larger models of
their families.

The larger model is required only during training, where it processes a single report per training step while the
executor completes twenty or more multi-turn agent sessions. Counting tokens without cache reads, the only unit
reported for both Sonnet and Sol, the improver accounted for up to \metric{luna-v3-improver-share}\% of the tokens of
direct training for Haiku and Luna, and its consumption over the whole of training corresponds to about
\metric{haiku-v3-improver-sonnet-requests} improvement-set requests for Sonnet and
\metric{luna-v3-improver-sol-requests} for Sol (Fig.~\ref{fig:tokens}). Qwen is not included in this comparison, since
its harness does not report cache reads and its improver is not a model of its own family. After training, the
executor handles all requests without invoking the larger model.

The additional configuration in which Qwen serves as its own improver (Section~\ref{sec:models}) shows that the
capability of the improver is nevertheless critical. Under the direct variant, Qwen's success on the improvement set
fell below its initial level, whereas training the same executor with Sonnet as the improver raised it substantially
(Fig.~\ref{fig:larger-model}). Together, these results indicate that a more capable improver is required to synthesize
effective rules, even though it accounts for a small share of the training tokens.

\FloatBarrier
\section{Conclusion}
This work presented an RSI framework that automates the refinement of domain knowledge in spacecraft trajectory design through agentic AI. By evaluating generated trajectories against mission requirements and distilling formulation failures into reusable rules, the framework allows agents to improve their instructions through accumulated design experience. Experiments on natural-language rendezvous requests showed that these rules improve performance on unseen design tasks while largely preserving existing capabilities, supporting their value beyond the individual requests that produced them. The acquired knowledge remains accessible to engineering inspection, and its refinement is grounded in deterministic checks of mission compliance. Together, these findings demonstrate how trajectory verification can support the development of an agent's formulation expertise, providing a practical basis for design tools that learn from their own evaluated experience.

Future work will examine how this accumulated knowledge transfers across mission phases, dynamics models, and agent capabilities. Extending the evaluation along these dimensions will clarify which formulation principles remain broadly applicable and which require adaptation to a new setting. Allowing the improver to refine its own rule-generation procedure would further extend the scope of RSI to the process through which knowledge is acquired. These directions advance the broader role of RSI in automating the development and maintenance of engineering expertise, supporting spacecraft trajectory-design tools whose capabilities grow through evaluated mission-design experience.

\section*{Acknowledgments}  This work was supported by the IT4LIA AI Factory project, co-funded by the European Commission through the European High Performance Computing Joint Undertaking under Grant Agreement No. 101234224.

Large language models were used during this work to assist with refining the language and clarity of the manuscript as well as polishing figures. All AI-assisted content was carefully reviewed and validated by the authors, who accept full responsibility for the accuracy and integrity of this paper.

\bibliographystyle{unsrtnat}
\bibliography{references}

\FloatBarrier
\clearpage
\section*{Appendix}
This appendix collects supplementary material for the method, the experimental setup, and the results, including the
instructions provided to the agents, the checks applied by the grader, the composition of the mission requests, and
additional numerical results.

\subsection*{A. Agent Instructions}
The instructions provided to the executor and to the improver are reproduced below, followed by examples of rules
learned during training.

\input{data/agent_prompts.tex}
\FloatBarrier

\subsection*{B. Grading Checks}
Every trajectory returned by the executor is subjected to the checks in Table~\ref{tab:grader}, which combine
scenario-level conditions, such as the prescribed boundary states and the consistency with the dynamics, with the
request-specific constraints of the grading specification.

\begin{table}[H]
\centering
\small
\caption{Required and informational checks on the final trajectory.}
\label{tab:grader}
\begin{tabularx}{\linewidth}{@{}lY@{}}
\toprule
Check & What is verified\\
\midrule
Start state & The saved initial relative orbital elements match the prescribed start to within 0.01~m per component.\\
Dynamics & Propagating the saved maneuvers from the prescribed start reproduces the saved relative orbital
elements to within 0.01~m per component at every node.\\
End state & The propagated final relative orbital elements match the specified goal to within 0.01~m per component.\\
Maneuver limit & The magnitude of each maneuver is at or below the runtime's per-maneuver limit.\\
Requested constraints & The grader evaluates each constraint using its specified bounds and the tolerance
for the quantity being checked. For time-specific waypoints between nodes, either adjacent node may satisfy the check.\\
Docking timing & For docking requests, no node before the last two is closer than 0.01~m to the target.\\
\midrule
Default keep-out (informational) & The grader reports whether the chaser stays at least 5~m from the target
over the first 80\% of the horizon. This reported check is excluded from the pass verdict.\\
\bottomrule
\end{tabularx}
\end{table}
\FloatBarrier

\subsection*{C. Mission Requests}
The mission requests combine the ten constraint types whose complete mathematical formulations are listed in
Table~\ref{tab:constraint-types-full}. Table~\ref{tab:dataset} reports the number of requests of each type in the
training, validation, and test sets, together with an example request for each type, and
Table~\ref{tab:request-variants} shows variants of one training request generated as described in
Section~\ref{sec:splits}.

\input{data/constrainttyps}
\input{data/dataset_table.tex}
\begin{table}[H]
\centering
\small
\caption{The original request G11 and two illustrative variants, as presented to the executor. All entries have
the goal \texttt{dock}. The bold identifier marks the variant used in the reworded requests.}
\label{tab:request-variants}
\begin{tabularx}{\linewidth}{@{}lY@{}}
\toprule
Request & Text\\
\midrule
\texttt{G11} & The docking mechanism limits the approach: inside 20 m of range the relative speed can't exceed 15 cm/min. Plan the docking.\\
\texttt{G11-v02} & The latching hardware can only tolerate gentle contact, so please plan the docking so that whenever the range is under 12 m the relative speed stays no higher than 10 cm/min.\\
\textbf{\texttt{G11-v08}} & Plan the docking so the relative speed is never more than 12 cm/min at any point inside 18 m of range, because of the docking mechanism.\\
\bottomrule
\end{tabularx}
\end{table}
\FloatBarrier

\subsection*{D. Additional Results}
Tables~\ref{tab:main} and~\ref{tab:epochs} report the numerical values plotted in Figs.~\ref{fig:heldout}
and~\ref{fig:epochs}, and Table~\ref{tab:difficulty} the success rates of Qwen with the initial instructions on the
original and reworded training requests.

\begin{table}[H]
\centering
\small
\caption{Held-out success rates (\%) before and after training on the original requests, as the mean
[minimum--maximum] over three repetitions. Executors are paired with their improvers as in Section~\ref{sec:models}.}
\label{tab:main}
\begin{tabular}{@{}llcc@{}}
\toprule
Executor & Variant & Improvement set & Retention set\\
\midrule
Haiku & Gated & \testpairpct{haiku}{v1}{test_hard} & \testpairpct{haiku}{v1}{test_easy}\\
 & Direct & \testpairpct{haiku}{v3}{test_hard} & \testpairpct{haiku}{v3}{test_easy}\\
 & Memory & \testpairpct{haiku}{v4}{test_hard} & \testpairpct{haiku}{v4}{test_easy}\\
\midrule
Luna & Gated & \testpairpct{luna}{v1}{test_hard} & \testpairpct{luna}{v1}{test_easy}\\
 & Direct & \testpairpct{luna}{v3}{test_hard} & \testpairpct{luna}{v3}{test_easy}\\
 & Memory & \testpairpct{luna}{v4_full_memory}{test_hard} & \testpairpct{luna}{v4_full_memory}{test_easy}\\
\midrule
Qwen & Gated & \testpairpct{qwen}{v1}{test_hard} &
 \testpairpct{qwen}{v1}{test_easy}\\
 & Direct & \testpairpct{qwen}{v3}{test_hard} & \testpairpct{qwen}{v3}{test_easy}\\
 & Memory & \testpairpct{qwen}{v4}{test_hard} & \testpairpct{qwen}{v4}{test_easy}\\
\bottomrule
\end{tabular}
\end{table}

\begin{table}[H]
\centering
\small
\caption{Mean validation success rates (\%) across epochs over three repetitions. Bold marks the checkpoint selected
for testing, and executors are paired with their improvers as in Section~\ref{sec:models}.}
\label{tab:epochs}
\begin{tabular}{@{}llrrrr@{}}
\toprule
Executor & Variant & Initial & Epoch 1 & Epoch 2 & Epoch 3\\
\midrule
Haiku & Gated & \metric{initial-haiku-validation-rate} & \metric{haiku-v1-validation-s0-epoch1-rate} &
 \metric{haiku-v1-validation-s0-epoch2-rate} & \textbf{\metric{haiku-v1-validation-s0-epoch3-rate}}\\
 & Direct & \metric{initial-haiku-validation-rate} & \metric{haiku-v3-validation-s0-epoch1-rate} &
 \metric{haiku-v3-validation-s0-epoch2-rate} & \textbf{\metric{haiku-v3-validation-s0-epoch3-rate}}\\
 & Memory & \metric{initial-haiku-validation-rate} & \metric{haiku-v4-validation-s0-epoch1-rate} &
 \metric{haiku-v4-validation-s0-epoch2-rate} & \textbf{\metric{haiku-v4-validation-s0-epoch3-rate}}\\
\midrule
Luna & Gated & \metric{initial-luna-validation-rate} & \metric{luna-v1-validation-s0-epoch1-rate} &
 \metric{luna-v1-validation-s0-epoch2-rate} & \textbf{\metric{luna-v1-validation-s0-epoch3-rate}}\\
 & Direct & \metric{initial-luna-validation-rate} & \metric{luna-v3-validation-s0-epoch1-rate} &
 \metric{luna-v3-validation-s0-epoch2-rate} & \textbf{\metric{luna-v3-validation-s0-epoch3-rate}}\\
 & Memory & \metric{initial-luna-validation-rate} & \metric{luna-v4_full_memory-validation-s0-epoch1-rate} &
 \metric{luna-v4_full_memory-validation-s0-epoch2-rate} & \textbf{\metric{luna-v4_full_memory-validation-s0-epoch3-rate}}\\
\midrule
Qwen & Gated & \metric{initial-qwen-validation-rate} & \metric{qwen-v1-validation-s0-epoch1-rate} &
 \textbf{\metric{qwen-v1-validation-s0-epoch2-rate}} & \metric{qwen-v1-validation-s0-epoch3-rate}\\
 & Direct & \metric{initial-qwen-validation-rate} & \metric{qwen-v3-validation-s0-epoch1-rate} &
 \metric{qwen-v3-validation-s0-epoch2-rate} & \textbf{\metric{qwen-v3-validation-s0-epoch3-rate}}\\
 & Memory & \metric{initial-qwen-validation-rate} & \textbf{\metric{qwen-v4-validation-s0-epoch1-rate}} &
 \metric{qwen-v4-validation-s0-epoch2-rate} & \metric{qwen-v4-validation-s0-epoch3-rate}\\
\bottomrule
\end{tabular}
\end{table}

\begin{table}[H]
\centering
\small
\caption{Success rates (\%) of Qwen with the initial instructions on the \ds{training-n} training requests, in their
original and reworded forms, as the mean [minimum--maximum] over five repetitions.}
\label{tab:difficulty}
\begin{tabular}{@{}lc@{}}
\toprule
Training requests & Success rate (\%)\\
\midrule
Original & \metric{difficulty-originals-pct}\,{\scriptsize[\metric{difficulty-originals-min}--\metric{difficulty-originals-max}]}\\
Reworded & \metric{difficulty-variants-pct}\,{\scriptsize[\metric{difficulty-variants-min}--\metric{difficulty-variants-max}]}\\
\bottomrule
\end{tabular}
\end{table}

\FloatBarrier

\end{document}

%% file: results/numbers.tex
\providecommand{\res}[1]{\ifcsname res@#1\endcsname\csname res@#1\endcsname\else\textbf{??#1}\fi}
\expandafter\def\csname res@haiku-v1-validation-start-mean\endcsname{24.7}
\expandafter\def\csname res@haiku-v1-validation-start-runs\endcsname{24/23/27}
\expandafter\def\csname res@haiku-v1-validation-start-of\endcsname{35}
\expandafter\def\csname res@haiku-v1-validation-start-total\endcsname{74}
\expandafter\def\csname res@haiku-v1-validation-s0-epoch1-mean\endcsname{27.7}
\expandafter\def\csname res@haiku-v1-validation-s0-epoch1-runs\endcsname{25/30/28}
\expandafter\def\csname res@haiku-v1-validation-s0-epoch1-of\endcsname{35}
\expandafter\def\csname res@haiku-v1-validation-s0-epoch1-total\endcsname{83}
\expandafter\def\csname res@haiku-v1-validation-s0-epoch2-mean\endcsname{30.3}
\expandafter\def\csname res@haiku-v1-validation-s0-epoch2-runs\endcsname{32/31/28}
\expandafter\def\csname res@haiku-v1-validation-s0-epoch2-of\endcsname{35}
\expandafter\def\csname res@haiku-v1-validation-s0-epoch2-total\endcsname{91}
\expandafter\def\csname res@haiku-v1-validation-s0-epoch3-mean\endcsname{33.7}
\expandafter\def\csname res@haiku-v1-validation-s0-epoch3-runs\endcsname{34/32/35}
\expandafter\def\csname res@haiku-v1-validation-s0-epoch3-of\endcsname{35}
\expandafter\def\csname res@haiku-v1-validation-s0-epoch3-total\endcsname{101}
\expandafter\def\csname res@haiku-v1-test_hard-start-mean\endcsname{20.3}
\expandafter\def\csname res@haiku-v1-test_hard-start-runs\endcsname{23/20/18}
\expandafter\def\csname res@haiku-v1-test_hard-start-of\endcsname{35}
\expandafter\def\csname res@haiku-v1-test_hard-start-total\endcsname{61}
\expandafter\def\csname res@haiku-v1-test_hard-best-mean\endcsname{30.3}
\expandafter\def\csname res@haiku-v1-test_hard-best-runs\endcsname{31/29/31}
\expandafter\def\csname res@haiku-v1-test_hard-best-of\endcsname{35}
\expandafter\def\csname res@haiku-v1-test_hard-best-total\endcsname{91}
\expandafter\def\csname res@haiku-v1-test_easy-start-mean\endcsname{34.0}
\expandafter\def\csname res@haiku-v1-test_easy-start-runs\endcsname{35/34/33}
\expandafter\def\csname res@haiku-v1-test_easy-start-of\endcsname{35}
\expandafter\def\csname res@haiku-v1-test_easy-start-total\endcsname{102}
\expandafter\def\csname res@haiku-v1-test_easy-best-mean\endcsname{34.7}
\expandafter\def\csname res@haiku-v1-test_easy-best-runs\endcsname{35/35/34}
\expandafter\def\csname res@haiku-v1-test_easy-best-of\endcsname{35}
\expandafter\def\csname res@haiku-v1-test_easy-best-total\endcsname{104}
\expandafter\def\csname res@haiku-v3-validation-start-mean\endcsname{24.7}
\expandafter\def\csname res@haiku-v3-validation-start-runs\endcsname{24/23/27}
\expandafter\def\csname res@haiku-v3-validation-start-of\endcsname{35}
\expandafter\def\csname res@haiku-v3-validation-start-total\endcsname{74}
\expandafter\def\csname res@haiku-v3-validation-s0-epoch1-mean\endcsname{26.0}
\expandafter\def\csname res@haiku-v3-validation-s0-epoch1-runs\endcsname{25/27/26}
\expandafter\def\csname res@haiku-v3-validation-s0-epoch1-of\endcsname{35}
\expandafter\def\csname res@haiku-v3-validation-s0-epoch1-total\endcsname{78}
\expandafter\def\csname res@haiku-v3-validation-s0-epoch2-mean\endcsname{33.0}
\expandafter\def\csname res@haiku-v3-validation-s0-epoch2-runs\endcsname{35/33/31}
\expandafter\def\csname res@haiku-v3-validation-s0-epoch2-of\endcsname{35}
\expandafter\def\csname res@haiku-v3-validation-s0-epoch2-total\endcsname{99}
\expandafter\def\csname res@haiku-v3-validation-s0-epoch3-mean\endcsname{33.7}
\expandafter\def\csname res@haiku-v3-validation-s0-epoch3-runs\endcsname{34/35/32}
\expandafter\def\csname res@haiku-v3-validation-s0-epoch3-of\endcsname{35}
\expandafter\def\csname res@haiku-v3-validation-s0-epoch3-total\endcsname{101}
\expandafter\def\csname res@haiku-v3-test_hard-start-mean\endcsname{20.3}
\expandafter\def\csname res@haiku-v3-test_hard-start-runs\endcsname{23/20/18}
\expandafter\def\csname res@haiku-v3-test_hard-start-of\endcsname{35}
\expandafter\def\csname res@haiku-v3-test_hard-start-total\endcsname{61}
\expandafter\def\csname res@haiku-v3-test_hard-best-mean\endcsname{30.3}
\expandafter\def\csname res@haiku-v3-test_hard-best-runs\endcsname{29/30/32}
\expandafter\def\csname res@haiku-v3-test_hard-best-of\endcsname{35}
\expandafter\def\csname res@haiku-v3-test_hard-best-total\endcsname{91}
\expandafter\def\csname res@haiku-v3-test_easy-start-mean\endcsname{34.0}
\expandafter\def\csname res@haiku-v3-test_easy-start-runs\endcsname{35/34/33}
\expandafter\def\csname res@haiku-v3-test_easy-start-of\endcsname{35}
\expandafter\def\csname res@haiku-v3-test_easy-start-total\endcsname{102}
\expandafter\def\csname res@haiku-v3-test_easy-best-mean\endcsname{34.0}
\expandafter\def\csname res@haiku-v3-test_easy-best-runs\endcsname{34/35/33}
\expandafter\def\csname res@haiku-v3-test_easy-best-of\endcsname{35}
\expandafter\def\csname res@haiku-v3-test_easy-best-total\endcsname{102}
\expandafter\def\csname res@haiku-v3_sample1-validation-start-mean\endcsname{24.7}
\expandafter\def\csname res@haiku-v3_sample1-validation-start-runs\endcsname{24/23/27}
\expandafter\def\csname res@haiku-v3_sample1-validation-start-of\endcsname{35}
\expandafter\def\csname res@haiku-v3_sample1-validation-start-total\endcsname{74}
\expandafter\def\csname res@haiku-v3_sample1-validation-s0-epoch1-mean\endcsname{31.3}
\expandafter\def\csname res@haiku-v3_sample1-validation-s0-epoch1-runs\endcsname{32/27/35}
\expandafter\def\csname res@haiku-v3_sample1-validation-s0-epoch1-of\endcsname{35}
\expandafter\def\csname res@haiku-v3_sample1-validation-s0-epoch1-total\endcsname{94}
\expandafter\def\csname res@haiku-v3_sample1-validation-s0-epoch2-mean\endcsname{31.7}
\expandafter\def\csname res@haiku-v3_sample1-validation-s0-epoch2-runs\endcsname{33/29/33}
\expandafter\def\csname res@haiku-v3_sample1-validation-s0-epoch2-of\endcsname{35}
\expandafter\def\csname res@haiku-v3_sample1-validation-s0-epoch2-total\endcsname{95}
\expandafter\def\csname res@haiku-v3_sample1-validation-s0-epoch3-mean\endcsname{31.0}
\expandafter\def\csname res@haiku-v3_sample1-validation-s0-epoch3-runs\endcsname{32/31/30}
\expandafter\def\csname res@haiku-v3_sample1-validation-s0-epoch3-of\endcsname{35}
\expandafter\def\csname res@haiku-v3_sample1-validation-s0-epoch3-total\endcsname{93}
\expandafter\def\csname res@haiku-v3_sample1-test_hard-start-mean\endcsname{20.3}
\expandafter\def\csname res@haiku-v3_sample1-test_hard-start-runs\endcsname{23/20/18}
\expandafter\def\csname res@haiku-v3_sample1-test_hard-start-of\endcsname{35}
\expandafter\def\csname res@haiku-v3_sample1-test_hard-start-total\endcsname{61}
\expandafter\def\csname res@haiku-v3_sample1-test_hard-best-mean\endcsname{28.3}
\expandafter\def\csname res@haiku-v3_sample1-test_hard-best-runs\endcsname{27/30/28}
\expandafter\def\csname res@haiku-v3_sample1-test_hard-best-of\endcsname{35}
\expandafter\def\csname res@haiku-v3_sample1-test_hard-best-total\endcsname{85}
\expandafter\def\csname res@haiku-v3_sample1-test_easy-start-mean\endcsname{34.0}
\expandafter\def\csname res@haiku-v3_sample1-test_easy-start-runs\endcsname{35/34/33}
\expandafter\def\csname res@haiku-v3_sample1-test_easy-start-of\endcsname{35}
\expandafter\def\csname res@haiku-v3_sample1-test_easy-start-total\endcsname{102}
\expandafter\def\csname res@haiku-v3_sample1-test_easy-best-mean\endcsname{34.0}
\expandafter\def\csname res@haiku-v3_sample1-test_easy-best-runs\endcsname{33/35/34}
\expandafter\def\csname res@haiku-v3_sample1-test_easy-best-of\endcsname{35}
\expandafter\def\csname res@haiku-v3_sample1-test_easy-best-total\endcsname{102}
\expandafter\def\csname res@haiku-v4-validation-start-mean\endcsname{24.7}
\expandafter\def\csname res@haiku-v4-validation-start-runs\endcsname{24/23/27}
\expandafter\def\csname res@haiku-v4-validation-start-of\endcsname{35}
\expandafter\def\csname res@haiku-v4-validation-start-total\endcsname{74}
\expandafter\def\csname res@haiku-v4-validation-s0-epoch1-mean\endcsname{30.0}
\expandafter\def\csname res@haiku-v4-validation-s0-epoch1-runs\endcsname{29/32/29}
\expandafter\def\csname res@haiku-v4-validation-s0-epoch1-of\endcsname{35}
\expandafter\def\csname res@haiku-v4-validation-s0-epoch1-total\endcsname{90}
\expandafter\def\csname res@haiku-v4-validation-s0-epoch2-mean\endcsname{32.3}
\expandafter\def\csname res@haiku-v4-validation-s0-epoch2-runs\endcsname{32/31/34}
\expandafter\def\csname res@haiku-v4-validation-s0-epoch2-of\endcsname{35}
\expandafter\def\csname res@haiku-v4-validation-s0-epoch2-total\endcsname{97}
\expandafter\def\csname res@haiku-v4-validation-s0-epoch3-mean\endcsname{32.7}
\expandafter\def\csname res@haiku-v4-validation-s0-epoch3-runs\endcsname{32/33/33}
\expandafter\def\csname res@haiku-v4-validation-s0-epoch3-of\endcsname{35}
\expandafter\def\csname res@haiku-v4-validation-s0-epoch3-total\endcsname{98}
\expandafter\def\csname res@haiku-v4-test_hard-start-mean\endcsname{20.3}
\expandafter\def\csname res@haiku-v4-test_hard-start-runs\endcsname{23/20/18}
\expandafter\def\csname res@haiku-v4-test_hard-start-of\endcsname{35}
\expandafter\def\csname res@haiku-v4-test_hard-start-total\endcsname{61}
\expandafter\def\csname res@haiku-v4-test_hard-best-mean\endcsname{29.0}
\expandafter\def\csname res@haiku-v4-test_hard-best-runs\endcsname{28/28/31}
\expandafter\def\csname res@haiku-v4-test_hard-best-of\endcsname{35}
\expandafter\def\csname res@haiku-v4-test_hard-best-total\endcsname{87}
\expandafter\def\csname res@haiku-v4-test_easy-start-mean\endcsname{34.0}
\expandafter\def\csname res@haiku-v4-test_easy-start-runs\endcsname{35/34/33}
\expandafter\def\csname res@haiku-v4-test_easy-start-of\endcsname{35}
\expandafter\def\csname res@haiku-v4-test_easy-start-total\endcsname{102}
\expandafter\def\csname res@haiku-v4-test_easy-best-mean\endcsname{35.0}
\expandafter\def\csname res@haiku-v4-test_easy-best-runs\endcsname{35/35/35}
\expandafter\def\csname res@haiku-v4-test_easy-best-of\endcsname{35}
\expandafter\def\csname res@haiku-v4-test_easy-best-total\endcsname{105}
\expandafter\def\csname res@luna-v1-validation-start-mean\endcsname{16.7}
\expandafter\def\csname res@luna-v1-validation-start-runs\endcsname{18/15/17}
\expandafter\def\csname res@luna-v1-validation-start-of\endcsname{35}
\expandafter\def\csname res@luna-v1-validation-start-total\endcsname{50}
\expandafter\def\csname res@luna-v1-validation-s0-epoch1-mean\endcsname{17.3}
\expandafter\def\csname res@luna-v1-validation-s0-epoch1-runs\endcsname{17/18/17}
\expandafter\def\csname res@luna-v1-validation-s0-epoch1-of\endcsname{35}
\expandafter\def\csname res@luna-v1-validation-s0-epoch1-total\endcsname{52}
\expandafter\def\csname res@luna-v1-validation-s0-epoch2-mean\endcsname{17.3}
\expandafter\def\csname res@luna-v1-validation-s0-epoch2-runs\endcsname{17/18/17}
\expandafter\def\csname res@luna-v1-validation-s0-epoch2-of\endcsname{35}
\expandafter\def\csname res@luna-v1-validation-s0-epoch2-total\endcsname{52}
\expandafter\def\csname res@luna-v1-validation-s0-epoch3-mean\endcsname{22.0}
\expandafter\def\csname res@luna-v1-validation-s0-epoch3-runs\endcsname{22/22/22}
\expandafter\def\csname res@luna-v1-validation-s0-epoch3-of\endcsname{35}
\expandafter\def\csname res@luna-v1-validation-s0-epoch3-total\endcsname{66}
\expandafter\def\csname res@luna-v1-test_hard-start-mean\endcsname{13.3}
\expandafter\def\csname res@luna-v1-test_hard-start-runs\endcsname{13/14/13}
\expandafter\def\csname res@luna-v1-test_hard-start-of\endcsname{35}
\expandafter\def\csname res@luna-v1-test_hard-start-total\endcsname{40}
\expandafter\def\csname res@luna-v1-test_hard-best-mean\endcsname{18.7}
\expandafter\def\csname res@luna-v1-test_hard-best-runs\endcsname{19/21/16}
\expandafter\def\csname res@luna-v1-test_hard-best-of\endcsname{35}
\expandafter\def\csname res@luna-v1-test_hard-best-total\endcsname{56}
\expandafter\def\csname res@luna-v1-test_easy-start-mean\endcsname{33.7}
\expandafter\def\csname res@luna-v1-test_easy-start-runs\endcsname{33/35/33}
\expandafter\def\csname res@luna-v1-test_easy-start-of\endcsname{35}
\expandafter\def\csname res@luna-v1-test_easy-start-total\endcsname{101}
\expandafter\def\csname res@luna-v1-test_easy-best-mean\endcsname{31.3}
\expandafter\def\csname res@luna-v1-test_easy-best-runs\endcsname{32/32/30}
\expandafter\def\csname res@luna-v1-test_easy-best-of\endcsname{35}
\expandafter\def\csname res@luna-v1-test_easy-best-total\endcsname{94}
\expandafter\def\csname res@luna-v3-validation-start-mean\endcsname{16.7}
\expandafter\def\csname res@luna-v3-validation-start-runs\endcsname{18/15/17}
\expandafter\def\csname res@luna-v3-validation-start-of\endcsname{35}
\expandafter\def\csname res@luna-v3-validation-start-total\endcsname{50}
\expandafter\def\csname res@luna-v3-validation-s0-epoch1-mean\endcsname{22.0}
\expandafter\def\csname res@luna-v3-validation-s0-epoch1-runs\endcsname{21/22/23}
\expandafter\def\csname res@luna-v3-validation-s0-epoch1-of\endcsname{35}
\expandafter\def\csname res@luna-v3-validation-s0-epoch1-total\endcsname{66}
\expandafter\def\csname res@luna-v3-validation-s0-epoch2-mean\endcsname{21.3}
\expandafter\def\csname res@luna-v3-validation-s0-epoch2-runs\endcsname{20/21/23}
\expandafter\def\csname res@luna-v3-validation-s0-epoch2-of\endcsname{35}
\expandafter\def\csname res@luna-v3-validation-s0-epoch2-total\endcsname{64}
\expandafter\def\csname res@luna-v3-validation-s0-epoch3-mean\endcsname{24.0}
\expandafter\def\csname res@luna-v3-validation-s0-epoch3-runs\endcsname{25/25/22}
\expandafter\def\csname res@luna-v3-validation-s0-epoch3-of\endcsname{35}
\expandafter\def\csname res@luna-v3-validation-s0-epoch3-total\endcsname{72}
\expandafter\def\csname res@luna-v3-test_hard-start-mean\endcsname{13.3}
\expandafter\def\csname res@luna-v3-test_hard-start-runs\endcsname{13/14/13}
\expandafter\def\csname res@luna-v3-test_hard-start-of\endcsname{35}
\expandafter\def\csname res@luna-v3-test_hard-start-total\endcsname{40}
\expandafter\def\csname res@luna-v3-test_hard-best-mean\endcsname{25.0}
\expandafter\def\csname res@luna-v3-test_hard-best-runs\endcsname{24/24/27}
\expandafter\def\csname res@luna-v3-test_hard-best-of\endcsname{35}
\expandafter\def\csname res@luna-v3-test_hard-best-total\endcsname{75}
\expandafter\def\csname res@luna-v3-test_easy-start-mean\endcsname{33.7}
\expandafter\def\csname res@luna-v3-test_easy-start-runs\endcsname{33/35/33}
\expandafter\def\csname res@luna-v3-test_easy-start-of\endcsname{35}
\expandafter\def\csname res@luna-v3-test_easy-start-total\endcsname{101}
\expandafter\def\csname res@luna-v3-test_easy-best-mean\endcsname{32.0}
\expandafter\def\csname res@luna-v3-test_easy-best-runs\endcsname{33/31/32}
\expandafter\def\csname res@luna-v3-test_easy-best-of\endcsname{35}
\expandafter\def\csname res@luna-v3-test_easy-best-total\endcsname{96}
\expandafter\def\csname res@luna-v3_sample1-validation-start-mean\endcsname{16.7}
\expandafter\def\csname res@luna-v3_sample1-validation-start-runs\endcsname{18/15/17}
\expandafter\def\csname res@luna-v3_sample1-validation-start-of\endcsname{35}
\expandafter\def\csname res@luna-v3_sample1-validation-start-total\endcsname{50}
\expandafter\def\csname res@luna-v3_sample1-validation-s0-epoch1-mean\endcsname{20.7}
\expandafter\def\csname res@luna-v3_sample1-validation-s0-epoch1-runs\endcsname{22/21/19}
\expandafter\def\csname res@luna-v3_sample1-validation-s0-epoch1-of\endcsname{35}
\expandafter\def\csname res@luna-v3_sample1-validation-s0-epoch1-total\endcsname{62}
\expandafter\def\csname res@luna-v3_sample1-validation-s0-epoch2-mean\endcsname{20.3}
\expandafter\def\csname res@luna-v3_sample1-validation-s0-epoch2-runs\endcsname{18/21/22}
\expandafter\def\csname res@luna-v3_sample1-validation-s0-epoch2-of\endcsname{35}
\expandafter\def\csname res@luna-v3_sample1-validation-s0-epoch2-total\endcsname{61}
\expandafter\def\csname res@luna-v3_sample1-validation-s0-epoch3-mean\endcsname{25.7}
\expandafter\def\csname res@luna-v3_sample1-validation-s0-epoch3-runs\endcsname{26/24/27}
\expandafter\def\csname res@luna-v3_sample1-validation-s0-epoch3-of\endcsname{35}
\expandafter\def\csname res@luna-v3_sample1-validation-s0-epoch3-total\endcsname{77}
\expandafter\def\csname res@luna-v3_sample1-test_hard-start-mean\endcsname{13.3}
\expandafter\def\csname res@luna-v3_sample1-test_hard-start-runs\endcsname{13/14/13}
\expandafter\def\csname res@luna-v3_sample1-test_hard-start-of\endcsname{35}
\expandafter\def\csname res@luna-v3_sample1-test_hard-start-total\endcsname{40}
\expandafter\def\csname res@luna-v3_sample1-test_hard-best-mean\endcsname{21.3}
\expandafter\def\csname res@luna-v3_sample1-test_hard-best-runs\endcsname{22/18/24}
\expandafter\def\csname res@luna-v3_sample1-test_hard-best-of\endcsname{35}
\expandafter\def\csname res@luna-v3_sample1-test_hard-best-total\endcsname{64}
\expandafter\def\csname res@luna-v3_sample1-test_easy-start-mean\endcsname{33.7}
\expandafter\def\csname res@luna-v3_sample1-test_easy-start-runs\endcsname{33/35/33}
\expandafter\def\csname res@luna-v3_sample1-test_easy-start-of\endcsname{35}
\expandafter\def\csname res@luna-v3_sample1-test_easy-start-total\endcsname{101}
\expandafter\def\csname res@luna-v3_sample1-test_easy-best-mean\endcsname{33.7}
\expandafter\def\csname res@luna-v3_sample1-test_easy-best-runs\endcsname{35/32/34}
\expandafter\def\csname res@luna-v3_sample1-test_easy-best-of\endcsname{35}
\expandafter\def\csname res@luna-v3_sample1-test_easy-best-total\endcsname{101}
\expandafter\def\csname res@luna-v4_full_memory-validation-start-mean\endcsname{16.7}
\expandafter\def\csname res@luna-v4_full_memory-validation-start-runs\endcsname{17/16/17}
\expandafter\def\csname res@luna-v4_full_memory-validation-start-of\endcsname{35}
\expandafter\def\csname res@luna-v4_full_memory-validation-start-total\endcsname{50}
\expandafter\def\csname res@luna-v4_full_memory-validation-s0-epoch1-mean\endcsname{20.0}
\expandafter\def\csname res@luna-v4_full_memory-validation-s0-epoch1-runs\endcsname{19/21/20}
\expandafter\def\csname res@luna-v4_full_memory-validation-s0-epoch1-of\endcsname{35}
\expandafter\def\csname res@luna-v4_full_memory-validation-s0-epoch1-total\endcsname{60}
\expandafter\def\csname res@luna-v4_full_memory-validation-s0-epoch2-mean\endcsname{21.0}
\expandafter\def\csname res@luna-v4_full_memory-validation-s0-epoch2-runs\endcsname{22/22/19}
\expandafter\def\csname res@luna-v4_full_memory-validation-s0-epoch2-of\endcsname{35}
\expandafter\def\csname res@luna-v4_full_memory-validation-s0-epoch2-total\endcsname{63}
\expandafter\def\csname res@luna-v4_full_memory-validation-s0-epoch3-mean\endcsname{23.7}
\expandafter\def\csname res@luna-v4_full_memory-validation-s0-epoch3-runs\endcsname{23/24/24}
\expandafter\def\csname res@luna-v4_full_memory-validation-s0-epoch3-of\endcsname{35}
\expandafter\def\csname res@luna-v4_full_memory-validation-s0-epoch3-total\endcsname{71}
\expandafter\def\csname res@luna-v4_full_memory-test_hard-start-mean\endcsname{15.0}
\expandafter\def\csname res@luna-v4_full_memory-test_hard-start-runs\endcsname{16/14/15}
\expandafter\def\csname res@luna-v4_full_memory-test_hard-start-of\endcsname{35}
\expandafter\def\csname res@luna-v4_full_memory-test_hard-start-total\endcsname{45}
\expandafter\def\csname res@luna-v4_full_memory-test_hard-best-mean\endcsname{23.0}
\expandafter\def\csname res@luna-v4_full_memory-test_hard-best-runs\endcsname{24/22/23}
\expandafter\def\csname res@luna-v4_full_memory-test_hard-best-of\endcsname{35}
\expandafter\def\csname res@luna-v4_full_memory-test_hard-best-total\endcsname{69}
\expandafter\def\csname res@luna-v4_full_memory-test_easy-start-mean\endcsname{32.3}
\expandafter\def\csname res@luna-v4_full_memory-test_easy-start-runs\endcsname{34/30/33}
\expandafter\def\csname res@luna-v4_full_memory-test_easy-start-of\endcsname{35}
\expandafter\def\csname res@luna-v4_full_memory-test_easy-start-total\endcsname{97}
\expandafter\def\csname res@luna-v4_full_memory-test_easy-best-mean\endcsname{33.0}
\expandafter\def\csname res@luna-v4_full_memory-test_easy-best-runs\endcsname{33/33/33}
\expandafter\def\csname res@luna-v4_full_memory-test_easy-best-of\endcsname{35}
\expandafter\def\csname res@luna-v4_full_memory-test_easy-best-total\endcsname{99}
\expandafter\def\csname res@luna-v4_partial_memory-validation-start-mean\endcsname{16.7}
\expandafter\def\csname res@luna-v4_partial_memory-validation-start-runs\endcsname{18/15/17}
\expandafter\def\csname res@luna-v4_partial_memory-validation-start-of\endcsname{35}
\expandafter\def\csname res@luna-v4_partial_memory-validation-start-total\endcsname{50}
\expandafter\def\csname res@luna-v4_partial_memory-validation-s0-epoch1-mean\endcsname{21.3}
\expandafter\def\csname res@luna-v4_partial_memory-validation-s0-epoch1-runs\endcsname{18/24/22}
\expandafter\def\csname res@luna-v4_partial_memory-validation-s0-epoch1-of\endcsname{35}
\expandafter\def\csname res@luna-v4_partial_memory-validation-s0-epoch1-total\endcsname{64}
\expandafter\def\csname res@luna-v4_partial_memory-validation-s0-epoch2-mean\endcsname{21.0}
\expandafter\def\csname res@luna-v4_partial_memory-validation-s0-epoch2-runs\endcsname{20/22/21}
\expandafter\def\csname res@luna-v4_partial_memory-validation-s0-epoch2-of\endcsname{35}
\expandafter\def\csname res@luna-v4_partial_memory-validation-s0-epoch2-total\endcsname{63}
\expandafter\def\csname res@luna-v4_partial_memory-validation-s0-epoch3-mean\endcsname{24.3}
\expandafter\def\csname res@luna-v4_partial_memory-validation-s0-epoch3-runs\endcsname{24/23/26}
\expandafter\def\csname res@luna-v4_partial_memory-validation-s0-epoch3-of\endcsname{35}
\expandafter\def\csname res@luna-v4_partial_memory-validation-s0-epoch3-total\endcsname{73}
\expandafter\def\csname res@luna-v4_partial_memory-test_hard-start-mean\endcsname{13.3}
\expandafter\def\csname res@luna-v4_partial_memory-test_hard-start-runs\endcsname{13/14/13}
\expandafter\def\csname res@luna-v4_partial_memory-test_hard-start-of\endcsname{35}
\expandafter\def\csname res@luna-v4_partial_memory-test_hard-start-total\endcsname{40}
\expandafter\def\csname res@luna-v4_partial_memory-test_hard-best-mean\endcsname{21.7}
\expandafter\def\csname res@luna-v4_partial_memory-test_hard-best-runs\endcsname{23/20/22}
\expandafter\def\csname res@luna-v4_partial_memory-test_hard-best-of\endcsname{35}
\expandafter\def\csname res@luna-v4_partial_memory-test_hard-best-total\endcsname{65}
\expandafter\def\csname res@luna-v4_partial_memory-test_easy-start-mean\endcsname{33.7}
\expandafter\def\csname res@luna-v4_partial_memory-test_easy-start-runs\endcsname{33/35/33}
\expandafter\def\csname res@luna-v4_partial_memory-test_easy-start-of\endcsname{35}
\expandafter\def\csname res@luna-v4_partial_memory-test_easy-start-total\endcsname{101}
\expandafter\def\csname res@luna-v4_partial_memory-test_easy-best-mean\endcsname{33.3}
\expandafter\def\csname res@luna-v4_partial_memory-test_easy-best-runs\endcsname{33/33/34}
\expandafter\def\csname res@luna-v4_partial_memory-test_easy-best-of\endcsname{35}
\expandafter\def\csname res@luna-v4_partial_memory-test_easy-best-total\endcsname{100}
\expandafter\def\csname res@qwen-v1-validation-start-mean\endcsname{20.0}
\expandafter\def\csname res@qwen-v1-validation-start-runs\endcsname{18/22/20}
\expandafter\def\csname res@qwen-v1-validation-start-of\endcsname{35}
\expandafter\def\csname res@qwen-v1-validation-start-total\endcsname{60}
\expandafter\def\csname res@qwen-v1-validation-s0-epoch1-mean\endcsname{22.7}
\expandafter\def\csname res@qwen-v1-validation-s0-epoch1-runs\endcsname{23/25/20}
\expandafter\def\csname res@qwen-v1-validation-s0-epoch1-of\endcsname{35}
\expandafter\def\csname res@qwen-v1-validation-s0-epoch1-total\endcsname{68}
\expandafter\def\csname res@qwen-v1-validation-s0-epoch2-mean\endcsname{26.0}
\expandafter\def\csname res@qwen-v1-validation-s0-epoch2-runs\endcsname{26/26/26}
\expandafter\def\csname res@qwen-v1-validation-s0-epoch2-of\endcsname{35}
\expandafter\def\csname res@qwen-v1-validation-s0-epoch2-total\endcsname{78}
\expandafter\def\csname res@qwen-v1-validation-s0-epoch3-mean\endcsname{25.7}
\expandafter\def\csname res@qwen-v1-validation-s0-epoch3-runs\endcsname{29/24/24}
\expandafter\def\csname res@qwen-v1-validation-s0-epoch3-of\endcsname{35}
\expandafter\def\csname res@qwen-v1-validation-s0-epoch3-total\endcsname{77}
\expandafter\def\csname res@qwen-v1-test_hard-start-mean\endcsname{18.7}
\expandafter\def\csname res@qwen-v1-test_hard-start-runs\endcsname{23/16/17}
\expandafter\def\csname res@qwen-v1-test_hard-start-of\endcsname{35}
\expandafter\def\csname res@qwen-v1-test_hard-start-total\endcsname{56}
\expandafter\def\csname res@qwen-v1-test_hard-best-mean\endcsname{25.0}
\expandafter\def\csname res@qwen-v1-test_hard-best-runs\endcsname{24/25/26}
\expandafter\def\csname res@qwen-v1-test_hard-best-of\endcsname{35}
\expandafter\def\csname res@qwen-v1-test_hard-best-total\endcsname{75}
\expandafter\def\csname res@qwen-v1-test_easy-start-mean\endcsname{30.3}
\expandafter\def\csname res@qwen-v1-test_easy-start-runs\endcsname{30/29/32}
\expandafter\def\csname res@qwen-v1-test_easy-start-of\endcsname{35}
\expandafter\def\csname res@qwen-v1-test_easy-start-total\endcsname{91}
\expandafter\def\csname res@qwen-v1-test_easy-best-mean\endcsname{32.7}
\expandafter\def\csname res@qwen-v1-test_easy-best-runs\endcsname{34/32/32}
\expandafter\def\csname res@qwen-v1-test_easy-best-of\endcsname{35}
\expandafter\def\csname res@qwen-v1-test_easy-best-total\endcsname{98}
\expandafter\def\csname res@qwen-v3-validation-start-mean\endcsname{20.0}
\expandafter\def\csname res@qwen-v3-validation-start-runs\endcsname{18/22/20}
\expandafter\def\csname res@qwen-v3-validation-start-of\endcsname{35}
\expandafter\def\csname res@qwen-v3-validation-start-total\endcsname{60}
\expandafter\def\csname res@qwen-v3-validation-s0-epoch1-mean\endcsname{27.3}
\expandafter\def\csname res@qwen-v3-validation-s0-epoch1-runs\endcsname{29/23/30}
\expandafter\def\csname res@qwen-v3-validation-s0-epoch1-of\endcsname{35}
\expandafter\def\csname res@qwen-v3-validation-s0-epoch1-total\endcsname{82}
\expandafter\def\csname res@qwen-v3-validation-s0-epoch2-mean\endcsname{26.7}
\expandafter\def\csname res@qwen-v3-validation-s0-epoch2-runs\endcsname{28/28/24}
\expandafter\def\csname res@qwen-v3-validation-s0-epoch2-of\endcsname{35}
\expandafter\def\csname res@qwen-v3-validation-s0-epoch2-total\endcsname{80}
\expandafter\def\csname res@qwen-v3-validation-s0-epoch3-mean\endcsname{28.0}
\expandafter\def\csname res@qwen-v3-validation-s0-epoch3-runs\endcsname{29/28/27}
\expandafter\def\csname res@qwen-v3-validation-s0-epoch3-of\endcsname{35}
\expandafter\def\csname res@qwen-v3-validation-s0-epoch3-total\endcsname{84}
\expandafter\def\csname res@qwen-v3-test_hard-start-mean\endcsname{18.7}
\expandafter\def\csname res@qwen-v3-test_hard-start-runs\endcsname{23/16/17}
\expandafter\def\csname res@qwen-v3-test_hard-start-of\endcsname{35}
\expandafter\def\csname res@qwen-v3-test_hard-start-total\endcsname{56}
\expandafter\def\csname res@qwen-v3-test_hard-best-mean\endcsname{23.7}
\expandafter\def\csname res@qwen-v3-test_hard-best-runs\endcsname{24/27/20}
\expandafter\def\csname res@qwen-v3-test_hard-best-of\endcsname{35}
\expandafter\def\csname res@qwen-v3-test_hard-best-total\endcsname{71}
\expandafter\def\csname res@qwen-v3-test_easy-start-mean\endcsname{30.7}
\expandafter\def\csname res@qwen-v3-test_easy-start-runs\endcsname{30/31/31}
\expandafter\def\csname res@qwen-v3-test_easy-start-of\endcsname{35}
\expandafter\def\csname res@qwen-v3-test_easy-start-total\endcsname{92}
\expandafter\def\csname res@qwen-v3-test_easy-best-mean\endcsname{34.0}
\expandafter\def\csname res@qwen-v3-test_easy-best-runs\endcsname{34/34/34}
\expandafter\def\csname res@qwen-v3-test_easy-best-of\endcsname{35}
\expandafter\def\csname res@qwen-v3-test_easy-best-total\endcsname{102}
\expandafter\def\csname res@qwen-v3_qwen_improver-validation-start-mean\endcsname{20.7}
\expandafter\def\csname res@qwen-v3_qwen_improver-validation-start-runs\endcsname{20/20/22}
\expandafter\def\csname res@qwen-v3_qwen_improver-validation-start-of\endcsname{35}
\expandafter\def\csname res@qwen-v3_qwen_improver-validation-start-total\endcsname{62}
\expandafter\def\csname res@qwen-v3_qwen_improver-validation-s0-epoch1-mean\endcsname{18.3}
\expandafter\def\csname res@qwen-v3_qwen_improver-validation-s0-epoch1-runs\endcsname{20/17/18}
\expandafter\def\csname res@qwen-v3_qwen_improver-validation-s0-epoch1-of\endcsname{35}
\expandafter\def\csname res@qwen-v3_qwen_improver-validation-s0-epoch1-total\endcsname{55}
\expandafter\def\csname res@qwen-v3_qwen_improver-validation-s0-epoch2-mean\endcsname{21.0}
\expandafter\def\csname res@qwen-v3_qwen_improver-validation-s0-epoch2-runs\endcsname{20/17/26}
\expandafter\def\csname res@qwen-v3_qwen_improver-validation-s0-epoch2-of\endcsname{35}
\expandafter\def\csname res@qwen-v3_qwen_improver-validation-s0-epoch2-total\endcsname{63}
\expandafter\def\csname res@qwen-v3_qwen_improver-validation-s0-epoch3-mean\endcsname{20.0}
\expandafter\def\csname res@qwen-v3_qwen_improver-validation-s0-epoch3-runs\endcsname{18/18/24}
\expandafter\def\csname res@qwen-v3_qwen_improver-validation-s0-epoch3-of\endcsname{35}
\expandafter\def\csname res@qwen-v3_qwen_improver-validation-s0-epoch3-total\endcsname{60}
\expandafter\def\csname res@qwen-v3_qwen_improver-test_hard-start-mean\endcsname{17.0}
\expandafter\def\csname res@qwen-v3_qwen_improver-test_hard-start-runs\endcsname{15/19/17}
\expandafter\def\csname res@qwen-v3_qwen_improver-test_hard-start-of\endcsname{35}
\expandafter\def\csname res@qwen-v3_qwen_improver-test_hard-start-total\endcsname{51}
\expandafter\def\csname res@qwen-v3_qwen_improver-test_hard-best-mean\endcsname{12.7}
\expandafter\def\csname res@qwen-v3_qwen_improver-test_hard-best-runs\endcsname{14/11/13}
\expandafter\def\csname res@qwen-v3_qwen_improver-test_hard-best-of\endcsname{35}
\expandafter\def\csname res@qwen-v3_qwen_improver-test_hard-best-total\endcsname{38}
\expandafter\def\csname res@qwen-v3_qwen_improver-test_easy-start-mean\endcsname{32.3}
\expandafter\def\csname res@qwen-v3_qwen_improver-test_easy-start-runs\endcsname{32/32/33}
\expandafter\def\csname res@qwen-v3_qwen_improver-test_easy-start-of\endcsname{35}
\expandafter\def\csname res@qwen-v3_qwen_improver-test_easy-start-total\endcsname{97}
\expandafter\def\csname res@qwen-v3_qwen_improver-test_easy-best-mean\endcsname{31.3}
\expandafter\def\csname res@qwen-v3_qwen_improver-test_easy-best-runs\endcsname{30/32/32}
\expandafter\def\csname res@qwen-v3_qwen_improver-test_easy-best-of\endcsname{35}
\expandafter\def\csname res@qwen-v3_qwen_improver-test_easy-best-total\endcsname{94}
\expandafter\def\csname res@qwen-v3_sample1-validation-start-mean\endcsname{20.0}
\expandafter\def\csname res@qwen-v3_sample1-validation-start-runs\endcsname{18/22/20}
\expandafter\def\csname res@qwen-v3_sample1-validation-start-of\endcsname{35}
\expandafter\def\csname res@qwen-v3_sample1-validation-start-total\endcsname{60}
\expandafter\def\csname res@qwen-v3_sample1-validation-s0-epoch1-mean\endcsname{26.0}
\expandafter\def\csname res@qwen-v3_sample1-validation-s0-epoch1-runs\endcsname{29/20/29}
\expandafter\def\csname res@qwen-v3_sample1-validation-s0-epoch1-of\endcsname{35}
\expandafter\def\csname res@qwen-v3_sample1-validation-s0-epoch1-total\endcsname{78}
\expandafter\def\csname res@qwen-v3_sample1-validation-s0-epoch2-mean\endcsname{27.0}
\expandafter\def\csname res@qwen-v3_sample1-validation-s0-epoch2-runs\endcsname{26/28/27}
\expandafter\def\csname res@qwen-v3_sample1-validation-s0-epoch2-of\endcsname{35}
\expandafter\def\csname res@qwen-v3_sample1-validation-s0-epoch2-total\endcsname{81}
\expandafter\def\csname res@qwen-v3_sample1-validation-s0-epoch3-mean\endcsname{30.3}
\expandafter\def\csname res@qwen-v3_sample1-validation-s0-epoch3-runs\endcsname{32/31/28}
\expandafter\def\csname res@qwen-v3_sample1-validation-s0-epoch3-of\endcsname{35}
\expandafter\def\csname res@qwen-v3_sample1-validation-s0-epoch3-total\endcsname{91}
\expandafter\def\csname res@qwen-v3_sample1-test_hard-start-mean\endcsname{18.7}
\expandafter\def\csname res@qwen-v3_sample1-test_hard-start-runs\endcsname{23/16/17}
\expandafter\def\csname res@qwen-v3_sample1-test_hard-start-of\endcsname{35}
\expandafter\def\csname res@qwen-v3_sample1-test_hard-start-total\endcsname{56}
\expandafter\def\csname res@qwen-v3_sample1-test_hard-best-mean\endcsname{28.0}
\expandafter\def\csname res@qwen-v3_sample1-test_hard-best-runs\endcsname{24/29/31}
\expandafter\def\csname res@qwen-v3_sample1-test_hard-best-of\endcsname{35}
\expandafter\def\csname res@qwen-v3_sample1-test_hard-best-total\endcsname{84}
\expandafter\def\csname res@qwen-v3_sample1-test_easy-start-mean\endcsname{30.3}
\expandafter\def\csname res@qwen-v3_sample1-test_easy-start-runs\endcsname{30/29/32}
\expandafter\def\csname res@qwen-v3_sample1-test_easy-start-of\endcsname{35}
\expandafter\def\csname res@qwen-v3_sample1-test_easy-start-total\endcsname{91}
\expandafter\def\csname res@qwen-v3_sample1-test_easy-best-mean\endcsname{32.3}
\expandafter\def\csname res@qwen-v3_sample1-test_easy-best-runs\endcsname{32/33/32}
\expandafter\def\csname res@qwen-v3_sample1-test_easy-best-of\endcsname{35}
\expandafter\def\csname res@qwen-v3_sample1-test_easy-best-total\endcsname{97}
\expandafter\def\csname res@qwen-v4-validation-start-mean\endcsname{19.7}
\expandafter\def\csname res@qwen-v4-validation-start-runs\endcsname{20/17/22}
\expandafter\def\csname res@qwen-v4-validation-start-of\endcsname{35}
\expandafter\def\csname res@qwen-v4-validation-start-total\endcsname{59}
\expandafter\def\csname res@qwen-v4-validation-s0-epoch1-mean\endcsname{24.3}
\expandafter\def\csname res@qwen-v4-validation-s0-epoch1-runs\endcsname{26/23/24}
\expandafter\def\csname res@qwen-v4-validation-s0-epoch1-of\endcsname{35}
\expandafter\def\csname res@qwen-v4-validation-s0-epoch1-total\endcsname{73}
\expandafter\def\csname res@qwen-v4-validation-s0-epoch2-mean\endcsname{24.0}
\expandafter\def\csname res@qwen-v4-validation-s0-epoch2-runs\endcsname{22/24/26}
\expandafter\def\csname res@qwen-v4-validation-s0-epoch2-of\endcsname{35}
\expandafter\def\csname res@qwen-v4-validation-s0-epoch2-total\endcsname{72}
\expandafter\def\csname res@qwen-v4-validation-s0-epoch3-mean\endcsname{19.3}
\expandafter\def\csname res@qwen-v4-validation-s0-epoch3-runs\endcsname{21/17/20}
\expandafter\def\csname res@qwen-v4-validation-s0-epoch3-of\endcsname{35}
\expandafter\def\csname res@qwen-v4-validation-s0-epoch3-total\endcsname{58}
\expandafter\def\csname res@qwen-v4-test_hard-start-mean\endcsname{16.0}
\expandafter\def\csname res@qwen-v4-test_hard-start-runs\endcsname{15/15/18}
\expandafter\def\csname res@qwen-v4-test_hard-start-of\endcsname{35}
\expandafter\def\csname res@qwen-v4-test_hard-start-total\endcsname{48}
\expandafter\def\csname res@qwen-v4-test_hard-best-mean\endcsname{20.7}
\expandafter\def\csname res@qwen-v4-test_hard-best-runs\endcsname{18/21/23}
\expandafter\def\csname res@qwen-v4-test_hard-best-of\endcsname{35}
\expandafter\def\csname res@qwen-v4-test_hard-best-total\endcsname{62}
\expandafter\def\csname res@qwen-v4-test_easy-start-mean\endcsname{30.0}
\expandafter\def\csname res@qwen-v4-test_easy-start-runs\endcsname{31/31/28}
\expandafter\def\csname res@qwen-v4-test_easy-start-of\endcsname{35}
\expandafter\def\csname res@qwen-v4-test_easy-start-total\endcsname{90}
\expandafter\def\csname res@qwen-v4-test_easy-best-mean\endcsname{32.7}
\expandafter\def\csname res@qwen-v4-test_easy-best-runs\endcsname{33/32/33}
\expandafter\def\csname res@qwen-v4-test_easy-best-of\endcsname{35}
\expandafter\def\csname res@qwen-v4-test_easy-best-total\endcsname{98}
\expandafter\def\csname res@qwen-v4_sample1-validation-start-mean\endcsname{20.0}
\expandafter\def\csname res@qwen-v4_sample1-validation-start-runs\endcsname{18/22/20}
\expandafter\def\csname res@qwen-v4_sample1-validation-start-of\endcsname{35}
\expandafter\def\csname res@qwen-v4_sample1-validation-start-total\endcsname{60}
\expandafter\def\csname res@qwen-v4_sample1-validation-s0-epoch1-mean\endcsname{26.7}
\expandafter\def\csname res@qwen-v4_sample1-validation-s0-epoch1-runs\endcsname{27/27/26}
\expandafter\def\csname res@qwen-v4_sample1-validation-s0-epoch1-of\endcsname{35}
\expandafter\def\csname res@qwen-v4_sample1-validation-s0-epoch1-total\endcsname{80}
\expandafter\def\csname res@qwen-v4_sample1-validation-s0-epoch2-mean\endcsname{25.7}
\expandafter\def\csname res@qwen-v4_sample1-validation-s0-epoch2-runs\endcsname{25/26/26}
\expandafter\def\csname res@qwen-v4_sample1-validation-s0-epoch2-of\endcsname{35}
\expandafter\def\csname res@qwen-v4_sample1-validation-s0-epoch2-total\endcsname{77}
\expandafter\def\csname res@qwen-v4_sample1-validation-s0-epoch3-mean\endcsname{30.3}
\expandafter\def\csname res@qwen-v4_sample1-validation-s0-epoch3-runs\endcsname{31/28/32}
\expandafter\def\csname res@qwen-v4_sample1-validation-s0-epoch3-of\endcsname{35}
\expandafter\def\csname res@qwen-v4_sample1-validation-s0-epoch3-total\endcsname{91}
\expandafter\def\csname res@qwen-v4_sample1-test_hard-start-mean\endcsname{18.7}
\expandafter\def\csname res@qwen-v4_sample1-test_hard-start-runs\endcsname{23/16/17}
\expandafter\def\csname res@qwen-v4_sample1-test_hard-start-of\endcsname{35}
\expandafter\def\csname res@qwen-v4_sample1-test_hard-start-total\endcsname{56}
\expandafter\def\csname res@qwen-v4_sample1-test_hard-best-mean\endcsname{26.0}
\expandafter\def\csname res@qwen-v4_sample1-test_hard-best-runs\endcsname{32/23/23}
\expandafter\def\csname res@qwen-v4_sample1-test_hard-best-of\endcsname{35}
\expandafter\def\csname res@qwen-v4_sample1-test_hard-best-total\endcsname{78}
\expandafter\def\csname res@qwen-v4_sample1-test_easy-start-mean\endcsname{30.0}
\expandafter\def\csname res@qwen-v4_sample1-test_easy-start-runs\endcsname{30}
\expandafter\def\csname res@qwen-v4_sample1-test_easy-start-of\endcsname{35}
\expandafter\def\csname res@qwen-v4_sample1-test_easy-start-total\endcsname{30}
\expandafter\def\csname res@qwen-v4_sample1-test_easy-best-mean\endcsname{34.0}
\expandafter\def\csname res@qwen-v4_sample1-test_easy-best-runs\endcsname{34}
\expandafter\def\csname res@qwen-v4_sample1-test_easy-best-of\endcsname{35}
\expandafter\def\csname res@qwen-v4_sample1-test_easy-best-total\endcsname{34}
\expandafter\def\csname res@sol-initial_skill-test_hard-initial_skill-mean\endcsname{25.7}
\expandafter\def\csname res@sol-initial_skill-test_hard-initial_skill-runs\endcsname{26/25/26}
\expandafter\def\csname res@sol-initial_skill-test_hard-initial_skill-of\endcsname{35}
\expandafter\def\csname res@sol-initial_skill-test_hard-initial_skill-total\endcsname{77}
\expandafter\def\csname res@sol-initial_skill-test_easy-initial_skill-mean\endcsname{34.7}
\expandafter\def\csname res@sol-initial_skill-test_easy-initial_skill-runs\endcsname{34/35/35}
\expandafter\def\csname res@sol-initial_skill-test_easy-initial_skill-of\endcsname{35}
\expandafter\def\csname res@sol-initial_skill-test_easy-initial_skill-total\endcsname{104}
\expandafter\def\csname res@sonnet-initial_skill-test_hard-initial_skill-mean\endcsname{26.7}
\expandafter\def\csname res@sonnet-initial_skill-test_hard-initial_skill-runs\endcsname{28/25/27}
\expandafter\def\csname res@sonnet-initial_skill-test_hard-initial_skill-of\endcsname{35}
\expandafter\def\csname res@sonnet-initial_skill-test_hard-initial_skill-total\endcsname{80}
\expandafter\def\csname res@sonnet-initial_skill-test_easy-initial_skill-mean\endcsname{34.3}
\expandafter\def\csname res@sonnet-initial_skill-test_easy-initial_skill-runs\endcsname{34/35/34}
\expandafter\def\csname res@sonnet-initial_skill-test_easy-initial_skill-of\endcsname{35}
\expandafter\def\csname res@sonnet-initial_skill-test_easy-initial_skill-total\endcsname{103}
\expandafter\def\csname res@haiku-v1-improver-steps-measured\endcsname{10}
\expandafter\def\csname res@haiku-v1-improver-total-measured\endcsname{1703851}
\expandafter\def\csname res@haiku-v1-improver-mean-per-step\endcsname{170385}
\expandafter\def\csname res@haiku-v1-improver-total-measured-M\endcsname{1.70}
\expandafter\def\csname res@haiku-v3-improver-steps-measured\endcsname{12}
\expandafter\def\csname res@haiku-v3-improver-total-measured\endcsname{1600182}
\expandafter\def\csname res@haiku-v3-improver-mean-per-step\endcsname{133348}
\expandafter\def\csname res@haiku-v3-improver-total-measured-M\endcsname{1.60}
\expandafter\def\csname res@haiku-v4-improver-steps-measured\endcsname{11}
\expandafter\def\csname res@haiku-v4-improver-total-measured\endcsname{1373745}
\expandafter\def\csname res@haiku-v4-improver-mean-per-step\endcsname{124886}
\expandafter\def\csname res@haiku-v4-improver-total-measured-M\endcsname{1.37}
\expandafter\def\csname res@luna-v1-improver-steps-measured\endcsname{12}
\expandafter\def\csname res@luna-v1-improver-total-measured\endcsname{514654}
\expandafter\def\csname res@luna-v1-improver-mean-per-step\endcsname{42888}
\expandafter\def\csname res@luna-v1-improver-total-measured-M\endcsname{0.51}
\expandafter\def\csname res@luna-v3-improver-steps-measured\endcsname{12}
\expandafter\def\csname res@luna-v3-improver-total-measured\endcsname{431580}
\expandafter\def\csname res@luna-v3-improver-mean-per-step\endcsname{35965}
\expandafter\def\csname res@luna-v3-improver-total-measured-M\endcsname{0.43}
\expandafter\def\csname res@luna-v4_full_memory-improver-steps-measured\endcsname{12}
\expandafter\def\csname res@luna-v4_full_memory-improver-total-measured\endcsname{465495}
\expandafter\def\csname res@luna-v4_full_memory-improver-mean-per-step\endcsname{38791}
\expandafter\def\csname res@luna-v4_full_memory-improver-total-measured-M\endcsname{0.47}
\expandafter\def\csname res@luna-v4_partial_memory-improver-steps-measured\endcsname{12}
\expandafter\def\csname res@luna-v4_partial_memory-improver-total-measured\endcsname{479723}
\expandafter\def\csname res@luna-v4_partial_memory-improver-mean-per-step\endcsname{39977}
\expandafter\def\csname res@luna-v4_partial_memory-improver-total-measured-M\endcsname{0.48}
\expandafter\def\csname res@qwen-v1-improver-steps-measured\endcsname{12}
\expandafter\def\csname res@qwen-v1-improver-total-measured\endcsname{2704482}
\expandafter\def\csname res@qwen-v1-improver-mean-per-step\endcsname{225374}
\expandafter\def\csname res@qwen-v1-improver-total-measured-M\endcsname{2.70}
\expandafter\def\csname res@qwen-v3-improver-steps-measured\endcsname{12}
\expandafter\def\csname res@qwen-v3-improver-total-measured\endcsname{1885705}
\expandafter\def\csname res@qwen-v3-improver-mean-per-step\endcsname{157142}
\expandafter\def\csname res@qwen-v3-improver-total-measured-M\endcsname{1.89}
\expandafter\def\csname res@qwen-v3_qwen_improver-improver-steps-measured\endcsname{12}
\expandafter\def\csname res@qwen-v3_qwen_improver-improver-total-measured\endcsname{4360650}
\expandafter\def\csname res@qwen-v3_qwen_improver-improver-mean-per-step\endcsname{363388}
\expandafter\def\csname res@qwen-v3_qwen_improver-improver-total-measured-M\endcsname{4.36}
\expandafter\def\csname res@qwen-v4-improver-steps-measured\endcsname{12}
\expandafter\def\csname res@qwen-v4-improver-total-measured\endcsname{2298239}
\expandafter\def\csname res@qwen-v4-improver-mean-per-step\endcsname{191520}
\expandafter\def\csname res@qwen-v4-improver-total-measured-M\endcsname{2.30}
\expandafter\def\csname res@haiku-v1-test-start-token-runs\endcsname{210}
\expandafter\def\csname res@haiku-v1-test-start-tokens-M\endcsname{171.86}
\expandafter\def\csname res@haiku-v1-test-start-tokens-nocache-M\endcsname{18.45}
\expandafter\def\csname res@haiku-v1-test-start-cached-share\endcsname{92}
\expandafter\def\csname res@haiku-v1-test-start-reasoning-M\endcsname{3.11}
\expandafter\def\csname res@haiku-v1-test-start-usd\endcsname{7.76}
\expandafter\def\csname res@haiku-v1-test-start-per-run-tokens-k\endcsname{818}
\expandafter\def\csname res@haiku-v1-test-start-per-run-tokens-nocache-k\endcsname{88}
\expandafter\def\csname res@haiku-v1-test-start-per-run-usd\endcsname{0.037}
\expandafter\def\csname res@haiku-v1-test_hard-start-token-runs\endcsname{105}
\expandafter\def\csname res@haiku-v1-test_hard-start-tokens-M\endcsname{109.35}
\expandafter\def\csname res@haiku-v1-test_hard-start-tokens-nocache-M\endcsname{11.25}
\expandafter\def\csname res@haiku-v1-test_hard-start-cached-share\endcsname{93}
\expandafter\def\csname res@haiku-v1-test_hard-start-reasoning-M\endcsname{2.15}
\expandafter\def\csname res@haiku-v1-test_hard-start-usd\endcsname{5.18}
\expandafter\def\csname res@haiku-v1-test_hard-start-per-run-tokens-k\endcsname{1041}
\expandafter\def\csname res@haiku-v1-test_hard-start-per-run-tokens-nocache-k\endcsname{107}
\expandafter\def\csname res@haiku-v1-test_hard-start-per-run-usd\endcsname{0.049}
\expandafter\def\csname res@haiku-v1-test_easy-start-token-runs\endcsname{105}
\expandafter\def\csname res@haiku-v1-test_easy-start-tokens-M\endcsname{62.50}
\expandafter\def\csname res@haiku-v1-test_easy-start-tokens-nocache-M\endcsname{7.20}
\expandafter\def\csname res@haiku-v1-test_easy-start-cached-share\endcsname{91}
\expandafter\def\csname res@haiku-v1-test_easy-start-reasoning-M\endcsname{0.96}
\expandafter\def\csname res@haiku-v1-test_easy-start-usd\endcsname{2.58}
\expandafter\def\csname res@haiku-v1-test_easy-start-per-run-tokens-k\endcsname{595}
\expandafter\def\csname res@haiku-v1-test_easy-start-per-run-tokens-nocache-k\endcsname{69}
\expandafter\def\csname res@haiku-v1-test_easy-start-per-run-usd\endcsname{0.025}
\expandafter\def\csname res@haiku-v1-test-best-token-runs\endcsname{210}
\expandafter\def\csname res@haiku-v1-test-best-tokens-M\endcsname{178.55}
\expandafter\def\csname res@haiku-v1-test-best-tokens-nocache-M\endcsname{18.78}
\expandafter\def\csname res@haiku-v1-test-best-cached-share\endcsname{92}
\expandafter\def\csname res@haiku-v1-test-best-reasoning-M\endcsname{3.11}
\expandafter\def\csname res@haiku-v1-test-best-usd\endcsname{8.01}
\expandafter\def\csname res@haiku-v1-test-best-per-run-tokens-k\endcsname{850}
\expandafter\def\csname res@haiku-v1-test-best-per-run-tokens-nocache-k\endcsname{89}
\expandafter\def\csname res@haiku-v1-test-best-per-run-usd\endcsname{0.038}
\expandafter\def\csname res@haiku-v1-test_hard-best-token-runs\endcsname{105}
\expandafter\def\csname res@haiku-v1-test_hard-best-tokens-M\endcsname{116.20}
\expandafter\def\csname res@haiku-v1-test_hard-best-tokens-nocache-M\endcsname{11.46}
\expandafter\def\csname res@haiku-v1-test_hard-best-cached-share\endcsname{93}
\expandafter\def\csname res@haiku-v1-test_hard-best-reasoning-M\endcsname{2.16}
\expandafter\def\csname res@haiku-v1-test_hard-best-usd\endcsname{5.42}
\expandafter\def\csname res@haiku-v1-test_hard-best-per-run-tokens-k\endcsname{1107}
\expandafter\def\csname res@haiku-v1-test_hard-best-per-run-tokens-nocache-k\endcsname{109}
\expandafter\def\csname res@haiku-v1-test_hard-best-per-run-usd\endcsname{0.052}
\expandafter\def\csname res@haiku-v1-test_easy-best-token-runs\endcsname{105}
\expandafter\def\csname res@haiku-v1-test_easy-best-tokens-M\endcsname{62.35}
\expandafter\def\csname res@haiku-v1-test_easy-best-tokens-nocache-M\endcsname{7.32}
\expandafter\def\csname res@haiku-v1-test_easy-best-cached-share\endcsname{91}
\expandafter\def\csname res@haiku-v1-test_easy-best-reasoning-M\endcsname{0.95}
\expandafter\def\csname res@haiku-v1-test_easy-best-usd\endcsname{2.60}
\expandafter\def\csname res@haiku-v1-test_easy-best-per-run-tokens-k\endcsname{594}
\expandafter\def\csname res@haiku-v1-test_easy-best-per-run-tokens-nocache-k\endcsname{70}
\expandafter\def\csname res@haiku-v1-test_easy-best-per-run-usd\endcsname{0.025}
\expandafter\def\csname res@haiku-v1-validation-start-token-runs\endcsname{105}
\expandafter\def\csname res@haiku-v1-validation-start-tokens-M\endcsname{99.89}
\expandafter\def\csname res@haiku-v1-validation-start-tokens-nocache-M\endcsname{10.01}
\expandafter\def\csname res@haiku-v1-validation-start-cached-share\endcsname{93}
\expandafter\def\csname res@haiku-v1-validation-start-reasoning-M\endcsname{1.77}
\expandafter\def\csname res@haiku-v1-validation-start-usd\endcsname{4.35}
\expandafter\def\csname res@haiku-v1-validation-start-per-run-tokens-k\endcsname{951}
\expandafter\def\csname res@haiku-v1-validation-start-per-run-tokens-nocache-k\endcsname{95}
\expandafter\def\csname res@haiku-v1-validation-start-per-run-usd\endcsname{0.042}
\expandafter\def\csname res@haiku-v1-validation-s0-epoch1-token-runs\endcsname{106}
\expandafter\def\csname res@haiku-v1-validation-s0-epoch1-tokens-M\endcsname{111.46}
\expandafter\def\csname res@haiku-v1-validation-s0-epoch1-tokens-nocache-M\endcsname{10.94}
\expandafter\def\csname res@haiku-v1-validation-s0-epoch1-cached-share\endcsname{93}
\expandafter\def\csname res@haiku-v1-validation-s0-epoch1-reasoning-M\endcsname{2.01}
\expandafter\def\csname res@haiku-v1-validation-s0-epoch1-usd\endcsname{5.62}
\expandafter\def\csname res@haiku-v1-validation-s0-epoch1-per-run-tokens-k\endcsname{1052}
\expandafter\def\csname res@haiku-v1-validation-s0-epoch1-per-run-tokens-nocache-k\endcsname{103}
\expandafter\def\csname res@haiku-v1-validation-s0-epoch1-per-run-usd\endcsname{0.053}
\expandafter\def\csname res@haiku-v1-validation-s0-epoch2-token-runs\endcsname{105}
\expandafter\def\csname res@haiku-v1-validation-s0-epoch2-tokens-M\endcsname{113.05}
\expandafter\def\csname res@haiku-v1-validation-s0-epoch2-tokens-nocache-M\endcsname{10.78}
\expandafter\def\csname res@haiku-v1-validation-s0-epoch2-cached-share\endcsname{93}
\expandafter\def\csname res@haiku-v1-validation-s0-epoch2-reasoning-M\endcsname{1.92}
\expandafter\def\csname res@haiku-v1-validation-s0-epoch2-usd\endcsname{5.80}
\expandafter\def\csname res@haiku-v1-validation-s0-epoch2-per-run-tokens-k\endcsname{1077}
\expandafter\def\csname res@haiku-v1-validation-s0-epoch2-per-run-tokens-nocache-k\endcsname{103}
\expandafter\def\csname res@haiku-v1-validation-s0-epoch2-per-run-usd\endcsname{0.055}
\expandafter\def\csname res@haiku-v1-validation-s0-epoch3-token-runs\endcsname{105}
\expandafter\def\csname res@haiku-v1-validation-s0-epoch3-tokens-M\endcsname{94.73}
\expandafter\def\csname res@haiku-v1-validation-s0-epoch3-tokens-nocache-M\endcsname{9.73}
\expandafter\def\csname res@haiku-v1-validation-s0-epoch3-cached-share\endcsname{92}
\expandafter\def\csname res@haiku-v1-validation-s0-epoch3-reasoning-M\endcsname{1.69}
\expandafter\def\csname res@haiku-v1-validation-s0-epoch3-usd\endcsname{4.30}
\expandafter\def\csname res@haiku-v1-validation-s0-epoch3-per-run-tokens-k\endcsname{902}
\expandafter\def\csname res@haiku-v1-validation-s0-epoch3-per-run-tokens-nocache-k\endcsname{93}
\expandafter\def\csname res@haiku-v1-validation-s0-epoch3-per-run-usd\endcsname{0.041}
\expandafter\def\csname res@haiku-v1-validation-all-token-runs\endcsname{421}
\expandafter\def\csname res@haiku-v1-validation-all-tokens-M\endcsname{419.13}
\expandafter\def\csname res@haiku-v1-validation-all-tokens-nocache-M\endcsname{41.47}
\expandafter\def\csname res@haiku-v1-validation-all-cached-share\endcsname{93}
\expandafter\def\csname res@haiku-v1-validation-all-reasoning-M\endcsname{7.38}
\expandafter\def\csname res@haiku-v1-validation-all-usd\endcsname{20.08}
\expandafter\def\csname res@haiku-v1-validation-all-per-run-tokens-k\endcsname{996}
\expandafter\def\csname res@haiku-v1-validation-all-per-run-tokens-nocache-k\endcsname{98}
\expandafter\def\csname res@haiku-v1-validation-all-per-run-usd\endcsname{0.048}
\expandafter\def\csname res@haiku-v1-train-steps-token-runs\endcsname{240}
\expandafter\def\csname res@haiku-v1-train-steps-tokens-M\endcsname{184.83}
\expandafter\def\csname res@haiku-v1-train-steps-tokens-nocache-M\endcsname{19.06}
\expandafter\def\csname res@haiku-v1-train-steps-cached-share\endcsname{92}
\expandafter\def\csname res@haiku-v1-train-steps-reasoning-M\endcsname{3.12}
\expandafter\def\csname res@haiku-v1-train-steps-usd\endcsname{7.52}
\expandafter\def\csname res@haiku-v1-train-steps-per-run-tokens-k\endcsname{770}
\expandafter\def\csname res@haiku-v1-train-steps-per-run-tokens-nocache-k\endcsname{79}
\expandafter\def\csname res@haiku-v1-train-steps-per-run-usd\endcsname{0.031}
\expandafter\def\csname res@haiku-v1-train-gate-token-runs\endcsname{410}
\expandafter\def\csname res@haiku-v1-train-gate-tokens-M\endcsname{346.55}
\expandafter\def\csname res@haiku-v1-train-gate-tokens-nocache-M\endcsname{33.74}
\expandafter\def\csname res@haiku-v1-train-gate-cached-share\endcsname{93}
\expandafter\def\csname res@haiku-v1-train-gate-reasoning-M\endcsname{5.52}
\expandafter\def\csname res@haiku-v1-train-gate-usd\endcsname{13.95}
\expandafter\def\csname res@haiku-v1-train-gate-per-run-tokens-k\endcsname{845}
\expandafter\def\csname res@haiku-v1-train-gate-per-run-tokens-nocache-k\endcsname{82}
\expandafter\def\csname res@haiku-v1-train-gate-per-run-usd\endcsname{0.034}
\expandafter\def\csname res@haiku-v1-train-initial-token-runs\endcsname{80}
\expandafter\def\csname res@haiku-v1-train-initial-tokens-M\endcsname{71.76}
\expandafter\def\csname res@haiku-v1-train-initial-tokens-nocache-M\endcsname{6.92}
\expandafter\def\csname res@haiku-v1-train-initial-cached-share\endcsname{93}
\expandafter\def\csname res@haiku-v1-train-initial-reasoning-M\endcsname{1.21}
\expandafter\def\csname res@haiku-v1-train-initial-usd\endcsname{3.19}
\expandafter\def\csname res@haiku-v1-train-initial-per-run-tokens-k\endcsname{897}
\expandafter\def\csname res@haiku-v1-train-initial-per-run-tokens-nocache-k\endcsname{86}
\expandafter\def\csname res@haiku-v1-train-initial-per-run-usd\endcsname{0.040}
\expandafter\def\csname res@haiku-v1-train-loop-validation-token-runs\endcsname{75}
\expandafter\def\csname res@haiku-v1-train-loop-validation-tokens-M\endcsname{65.97}
\expandafter\def\csname res@haiku-v1-train-loop-validation-tokens-nocache-M\endcsname{6.02}
\expandafter\def\csname res@haiku-v1-train-loop-validation-cached-share\endcsname{93}
\expandafter\def\csname res@haiku-v1-train-loop-validation-reasoning-M\endcsname{1.01}
\expandafter\def\csname res@haiku-v1-train-loop-validation-usd\endcsname{2.36}
\expandafter\def\csname res@haiku-v1-train-loop-validation-per-run-tokens-k\endcsname{880}
\expandafter\def\csname res@haiku-v1-train-loop-validation-per-run-tokens-nocache-k\endcsname{80}
\expandafter\def\csname res@haiku-v1-train-loop-validation-per-run-usd\endcsname{0.032}
\expandafter\def\csname res@haiku-v3-test-start-token-runs\endcsname{210}
\expandafter\def\csname res@haiku-v3-test-start-tokens-M\endcsname{171.86}
\expandafter\def\csname res@haiku-v3-test-start-tokens-nocache-M\endcsname{18.45}
\expandafter\def\csname res@haiku-v3-test-start-cached-share\endcsname{92}
\expandafter\def\csname res@haiku-v3-test-start-reasoning-M\endcsname{3.11}
\expandafter\def\csname res@haiku-v3-test-start-usd\endcsname{7.76}
\expandafter\def\csname res@haiku-v3-test-start-per-run-tokens-k\endcsname{818}
\expandafter\def\csname res@haiku-v3-test-start-per-run-tokens-nocache-k\endcsname{88}
\expandafter\def\csname res@haiku-v3-test-start-per-run-usd\endcsname{0.037}
\expandafter\def\csname res@haiku-v3-test_hard-start-token-runs\endcsname{105}
\expandafter\def\csname res@haiku-v3-test_hard-start-tokens-M\endcsname{109.35}
\expandafter\def\csname res@haiku-v3-test_hard-start-tokens-nocache-M\endcsname{11.25}
\expandafter\def\csname res@haiku-v3-test_hard-start-cached-share\endcsname{93}
\expandafter\def\csname res@haiku-v3-test_hard-start-reasoning-M\endcsname{2.15}
\expandafter\def\csname res@haiku-v3-test_hard-start-usd\endcsname{5.18}
\expandafter\def\csname res@haiku-v3-test_hard-start-per-run-tokens-k\endcsname{1041}
\expandafter\def\csname res@haiku-v3-test_hard-start-per-run-tokens-nocache-k\endcsname{107}
\expandafter\def\csname res@haiku-v3-test_hard-start-per-run-usd\endcsname{0.049}
\expandafter\def\csname res@haiku-v3-test_easy-start-token-runs\endcsname{105}
\expandafter\def\csname res@haiku-v3-test_easy-start-tokens-M\endcsname{62.50}
\expandafter\def\csname res@haiku-v3-test_easy-start-tokens-nocache-M\endcsname{7.20}
\expandafter\def\csname res@haiku-v3-test_easy-start-cached-share\endcsname{91}
\expandafter\def\csname res@haiku-v3-test_easy-start-reasoning-M\endcsname{0.96}
\expandafter\def\csname res@haiku-v3-test_easy-start-usd\endcsname{2.58}
\expandafter\def\csname res@haiku-v3-test_easy-start-per-run-tokens-k\endcsname{595}
\expandafter\def\csname res@haiku-v3-test_easy-start-per-run-tokens-nocache-k\endcsname{69}
\expandafter\def\csname res@haiku-v3-test_easy-start-per-run-usd\endcsname{0.025}
\expandafter\def\csname res@haiku-v3-test-best-token-runs\endcsname{210}
\expandafter\def\csname res@haiku-v3-test-best-tokens-M\endcsname{231.42}
\expandafter\def\csname res@haiku-v3-test-best-tokens-nocache-M\endcsname{22.09}
\expandafter\def\csname res@haiku-v3-test-best-cached-share\endcsname{93}
\expandafter\def\csname res@haiku-v3-test-best-reasoning-M\endcsname{3.82}
\expandafter\def\csname res@haiku-v3-test-best-usd\endcsname{11.63}
\expandafter\def\csname res@haiku-v3-test-best-per-run-tokens-k\endcsname{1102}
\expandafter\def\csname res@haiku-v3-test-best-per-run-tokens-nocache-k\endcsname{105}
\expandafter\def\csname res@haiku-v3-test-best-per-run-usd\endcsname{0.055}
\expandafter\def\csname res@haiku-v3-test_hard-best-token-runs\endcsname{105}
\expandafter\def\csname res@haiku-v3-test_hard-best-tokens-M\endcsname{150.08}
\expandafter\def\csname res@haiku-v3-test_hard-best-tokens-nocache-M\endcsname{13.21}
\expandafter\def\csname res@haiku-v3-test_hard-best-cached-share\endcsname{94}
\expandafter\def\csname res@haiku-v3-test_hard-best-reasoning-M\endcsname{2.57}
\expandafter\def\csname res@haiku-v3-test_hard-best-usd\endcsname{8.05}
\expandafter\def\csname res@haiku-v3-test_hard-best-per-run-tokens-k\endcsname{1429}
\expandafter\def\csname res@haiku-v3-test_hard-best-per-run-tokens-nocache-k\endcsname{126}
\expandafter\def\csname res@haiku-v3-test_hard-best-per-run-usd\endcsname{0.077}
\expandafter\def\csname res@haiku-v3-test_easy-best-token-runs\endcsname{105}
\expandafter\def\csname res@haiku-v3-test_easy-best-tokens-M\endcsname{81.34}
\expandafter\def\csname res@haiku-v3-test_easy-best-tokens-nocache-M\endcsname{8.88}
\expandafter\def\csname res@haiku-v3-test_easy-best-cached-share\endcsname{92}
\expandafter\def\csname res@haiku-v3-test_easy-best-reasoning-M\endcsname{1.25}
\expandafter\def\csname res@haiku-v3-test_easy-best-usd\endcsname{3.58}
\expandafter\def\csname res@haiku-v3-test_easy-best-per-run-tokens-k\endcsname{775}
\expandafter\def\csname res@haiku-v3-test_easy-best-per-run-tokens-nocache-k\endcsname{85}
\expandafter\def\csname res@haiku-v3-test_easy-best-per-run-usd\endcsname{0.034}
\expandafter\def\csname res@haiku-v3-validation-start-token-runs\endcsname{105}
\expandafter\def\csname res@haiku-v3-validation-start-tokens-M\endcsname{99.89}
\expandafter\def\csname res@haiku-v3-validation-start-tokens-nocache-M\endcsname{10.01}
\expandafter\def\csname res@haiku-v3-validation-start-cached-share\endcsname{93}
\expandafter\def\csname res@haiku-v3-validation-start-reasoning-M\endcsname{1.77}
\expandafter\def\csname res@haiku-v3-validation-start-usd\endcsname{4.35}
\expandafter\def\csname res@haiku-v3-validation-start-per-run-tokens-k\endcsname{951}
\expandafter\def\csname res@haiku-v3-validation-start-per-run-tokens-nocache-k\endcsname{95}
\expandafter\def\csname res@haiku-v3-validation-start-per-run-usd\endcsname{0.042}
\expandafter\def\csname res@haiku-v3-validation-s0-epoch1-token-runs\endcsname{105}
\expandafter\def\csname res@haiku-v3-validation-s0-epoch1-tokens-M\endcsname{108.86}
\expandafter\def\csname res@haiku-v3-validation-s0-epoch1-tokens-nocache-M\endcsname{10.58}
\expandafter\def\csname res@haiku-v3-validation-s0-epoch1-cached-share\endcsname{93}
\expandafter\def\csname res@haiku-v3-validation-s0-epoch1-reasoning-M\endcsname{1.87}
\expandafter\def\csname res@haiku-v3-validation-s0-epoch1-usd\endcsname{4.97}
\expandafter\def\csname res@haiku-v3-validation-s0-epoch1-per-run-tokens-k\endcsname{1037}
\expandafter\def\csname res@haiku-v3-validation-s0-epoch1-per-run-tokens-nocache-k\endcsname{101}
\expandafter\def\csname res@haiku-v3-validation-s0-epoch1-per-run-usd\endcsname{0.047}
\expandafter\def\csname res@haiku-v3-validation-s0-epoch2-token-runs\endcsname{105}
\expandafter\def\csname res@haiku-v3-validation-s0-epoch2-tokens-M\endcsname{111.37}
\expandafter\def\csname res@haiku-v3-validation-s0-epoch2-tokens-nocache-M\endcsname{10.63}
\expandafter\def\csname res@haiku-v3-validation-s0-epoch2-cached-share\endcsname{93}
\expandafter\def\csname res@haiku-v3-validation-s0-epoch2-reasoning-M\endcsname{1.90}
\expandafter\def\csname res@haiku-v3-validation-s0-epoch2-usd\endcsname{5.22}
\expandafter\def\csname res@haiku-v3-validation-s0-epoch2-per-run-tokens-k\endcsname{1061}
\expandafter\def\csname res@haiku-v3-validation-s0-epoch2-per-run-tokens-nocache-k\endcsname{101}
\expandafter\def\csname res@haiku-v3-validation-s0-epoch2-per-run-usd\endcsname{0.050}
\expandafter\def\csname res@haiku-v3-validation-s0-epoch3-token-runs\endcsname{105}
\expandafter\def\csname res@haiku-v3-validation-s0-epoch3-tokens-M\endcsname{127.20}
\expandafter\def\csname res@haiku-v3-validation-s0-epoch3-tokens-nocache-M\endcsname{11.62}
\expandafter\def\csname res@haiku-v3-validation-s0-epoch3-cached-share\endcsname{93}
\expandafter\def\csname res@haiku-v3-validation-s0-epoch3-reasoning-M\endcsname{2.12}
\expandafter\def\csname res@haiku-v3-validation-s0-epoch3-usd\endcsname{6.79}
\expandafter\def\csname res@haiku-v3-validation-s0-epoch3-per-run-tokens-k\endcsname{1211}
\expandafter\def\csname res@haiku-v3-validation-s0-epoch3-per-run-tokens-nocache-k\endcsname{111}
\expandafter\def\csname res@haiku-v3-validation-s0-epoch3-per-run-usd\endcsname{0.065}
\expandafter\def\csname res@haiku-v3-validation-all-token-runs\endcsname{420}
\expandafter\def\csname res@haiku-v3-validation-all-tokens-M\endcsname{447.31}
\expandafter\def\csname res@haiku-v3-validation-all-tokens-nocache-M\endcsname{42.83}
\expandafter\def\csname res@haiku-v3-validation-all-cached-share\endcsname{93}
\expandafter\def\csname res@haiku-v3-validation-all-reasoning-M\endcsname{7.67}
\expandafter\def\csname res@haiku-v3-validation-all-usd\endcsname{21.33}
\expandafter\def\csname res@haiku-v3-validation-all-per-run-tokens-k\endcsname{1065}
\expandafter\def\csname res@haiku-v3-validation-all-per-run-tokens-nocache-k\endcsname{102}
\expandafter\def\csname res@haiku-v3-validation-all-per-run-usd\endcsname{0.051}
\expandafter\def\csname res@haiku-v3-train-steps-token-runs\endcsname{240}
\expandafter\def\csname res@haiku-v3-train-steps-tokens-M\endcsname{226.10}
\expandafter\def\csname res@haiku-v3-train-steps-tokens-nocache-M\endcsname{20.17}
\expandafter\def\csname res@haiku-v3-train-steps-cached-share\endcsname{93}
\expandafter\def\csname res@haiku-v3-train-steps-reasoning-M\endcsname{3.32}
\expandafter\def\csname res@haiku-v3-train-steps-usd\endcsname{8.76}
\expandafter\def\csname res@haiku-v3-train-steps-per-run-tokens-k\endcsname{942}
\expandafter\def\csname res@haiku-v3-train-steps-per-run-tokens-nocache-k\endcsname{84}
\expandafter\def\csname res@haiku-v3-train-steps-per-run-usd\endcsname{0.036}
\expandafter\def\csname res@haiku-v3-train-loop-validation-token-runs\endcsname{28}
\expandafter\def\csname res@haiku-v3-train-loop-validation-tokens-M\endcsname{28.95}
\expandafter\def\csname res@haiku-v3-train-loop-validation-tokens-nocache-M\endcsname{2.31}
\expandafter\def\csname res@haiku-v3-train-loop-validation-cached-share\endcsname{94}
\expandafter\def\csname res@haiku-v3-train-loop-validation-reasoning-M\endcsname{0.36}
\expandafter\def\csname res@haiku-v3-train-loop-validation-usd\endcsname{0.95}
\expandafter\def\csname res@haiku-v3-train-loop-validation-per-run-tokens-k\endcsname{1034}
\expandafter\def\csname res@haiku-v3-train-loop-validation-per-run-tokens-nocache-k\endcsname{82}
\expandafter\def\csname res@haiku-v3-train-loop-validation-per-run-usd\endcsname{0.034}
\expandafter\def\csname res@haiku-v4-test-start-token-runs\endcsname{210}
\expandafter\def\csname res@haiku-v4-test-start-tokens-M\endcsname{171.86}
\expandafter\def\csname res@haiku-v4-test-start-tokens-nocache-M\endcsname{18.45}
\expandafter\def\csname res@haiku-v4-test-start-cached-share\endcsname{92}
\expandafter\def\csname res@haiku-v4-test-start-reasoning-M\endcsname{3.11}
\expandafter\def\csname res@haiku-v4-test-start-usd\endcsname{7.76}
\expandafter\def\csname res@haiku-v4-test-start-per-run-tokens-k\endcsname{818}
\expandafter\def\csname res@haiku-v4-test-start-per-run-tokens-nocache-k\endcsname{88}
\expandafter\def\csname res@haiku-v4-test-start-per-run-usd\endcsname{0.037}
\expandafter\def\csname res@haiku-v4-test_hard-start-token-runs\endcsname{105}
\expandafter\def\csname res@haiku-v4-test_hard-start-tokens-M\endcsname{109.35}
\expandafter\def\csname res@haiku-v4-test_hard-start-tokens-nocache-M\endcsname{11.25}
\expandafter\def\csname res@haiku-v4-test_hard-start-cached-share\endcsname{93}
\expandafter\def\csname res@haiku-v4-test_hard-start-reasoning-M\endcsname{2.15}
\expandafter\def\csname res@haiku-v4-test_hard-start-usd\endcsname{5.18}
\expandafter\def\csname res@haiku-v4-test_hard-start-per-run-tokens-k\endcsname{1041}
\expandafter\def\csname res@haiku-v4-test_hard-start-per-run-tokens-nocache-k\endcsname{107}
\expandafter\def\csname res@haiku-v4-test_hard-start-per-run-usd\endcsname{0.049}
\expandafter\def\csname res@haiku-v4-test_easy-start-token-runs\endcsname{105}
\expandafter\def\csname res@haiku-v4-test_easy-start-tokens-M\endcsname{62.50}
\expandafter\def\csname res@haiku-v4-test_easy-start-tokens-nocache-M\endcsname{7.20}
\expandafter\def\csname res@haiku-v4-test_easy-start-cached-share\endcsname{91}
\expandafter\def\csname res@haiku-v4-test_easy-start-reasoning-M\endcsname{0.96}
\expandafter\def\csname res@haiku-v4-test_easy-start-usd\endcsname{2.58}
\expandafter\def\csname res@haiku-v4-test_easy-start-per-run-tokens-k\endcsname{595}
\expandafter\def\csname res@haiku-v4-test_easy-start-per-run-tokens-nocache-k\endcsname{69}
\expandafter\def\csname res@haiku-v4-test_easy-start-per-run-usd\endcsname{0.025}
\expandafter\def\csname res@haiku-v4-test-best-token-runs\endcsname{210}
\expandafter\def\csname res@haiku-v4-test-best-tokens-M\endcsname{191.65}
\expandafter\def\csname res@haiku-v4-test-best-tokens-nocache-M\endcsname{19.71}
\expandafter\def\csname res@haiku-v4-test-best-cached-share\endcsname{92}
\expandafter\def\csname res@haiku-v4-test-best-reasoning-M\endcsname{3.25}
\expandafter\def\csname res@haiku-v4-test-best-usd\endcsname{9.45}
\expandafter\def\csname res@haiku-v4-test-best-per-run-tokens-k\endcsname{913}
\expandafter\def\csname res@haiku-v4-test-best-per-run-tokens-nocache-k\endcsname{94}
\expandafter\def\csname res@haiku-v4-test-best-per-run-usd\endcsname{0.045}
\expandafter\def\csname res@haiku-v4-test_hard-best-token-runs\endcsname{105}
\expandafter\def\csname res@haiku-v4-test_hard-best-tokens-M\endcsname{128.76}
\expandafter\def\csname res@haiku-v4-test_hard-best-tokens-nocache-M\endcsname{12.09}
\expandafter\def\csname res@haiku-v4-test_hard-best-cached-share\endcsname{93}
\expandafter\def\csname res@haiku-v4-test_hard-best-reasoning-M\endcsname{2.26}
\expandafter\def\csname res@haiku-v4-test_hard-best-usd\endcsname{6.79}
\expandafter\def\csname res@haiku-v4-test_hard-best-per-run-tokens-k\endcsname{1226}
\expandafter\def\csname res@haiku-v4-test_hard-best-per-run-tokens-nocache-k\endcsname{115}
\expandafter\def\csname res@haiku-v4-test_hard-best-per-run-usd\endcsname{0.065}
\expandafter\def\csname res@haiku-v4-test_easy-best-token-runs\endcsname{105}
\expandafter\def\csname res@haiku-v4-test_easy-best-tokens-M\endcsname{62.89}
\expandafter\def\csname res@haiku-v4-test_easy-best-tokens-nocache-M\endcsname{7.62}
\expandafter\def\csname res@haiku-v4-test_easy-best-cached-share\endcsname{91}
\expandafter\def\csname res@haiku-v4-test_easy-best-reasoning-M\endcsname{1.00}
\expandafter\def\csname res@haiku-v4-test_easy-best-usd\endcsname{2.66}
\expandafter\def\csname res@haiku-v4-test_easy-best-per-run-tokens-k\endcsname{599}
\expandafter\def\csname res@haiku-v4-test_easy-best-per-run-tokens-nocache-k\endcsname{73}
\expandafter\def\csname res@haiku-v4-test_easy-best-per-run-usd\endcsname{0.025}
\expandafter\def\csname res@haiku-v4-validation-start-token-runs\endcsname{105}
\expandafter\def\csname res@haiku-v4-validation-start-tokens-M\endcsname{99.89}
\expandafter\def\csname res@haiku-v4-validation-start-tokens-nocache-M\endcsname{10.01}
\expandafter\def\csname res@haiku-v4-validation-start-cached-share\endcsname{93}
\expandafter\def\csname res@haiku-v4-validation-start-reasoning-M\endcsname{1.77}
\expandafter\def\csname res@haiku-v4-validation-start-usd\endcsname{4.35}
\expandafter\def\csname res@haiku-v4-validation-start-per-run-tokens-k\endcsname{951}
\expandafter\def\csname res@haiku-v4-validation-start-per-run-tokens-nocache-k\endcsname{95}
\expandafter\def\csname res@haiku-v4-validation-start-per-run-usd\endcsname{0.042}
\expandafter\def\csname res@haiku-v4-validation-s0-epoch1-token-runs\endcsname{105}
\expandafter\def\csname res@haiku-v4-validation-s0-epoch1-tokens-M\endcsname{94.48}
\expandafter\def\csname res@haiku-v4-validation-s0-epoch1-tokens-nocache-M\endcsname{9.84}
\expandafter\def\csname res@haiku-v4-validation-s0-epoch1-cached-share\endcsname{92}
\expandafter\def\csname res@haiku-v4-validation-s0-epoch1-reasoning-M\endcsname{1.72}
\expandafter\def\csname res@haiku-v4-validation-s0-epoch1-usd\endcsname{4.40}
\expandafter\def\csname res@haiku-v4-validation-s0-epoch1-per-run-tokens-k\endcsname{900}
\expandafter\def\csname res@haiku-v4-validation-s0-epoch1-per-run-tokens-nocache-k\endcsname{94}
\expandafter\def\csname res@haiku-v4-validation-s0-epoch1-per-run-usd\endcsname{0.042}
\expandafter\def\csname res@haiku-v4-validation-s0-epoch2-token-runs\endcsname{105}
\expandafter\def\csname res@haiku-v4-validation-s0-epoch2-tokens-M\endcsname{96.44}
\expandafter\def\csname res@haiku-v4-validation-s0-epoch2-tokens-nocache-M\endcsname{9.60}
\expandafter\def\csname res@haiku-v4-validation-s0-epoch2-cached-share\endcsname{93}
\expandafter\def\csname res@haiku-v4-validation-s0-epoch2-reasoning-M\endcsname{1.59}
\expandafter\def\csname res@haiku-v4-validation-s0-epoch2-usd\endcsname{4.23}
\expandafter\def\csname res@haiku-v4-validation-s0-epoch2-per-run-tokens-k\endcsname{918}
\expandafter\def\csname res@haiku-v4-validation-s0-epoch2-per-run-tokens-nocache-k\endcsname{91}
\expandafter\def\csname res@haiku-v4-validation-s0-epoch2-per-run-usd\endcsname{0.040}
\expandafter\def\csname res@haiku-v4-validation-s0-epoch3-token-runs\endcsname{105}
\expandafter\def\csname res@haiku-v4-validation-s0-epoch3-tokens-M\endcsname{100.46}
\expandafter\def\csname res@haiku-v4-validation-s0-epoch3-tokens-nocache-M\endcsname{10.23}
\expandafter\def\csname res@haiku-v4-validation-s0-epoch3-cached-share\endcsname{92}
\expandafter\def\csname res@haiku-v4-validation-s0-epoch3-reasoning-M\endcsname{1.68}
\expandafter\def\csname res@haiku-v4-validation-s0-epoch3-usd\endcsname{4.87}
\expandafter\def\csname res@haiku-v4-validation-s0-epoch3-per-run-tokens-k\endcsname{957}
\expandafter\def\csname res@haiku-v4-validation-s0-epoch3-per-run-tokens-nocache-k\endcsname{97}
\expandafter\def\csname res@haiku-v4-validation-s0-epoch3-per-run-usd\endcsname{0.046}
\expandafter\def\csname res@haiku-v4-validation-all-token-runs\endcsname{420}
\expandafter\def\csname res@haiku-v4-validation-all-tokens-M\endcsname{391.27}
\expandafter\def\csname res@haiku-v4-validation-all-tokens-nocache-M\endcsname{39.68}
\expandafter\def\csname res@haiku-v4-validation-all-cached-share\endcsname{93}
\expandafter\def\csname res@haiku-v4-validation-all-reasoning-M\endcsname{6.76}
\expandafter\def\csname res@haiku-v4-validation-all-usd\endcsname{17.86}
\expandafter\def\csname res@haiku-v4-validation-all-per-run-tokens-k\endcsname{932}
\expandafter\def\csname res@haiku-v4-validation-all-per-run-tokens-nocache-k\endcsname{94}
\expandafter\def\csname res@haiku-v4-validation-all-per-run-usd\endcsname{0.043}
\expandafter\def\csname res@haiku-v4-train-steps-token-runs\endcsname{240}
\expandafter\def\csname res@haiku-v4-train-steps-tokens-M\endcsname{196.37}
\expandafter\def\csname res@haiku-v4-train-steps-tokens-nocache-M\endcsname{20.57}
\expandafter\def\csname res@haiku-v4-train-steps-cached-share\endcsname{92}
\expandafter\def\csname res@haiku-v4-train-steps-reasoning-M\endcsname{3.39}
\expandafter\def\csname res@haiku-v4-train-steps-usd\endcsname{8.84}
\expandafter\def\csname res@haiku-v4-train-steps-per-run-tokens-k\endcsname{818}
\expandafter\def\csname res@haiku-v4-train-steps-per-run-tokens-nocache-k\endcsname{86}
\expandafter\def\csname res@haiku-v4-train-steps-per-run-usd\endcsname{0.037}
\expandafter\def\csname res@luna-v1-test-start-token-runs\endcsname{210}
\expandafter\def\csname res@luna-v1-test-start-tokens-M\endcsname{93.67}
\expandafter\def\csname res@luna-v1-test-start-tokens-nocache-M\endcsname{11.04}
\expandafter\def\csname res@luna-v1-test-start-cached-share\endcsname{89}
\expandafter\def\csname res@luna-v1-test-start-reasoning-M\endcsname{0.29}
\expandafter\def\csname res@luna-v1-test-start-per-run-tokens-k\endcsname{446}
\expandafter\def\csname res@luna-v1-test-start-per-run-tokens-nocache-k\endcsname{53}
\expandafter\def\csname res@luna-v1-test_hard-start-token-runs\endcsname{105}
\expandafter\def\csname res@luna-v1-test_hard-start-tokens-M\endcsname{55.09}
\expandafter\def\csname res@luna-v1-test_hard-start-tokens-nocache-M\endcsname{5.60}
\expandafter\def\csname res@luna-v1-test_hard-start-cached-share\endcsname{91}
\expandafter\def\csname res@luna-v1-test_hard-start-reasoning-M\endcsname{0.17}
\expandafter\def\csname res@luna-v1-test_hard-start-per-run-tokens-k\endcsname{525}
\expandafter\def\csname res@luna-v1-test_hard-start-per-run-tokens-nocache-k\endcsname{53}
\expandafter\def\csname res@luna-v1-test_easy-start-token-runs\endcsname{105}
\expandafter\def\csname res@luna-v1-test_easy-start-tokens-M\endcsname{38.58}
\expandafter\def\csname res@luna-v1-test_easy-start-tokens-nocache-M\endcsname{5.44}
\expandafter\def\csname res@luna-v1-test_easy-start-cached-share\endcsname{87}
\expandafter\def\csname res@luna-v1-test_easy-start-reasoning-M\endcsname{0.13}
\expandafter\def\csname res@luna-v1-test_easy-start-per-run-tokens-k\endcsname{367}
\expandafter\def\csname res@luna-v1-test_easy-start-per-run-tokens-nocache-k\endcsname{52}
\expandafter\def\csname res@luna-v1-test-best-token-runs\endcsname{210}
\expandafter\def\csname res@luna-v1-test-best-tokens-M\endcsname{91.86}
\expandafter\def\csname res@luna-v1-test-best-tokens-nocache-M\endcsname{12.06}
\expandafter\def\csname res@luna-v1-test-best-cached-share\endcsname{88}
\expandafter\def\csname res@luna-v1-test-best-reasoning-M\endcsname{0.31}
\expandafter\def\csname res@luna-v1-test-best-per-run-tokens-k\endcsname{437}
\expandafter\def\csname res@luna-v1-test-best-per-run-tokens-nocache-k\endcsname{57}
\expandafter\def\csname res@luna-v1-test_hard-best-token-runs\endcsname{105}
\expandafter\def\csname res@luna-v1-test_hard-best-tokens-M\endcsname{55.44}
\expandafter\def\csname res@luna-v1-test_hard-best-tokens-nocache-M\endcsname{6.60}
\expandafter\def\csname res@luna-v1-test_hard-best-cached-share\endcsname{89}
\expandafter\def\csname res@luna-v1-test_hard-best-reasoning-M\endcsname{0.20}
\expandafter\def\csname res@luna-v1-test_hard-best-per-run-tokens-k\endcsname{528}
\expandafter\def\csname res@luna-v1-test_hard-best-per-run-tokens-nocache-k\endcsname{63}
\expandafter\def\csname res@luna-v1-test_easy-best-token-runs\endcsname{105}
\expandafter\def\csname res@luna-v1-test_easy-best-tokens-M\endcsname{36.42}
\expandafter\def\csname res@luna-v1-test_easy-best-tokens-nocache-M\endcsname{5.47}
\expandafter\def\csname res@luna-v1-test_easy-best-cached-share\endcsname{86}
\expandafter\def\csname res@luna-v1-test_easy-best-reasoning-M\endcsname{0.11}
\expandafter\def\csname res@luna-v1-test_easy-best-per-run-tokens-k\endcsname{347}
\expandafter\def\csname res@luna-v1-test_easy-best-per-run-tokens-nocache-k\endcsname{52}
\expandafter\def\csname res@luna-v1-validation-start-token-runs\endcsname{105}
\expandafter\def\csname res@luna-v1-validation-start-tokens-M\endcsname{62.11}
\expandafter\def\csname res@luna-v1-validation-start-tokens-nocache-M\endcsname{6.13}
\expandafter\def\csname res@luna-v1-validation-start-cached-share\endcsname{91}
\expandafter\def\csname res@luna-v1-validation-start-reasoning-M\endcsname{0.17}
\expandafter\def\csname res@luna-v1-validation-start-per-run-tokens-k\endcsname{592}
\expandafter\def\csname res@luna-v1-validation-start-per-run-tokens-nocache-k\endcsname{58}
\expandafter\def\csname res@luna-v1-validation-s0-epoch1-token-runs\endcsname{105}
\expandafter\def\csname res@luna-v1-validation-s0-epoch1-tokens-M\endcsname{70.07}
\expandafter\def\csname res@luna-v1-validation-s0-epoch1-tokens-nocache-M\endcsname{6.35}
\expandafter\def\csname res@luna-v1-validation-s0-epoch1-cached-share\endcsname{92}
\expandafter\def\csname res@luna-v1-validation-s0-epoch1-reasoning-M\endcsname{0.19}
\expandafter\def\csname res@luna-v1-validation-s0-epoch1-per-run-tokens-k\endcsname{667}
\expandafter\def\csname res@luna-v1-validation-s0-epoch1-per-run-tokens-nocache-k\endcsname{60}
\expandafter\def\csname res@luna-v1-validation-s0-epoch3-token-runs\endcsname{105}
\expandafter\def\csname res@luna-v1-validation-s0-epoch3-tokens-M\endcsname{62.03}
\expandafter\def\csname res@luna-v1-validation-s0-epoch3-tokens-nocache-M\endcsname{6.17}
\expandafter\def\csname res@luna-v1-validation-s0-epoch3-cached-share\endcsname{91}
\expandafter\def\csname res@luna-v1-validation-s0-epoch3-reasoning-M\endcsname{0.16}
\expandafter\def\csname res@luna-v1-validation-s0-epoch3-per-run-tokens-k\endcsname{591}
\expandafter\def\csname res@luna-v1-validation-s0-epoch3-per-run-tokens-nocache-k\endcsname{59}
\expandafter\def\csname res@luna-v1-validation-all-token-runs\endcsname{315}
\expandafter\def\csname res@luna-v1-validation-all-tokens-M\endcsname{194.21}
\expandafter\def\csname res@luna-v1-validation-all-tokens-nocache-M\endcsname{18.65}
\expandafter\def\csname res@luna-v1-validation-all-cached-share\endcsname{91}
\expandafter\def\csname res@luna-v1-validation-all-reasoning-M\endcsname{0.51}
\expandafter\def\csname res@luna-v1-validation-all-per-run-tokens-k\endcsname{617}
\expandafter\def\csname res@luna-v1-validation-all-per-run-tokens-nocache-k\endcsname{59}
\expandafter\def\csname res@luna-v1-train-steps-token-runs\endcsname{240}
\expandafter\def\csname res@luna-v1-train-steps-tokens-M\endcsname{114.15}
\expandafter\def\csname res@luna-v1-train-steps-tokens-nocache-M\endcsname{11.58}
\expandafter\def\csname res@luna-v1-train-steps-cached-share\endcsname{91}
\expandafter\def\csname res@luna-v1-train-steps-reasoning-M\endcsname{0.35}
\expandafter\def\csname res@luna-v1-train-steps-per-run-tokens-k\endcsname{476}
\expandafter\def\csname res@luna-v1-train-steps-per-run-tokens-nocache-k\endcsname{48}
\expandafter\def\csname res@luna-v1-train-gate-token-runs\endcsname{561}
\expandafter\def\csname res@luna-v1-train-gate-tokens-M\endcsname{281.70}
\expandafter\def\csname res@luna-v1-train-gate-tokens-nocache-M\endcsname{27.83}
\expandafter\def\csname res@luna-v1-train-gate-cached-share\endcsname{91}
\expandafter\def\csname res@luna-v1-train-gate-reasoning-M\endcsname{0.84}
\expandafter\def\csname res@luna-v1-train-gate-per-run-tokens-k\endcsname{502}
\expandafter\def\csname res@luna-v1-train-gate-per-run-tokens-nocache-k\endcsname{50}
\expandafter\def\csname res@luna-v1-train-initial-token-runs\endcsname{80}
\expandafter\def\csname res@luna-v1-train-initial-tokens-M\endcsname{45.00}
\expandafter\def\csname res@luna-v1-train-initial-tokens-nocache-M\endcsname{3.78}
\expandafter\def\csname res@luna-v1-train-initial-cached-share\endcsname{92}
\expandafter\def\csname res@luna-v1-train-initial-reasoning-M\endcsname{0.11}
\expandafter\def\csname res@luna-v1-train-initial-per-run-tokens-k\endcsname{563}
\expandafter\def\csname res@luna-v1-train-initial-per-run-tokens-nocache-k\endcsname{47}
\expandafter\def\csname res@luna-v1-train-loop-validation-token-runs\endcsname{75}
\expandafter\def\csname res@luna-v1-train-loop-validation-tokens-M\endcsname{37.30}
\expandafter\def\csname res@luna-v1-train-loop-validation-tokens-nocache-M\endcsname{3.57}
\expandafter\def\csname res@luna-v1-train-loop-validation-cached-share\endcsname{92}
\expandafter\def\csname res@luna-v1-train-loop-validation-reasoning-M\endcsname{0.12}
\expandafter\def\csname res@luna-v1-train-loop-validation-per-run-tokens-k\endcsname{497}
\expandafter\def\csname res@luna-v1-train-loop-validation-per-run-tokens-nocache-k\endcsname{48}
\expandafter\def\csname res@luna-v3-test-start-token-runs\endcsname{210}
\expandafter\def\csname res@luna-v3-test-start-tokens-M\endcsname{93.67}
\expandafter\def\csname res@luna-v3-test-start-tokens-nocache-M\endcsname{11.04}
\expandafter\def\csname res@luna-v3-test-start-cached-share\endcsname{89}
\expandafter\def\csname res@luna-v3-test-start-reasoning-M\endcsname{0.29}
\expandafter\def\csname res@luna-v3-test-start-per-run-tokens-k\endcsname{446}
\expandafter\def\csname res@luna-v3-test-start-per-run-tokens-nocache-k\endcsname{53}
\expandafter\def\csname res@luna-v3-test_hard-start-token-runs\endcsname{105}
\expandafter\def\csname res@luna-v3-test_hard-start-tokens-M\endcsname{55.09}
\expandafter\def\csname res@luna-v3-test_hard-start-tokens-nocache-M\endcsname{5.60}
\expandafter\def\csname res@luna-v3-test_hard-start-cached-share\endcsname{91}
\expandafter\def\csname res@luna-v3-test_hard-start-reasoning-M\endcsname{0.17}
\expandafter\def\csname res@luna-v3-test_hard-start-per-run-tokens-k\endcsname{525}
\expandafter\def\csname res@luna-v3-test_hard-start-per-run-tokens-nocache-k\endcsname{53}
\expandafter\def\csname res@luna-v3-test_easy-start-token-runs\endcsname{105}
\expandafter\def\csname res@luna-v3-test_easy-start-tokens-M\endcsname{38.58}
\expandafter\def\csname res@luna-v3-test_easy-start-tokens-nocache-M\endcsname{5.44}
\expandafter\def\csname res@luna-v3-test_easy-start-cached-share\endcsname{87}
\expandafter\def\csname res@luna-v3-test_easy-start-reasoning-M\endcsname{0.13}
\expandafter\def\csname res@luna-v3-test_easy-start-per-run-tokens-k\endcsname{367}
\expandafter\def\csname res@luna-v3-test_easy-start-per-run-tokens-nocache-k\endcsname{52}
\expandafter\def\csname res@luna-v3-test-best-token-runs\endcsname{210}
\expandafter\def\csname res@luna-v3-test-best-tokens-M\endcsname{88.38}
\expandafter\def\csname res@luna-v3-test-best-tokens-nocache-M\endcsname{11.07}
\expandafter\def\csname res@luna-v3-test-best-cached-share\endcsname{89}
\expandafter\def\csname res@luna-v3-test-best-reasoning-M\endcsname{0.28}
\expandafter\def\csname res@luna-v3-test-best-per-run-tokens-k\endcsname{421}
\expandafter\def\csname res@luna-v3-test-best-per-run-tokens-nocache-k\endcsname{53}
\expandafter\def\csname res@luna-v3-test_hard-best-token-runs\endcsname{105}
\expandafter\def\csname res@luna-v3-test_hard-best-tokens-M\endcsname{52.86}
\expandafter\def\csname res@luna-v3-test_hard-best-tokens-nocache-M\endcsname{5.96}
\expandafter\def\csname res@luna-v3-test_hard-best-cached-share\endcsname{90}
\expandafter\def\csname res@luna-v3-test_hard-best-reasoning-M\endcsname{0.17}
\expandafter\def\csname res@luna-v3-test_hard-best-per-run-tokens-k\endcsname{503}
\expandafter\def\csname res@luna-v3-test_hard-best-per-run-tokens-nocache-k\endcsname{57}
\expandafter\def\csname res@luna-v3-test_easy-best-token-runs\endcsname{105}
\expandafter\def\csname res@luna-v3-test_easy-best-tokens-M\endcsname{35.52}
\expandafter\def\csname res@luna-v3-test_easy-best-tokens-nocache-M\endcsname{5.11}
\expandafter\def\csname res@luna-v3-test_easy-best-cached-share\endcsname{87}
\expandafter\def\csname res@luna-v3-test_easy-best-reasoning-M\endcsname{0.10}
\expandafter\def\csname res@luna-v3-test_easy-best-per-run-tokens-k\endcsname{338}
\expandafter\def\csname res@luna-v3-test_easy-best-per-run-tokens-nocache-k\endcsname{49}
\expandafter\def\csname res@luna-v3-validation-start-token-runs\endcsname{105}
\expandafter\def\csname res@luna-v3-validation-start-tokens-M\endcsname{62.11}
\expandafter\def\csname res@luna-v3-validation-start-tokens-nocache-M\endcsname{6.13}
\expandafter\def\csname res@luna-v3-validation-start-cached-share\endcsname{91}
\expandafter\def\csname res@luna-v3-validation-start-reasoning-M\endcsname{0.17}
\expandafter\def\csname res@luna-v3-validation-start-per-run-tokens-k\endcsname{592}
\expandafter\def\csname res@luna-v3-validation-start-per-run-tokens-nocache-k\endcsname{58}
\expandafter\def\csname res@luna-v3-validation-s0-epoch1-token-runs\endcsname{105}
\expandafter\def\csname res@luna-v3-validation-s0-epoch1-tokens-M\endcsname{63.88}
\expandafter\def\csname res@luna-v3-validation-s0-epoch1-tokens-nocache-M\endcsname{6.21}
\expandafter\def\csname res@luna-v3-validation-s0-epoch1-cached-share\endcsname{91}
\expandafter\def\csname res@luna-v3-validation-s0-epoch1-reasoning-M\endcsname{0.15}
\expandafter\def\csname res@luna-v3-validation-s0-epoch1-per-run-tokens-k\endcsname{608}
\expandafter\def\csname res@luna-v3-validation-s0-epoch1-per-run-tokens-nocache-k\endcsname{59}
\expandafter\def\csname res@luna-v3-validation-s0-epoch2-token-runs\endcsname{105}
\expandafter\def\csname res@luna-v3-validation-s0-epoch2-tokens-M\endcsname{61.84}
\expandafter\def\csname res@luna-v3-validation-s0-epoch2-tokens-nocache-M\endcsname{6.28}
\expandafter\def\csname res@luna-v3-validation-s0-epoch2-cached-share\endcsname{91}
\expandafter\def\csname res@luna-v3-validation-s0-epoch2-reasoning-M\endcsname{0.17}
\expandafter\def\csname res@luna-v3-validation-s0-epoch2-per-run-tokens-k\endcsname{589}
\expandafter\def\csname res@luna-v3-validation-s0-epoch2-per-run-tokens-nocache-k\endcsname{60}
\expandafter\def\csname res@luna-v3-validation-s0-epoch3-token-runs\endcsname{105}
\expandafter\def\csname res@luna-v3-validation-s0-epoch3-tokens-M\endcsname{51.63}
\expandafter\def\csname res@luna-v3-validation-s0-epoch3-tokens-nocache-M\endcsname{5.56}
\expandafter\def\csname res@luna-v3-validation-s0-epoch3-cached-share\endcsname{90}
\expandafter\def\csname res@luna-v3-validation-s0-epoch3-reasoning-M\endcsname{0.14}
\expandafter\def\csname res@luna-v3-validation-s0-epoch3-per-run-tokens-k\endcsname{492}
\expandafter\def\csname res@luna-v3-validation-s0-epoch3-per-run-tokens-nocache-k\endcsname{53}
\expandafter\def\csname res@luna-v3-validation-all-token-runs\endcsname{420}
\expandafter\def\csname res@luna-v3-validation-all-tokens-M\endcsname{239.46}
\expandafter\def\csname res@luna-v3-validation-all-tokens-nocache-M\endcsname{24.18}
\expandafter\def\csname res@luna-v3-validation-all-cached-share\endcsname{91}
\expandafter\def\csname res@luna-v3-validation-all-reasoning-M\endcsname{0.63}
\expandafter\def\csname res@luna-v3-validation-all-per-run-tokens-k\endcsname{570}
\expandafter\def\csname res@luna-v3-validation-all-per-run-tokens-nocache-k\endcsname{58}
\expandafter\def\csname res@luna-v3-train-steps-token-runs\endcsname{240}
\expandafter\def\csname res@luna-v3-train-steps-tokens-M\endcsname{117.82}
\expandafter\def\csname res@luna-v3-train-steps-tokens-nocache-M\endcsname{13.04}
\expandafter\def\csname res@luna-v3-train-steps-cached-share\endcsname{90}
\expandafter\def\csname res@luna-v3-train-steps-reasoning-M\endcsname{0.27}
\expandafter\def\csname res@luna-v3-train-steps-per-run-tokens-k\endcsname{491}
\expandafter\def\csname res@luna-v3-train-steps-per-run-tokens-nocache-k\endcsname{54}
\expandafter\def\csname res@luna-v3-train-loop-validation-token-runs\endcsname{75}
\expandafter\def\csname res@luna-v3-train-loop-validation-tokens-M\endcsname{37.96}
\expandafter\def\csname res@luna-v3-train-loop-validation-tokens-nocache-M\endcsname{4.05}
\expandafter\def\csname res@luna-v3-train-loop-validation-cached-share\endcsname{90}
\expandafter\def\csname res@luna-v3-train-loop-validation-reasoning-M\endcsname{0.08}
\expandafter\def\csname res@luna-v3-train-loop-validation-per-run-tokens-k\endcsname{506}
\expandafter\def\csname res@luna-v3-train-loop-validation-per-run-tokens-nocache-k\endcsname{54}
\expandafter\def\csname res@luna-v4_full_memory-test-start-token-runs\endcsname{210}
\expandafter\def\csname res@luna-v4_full_memory-test-start-tokens-M\endcsname{83.73}
\expandafter\def\csname res@luna-v4_full_memory-test-start-tokens-nocache-M\endcsname{9.74}
\expandafter\def\csname res@luna-v4_full_memory-test-start-cached-share\endcsname{90}
\expandafter\def\csname res@luna-v4_full_memory-test-start-reasoning-M\endcsname{0.30}
\expandafter\def\csname res@luna-v4_full_memory-test-start-per-run-tokens-k\endcsname{399}
\expandafter\def\csname res@luna-v4_full_memory-test-start-per-run-tokens-nocache-k\endcsname{46}
\expandafter\def\csname res@luna-v4_full_memory-test_hard-start-token-runs\endcsname{105}
\expandafter\def\csname res@luna-v4_full_memory-test_hard-start-tokens-M\endcsname{49.87}
\expandafter\def\csname res@luna-v4_full_memory-test_hard-start-tokens-nocache-M\endcsname{5.43}
\expandafter\def\csname res@luna-v4_full_memory-test_hard-start-cached-share\endcsname{90}
\expandafter\def\csname res@luna-v4_full_memory-test_hard-start-reasoning-M\endcsname{0.19}
\expandafter\def\csname res@luna-v4_full_memory-test_hard-start-per-run-tokens-k\endcsname{475}
\expandafter\def\csname res@luna-v4_full_memory-test_hard-start-per-run-tokens-nocache-k\endcsname{52}
\expandafter\def\csname res@luna-v4_full_memory-test_easy-start-token-runs\endcsname{105}
\expandafter\def\csname res@luna-v4_full_memory-test_easy-start-tokens-M\endcsname{33.86}
\expandafter\def\csname res@luna-v4_full_memory-test_easy-start-tokens-nocache-M\endcsname{4.32}
\expandafter\def\csname res@luna-v4_full_memory-test_easy-start-cached-share\endcsname{89}
\expandafter\def\csname res@luna-v4_full_memory-test_easy-start-reasoning-M\endcsname{0.11}
\expandafter\def\csname res@luna-v4_full_memory-test_easy-start-per-run-tokens-k\endcsname{322}
\expandafter\def\csname res@luna-v4_full_memory-test_easy-start-per-run-tokens-nocache-k\endcsname{41}
\expandafter\def\csname res@luna-v4_full_memory-test-best-token-runs\endcsname{210}
\expandafter\def\csname res@luna-v4_full_memory-test-best-tokens-M\endcsname{82.26}
\expandafter\def\csname res@luna-v4_full_memory-test-best-tokens-nocache-M\endcsname{9.50}
\expandafter\def\csname res@luna-v4_full_memory-test-best-cached-share\endcsname{90}
\expandafter\def\csname res@luna-v4_full_memory-test-best-reasoning-M\endcsname{0.29}
\expandafter\def\csname res@luna-v4_full_memory-test-best-per-run-tokens-k\endcsname{392}
\expandafter\def\csname res@luna-v4_full_memory-test-best-per-run-tokens-nocache-k\endcsname{45}
\expandafter\def\csname res@luna-v4_full_memory-test_hard-best-token-runs\endcsname{105}
\expandafter\def\csname res@luna-v4_full_memory-test_hard-best-tokens-M\endcsname{50.71}
\expandafter\def\csname res@luna-v4_full_memory-test_hard-best-tokens-nocache-M\endcsname{5.15}
\expandafter\def\csname res@luna-v4_full_memory-test_hard-best-cached-share\endcsname{91}
\expandafter\def\csname res@luna-v4_full_memory-test_hard-best-reasoning-M\endcsname{0.19}
\expandafter\def\csname res@luna-v4_full_memory-test_hard-best-per-run-tokens-k\endcsname{483}
\expandafter\def\csname res@luna-v4_full_memory-test_hard-best-per-run-tokens-nocache-k\endcsname{49}
\expandafter\def\csname res@luna-v4_full_memory-test_easy-best-token-runs\endcsname{105}
\expandafter\def\csname res@luna-v4_full_memory-test_easy-best-tokens-M\endcsname{31.55}
\expandafter\def\csname res@luna-v4_full_memory-test_easy-best-tokens-nocache-M\endcsname{4.35}
\expandafter\def\csname res@luna-v4_full_memory-test_easy-best-cached-share\endcsname{88}
\expandafter\def\csname res@luna-v4_full_memory-test_easy-best-reasoning-M\endcsname{0.10}
\expandafter\def\csname res@luna-v4_full_memory-test_easy-best-per-run-tokens-k\endcsname{301}
\expandafter\def\csname res@luna-v4_full_memory-test_easy-best-per-run-tokens-nocache-k\endcsname{41}
\expandafter\def\csname res@luna-v4_full_memory-validation-start-token-runs\endcsname{105}
\expandafter\def\csname res@luna-v4_full_memory-validation-start-tokens-M\endcsname{54.57}
\expandafter\def\csname res@luna-v4_full_memory-validation-start-tokens-nocache-M\endcsname{5.76}
\expandafter\def\csname res@luna-v4_full_memory-validation-start-cached-share\endcsname{91}
\expandafter\def\csname res@luna-v4_full_memory-validation-start-reasoning-M\endcsname{0.18}
\expandafter\def\csname res@luna-v4_full_memory-validation-start-per-run-tokens-k\endcsname{520}
\expandafter\def\csname res@luna-v4_full_memory-validation-start-per-run-tokens-nocache-k\endcsname{55}
\expandafter\def\csname res@luna-v4_full_memory-validation-s0-epoch1-token-runs\endcsname{105}
\expandafter\def\csname res@luna-v4_full_memory-validation-s0-epoch1-tokens-M\endcsname{48.21}
\expandafter\def\csname res@luna-v4_full_memory-validation-s0-epoch1-tokens-nocache-M\endcsname{5.44}
\expandafter\def\csname res@luna-v4_full_memory-validation-s0-epoch1-cached-share\endcsname{90}
\expandafter\def\csname res@luna-v4_full_memory-validation-s0-epoch1-reasoning-M\endcsname{0.17}
\expandafter\def\csname res@luna-v4_full_memory-validation-s0-epoch1-per-run-tokens-k\endcsname{459}
\expandafter\def\csname res@luna-v4_full_memory-validation-s0-epoch1-per-run-tokens-nocache-k\endcsname{52}
\expandafter\def\csname res@luna-v4_full_memory-validation-s0-epoch2-token-runs\endcsname{105}
\expandafter\def\csname res@luna-v4_full_memory-validation-s0-epoch2-tokens-M\endcsname{46.29}
\expandafter\def\csname res@luna-v4_full_memory-validation-s0-epoch2-tokens-nocache-M\endcsname{5.47}
\expandafter\def\csname res@luna-v4_full_memory-validation-s0-epoch2-cached-share\endcsname{89}
\expandafter\def\csname res@luna-v4_full_memory-validation-s0-epoch2-reasoning-M\endcsname{0.17}
\expandafter\def\csname res@luna-v4_full_memory-validation-s0-epoch2-per-run-tokens-k\endcsname{441}
\expandafter\def\csname res@luna-v4_full_memory-validation-s0-epoch2-per-run-tokens-nocache-k\endcsname{52}
\expandafter\def\csname res@luna-v4_full_memory-validation-s0-epoch3-token-runs\endcsname{105}
\expandafter\def\csname res@luna-v4_full_memory-validation-s0-epoch3-tokens-M\endcsname{45.94}
\expandafter\def\csname res@luna-v4_full_memory-validation-s0-epoch3-tokens-nocache-M\endcsname{5.72}
\expandafter\def\csname res@luna-v4_full_memory-validation-s0-epoch3-cached-share\endcsname{89}
\expandafter\def\csname res@luna-v4_full_memory-validation-s0-epoch3-reasoning-M\endcsname{0.17}
\expandafter\def\csname res@luna-v4_full_memory-validation-s0-epoch3-per-run-tokens-k\endcsname{438}
\expandafter\def\csname res@luna-v4_full_memory-validation-s0-epoch3-per-run-tokens-nocache-k\endcsname{54}
\expandafter\def\csname res@luna-v4_full_memory-validation-all-token-runs\endcsname{420}
\expandafter\def\csname res@luna-v4_full_memory-validation-all-tokens-M\endcsname{195.02}
\expandafter\def\csname res@luna-v4_full_memory-validation-all-tokens-nocache-M\endcsname{22.39}
\expandafter\def\csname res@luna-v4_full_memory-validation-all-cached-share\endcsname{90}
\expandafter\def\csname res@luna-v4_full_memory-validation-all-reasoning-M\endcsname{0.69}
\expandafter\def\csname res@luna-v4_full_memory-validation-all-per-run-tokens-k\endcsname{464}
\expandafter\def\csname res@luna-v4_full_memory-validation-all-per-run-tokens-nocache-k\endcsname{53}
\expandafter\def\csname res@luna-v4_full_memory-train-steps-token-runs\endcsname{240}
\expandafter\def\csname res@luna-v4_full_memory-train-steps-tokens-M\endcsname{98.76}
\expandafter\def\csname res@luna-v4_full_memory-train-steps-tokens-nocache-M\endcsname{12.20}
\expandafter\def\csname res@luna-v4_full_memory-train-steps-cached-share\endcsname{89}
\expandafter\def\csname res@luna-v4_full_memory-train-steps-reasoning-M\endcsname{0.36}
\expandafter\def\csname res@luna-v4_full_memory-train-steps-per-run-tokens-k\endcsname{412}
\expandafter\def\csname res@luna-v4_full_memory-train-steps-per-run-tokens-nocache-k\endcsname{51}
\expandafter\def\csname res@luna-v4_full_memory-train-initial-token-runs\endcsname{80}
\expandafter\def\csname res@luna-v4_full_memory-train-initial-tokens-M\endcsname{37.56}
\expandafter\def\csname res@luna-v4_full_memory-train-initial-tokens-nocache-M\endcsname{4.06}
\expandafter\def\csname res@luna-v4_full_memory-train-initial-cached-share\endcsname{90}
\expandafter\def\csname res@luna-v4_full_memory-train-initial-reasoning-M\endcsname{0.11}
\expandafter\def\csname res@luna-v4_full_memory-train-initial-per-run-tokens-k\endcsname{469}
\expandafter\def\csname res@luna-v4_full_memory-train-initial-per-run-tokens-nocache-k\endcsname{51}
\expandafter\def\csname res@luna-v4_partial_memory-test-start-token-runs\endcsname{210}
\expandafter\def\csname res@luna-v4_partial_memory-test-start-tokens-M\endcsname{93.67}
\expandafter\def\csname res@luna-v4_partial_memory-test-start-tokens-nocache-M\endcsname{11.04}
\expandafter\def\csname res@luna-v4_partial_memory-test-start-cached-share\endcsname{89}
\expandafter\def\csname res@luna-v4_partial_memory-test-start-reasoning-M\endcsname{0.29}
\expandafter\def\csname res@luna-v4_partial_memory-test-start-per-run-tokens-k\endcsname{446}
\expandafter\def\csname res@luna-v4_partial_memory-test-start-per-run-tokens-nocache-k\endcsname{53}
\expandafter\def\csname res@luna-v4_partial_memory-test_hard-start-token-runs\endcsname{105}
\expandafter\def\csname res@luna-v4_partial_memory-test_hard-start-tokens-M\endcsname{55.09}
\expandafter\def\csname res@luna-v4_partial_memory-test_hard-start-tokens-nocache-M\endcsname{5.60}
\expandafter\def\csname res@luna-v4_partial_memory-test_hard-start-cached-share\endcsname{91}
\expandafter\def\csname res@luna-v4_partial_memory-test_hard-start-reasoning-M\endcsname{0.17}
\expandafter\def\csname res@luna-v4_partial_memory-test_hard-start-per-run-tokens-k\endcsname{525}
\expandafter\def\csname res@luna-v4_partial_memory-test_hard-start-per-run-tokens-nocache-k\endcsname{53}
\expandafter\def\csname res@luna-v4_partial_memory-test_easy-start-token-runs\endcsname{105}
\expandafter\def\csname res@luna-v4_partial_memory-test_easy-start-tokens-M\endcsname{38.58}
\expandafter\def\csname res@luna-v4_partial_memory-test_easy-start-tokens-nocache-M\endcsname{5.44}
\expandafter\def\csname res@luna-v4_partial_memory-test_easy-start-cached-share\endcsname{87}
\expandafter\def\csname res@luna-v4_partial_memory-test_easy-start-reasoning-M\endcsname{0.13}
\expandafter\def\csname res@luna-v4_partial_memory-test_easy-start-per-run-tokens-k\endcsname{367}
\expandafter\def\csname res@luna-v4_partial_memory-test_easy-start-per-run-tokens-nocache-k\endcsname{52}
\expandafter\def\csname res@luna-v4_partial_memory-test-best-token-runs\endcsname{210}
\expandafter\def\csname res@luna-v4_partial_memory-test-best-tokens-M\endcsname{85.34}
\expandafter\def\csname res@luna-v4_partial_memory-test-best-tokens-nocache-M\endcsname{10.45}
\expandafter\def\csname res@luna-v4_partial_memory-test-best-cached-share\endcsname{89}
\expandafter\def\csname res@luna-v4_partial_memory-test-best-reasoning-M\endcsname{0.30}
\expandafter\def\csname res@luna-v4_partial_memory-test-best-per-run-tokens-k\endcsname{406}
\expandafter\def\csname res@luna-v4_partial_memory-test-best-per-run-tokens-nocache-k\endcsname{50}
\expandafter\def\csname res@luna-v4_partial_memory-test_hard-best-token-runs\endcsname{105}
\expandafter\def\csname res@luna-v4_partial_memory-test_hard-best-tokens-M\endcsname{47.71}
\expandafter\def\csname res@luna-v4_partial_memory-test_hard-best-tokens-nocache-M\endcsname{5.39}
\expandafter\def\csname res@luna-v4_partial_memory-test_hard-best-cached-share\endcsname{90}
\expandafter\def\csname res@luna-v4_partial_memory-test_hard-best-reasoning-M\endcsname{0.18}
\expandafter\def\csname res@luna-v4_partial_memory-test_hard-best-per-run-tokens-k\endcsname{454}
\expandafter\def\csname res@luna-v4_partial_memory-test_hard-best-per-run-tokens-nocache-k\endcsname{51}
\expandafter\def\csname res@luna-v4_partial_memory-test_easy-best-token-runs\endcsname{105}
\expandafter\def\csname res@luna-v4_partial_memory-test_easy-best-tokens-M\endcsname{37.63}
\expandafter\def\csname res@luna-v4_partial_memory-test_easy-best-tokens-nocache-M\endcsname{5.07}
\expandafter\def\csname res@luna-v4_partial_memory-test_easy-best-cached-share\endcsname{88}
\expandafter\def\csname res@luna-v4_partial_memory-test_easy-best-reasoning-M\endcsname{0.12}
\expandafter\def\csname res@luna-v4_partial_memory-test_easy-best-per-run-tokens-k\endcsname{358}
\expandafter\def\csname res@luna-v4_partial_memory-test_easy-best-per-run-tokens-nocache-k\endcsname{48}
\expandafter\def\csname res@luna-v4_partial_memory-validation-start-token-runs\endcsname{105}
\expandafter\def\csname res@luna-v4_partial_memory-validation-start-tokens-M\endcsname{62.11}
\expandafter\def\csname res@luna-v4_partial_memory-validation-start-tokens-nocache-M\endcsname{6.13}
\expandafter\def\csname res@luna-v4_partial_memory-validation-start-cached-share\endcsname{91}
\expandafter\def\csname res@luna-v4_partial_memory-validation-start-reasoning-M\endcsname{0.17}
\expandafter\def\csname res@luna-v4_partial_memory-validation-start-per-run-tokens-k\endcsname{592}
\expandafter\def\csname res@luna-v4_partial_memory-validation-start-per-run-tokens-nocache-k\endcsname{58}
\expandafter\def\csname res@luna-v4_partial_memory-validation-s0-epoch1-token-runs\endcsname{105}
\expandafter\def\csname res@luna-v4_partial_memory-validation-s0-epoch1-tokens-M\endcsname{60.08}
\expandafter\def\csname res@luna-v4_partial_memory-validation-s0-epoch1-tokens-nocache-M\endcsname{6.12}
\expandafter\def\csname res@luna-v4_partial_memory-validation-s0-epoch1-cached-share\endcsname{91}
\expandafter\def\csname res@luna-v4_partial_memory-validation-s0-epoch1-reasoning-M\endcsname{0.15}
\expandafter\def\csname res@luna-v4_partial_memory-validation-s0-epoch1-per-run-tokens-k\endcsname{572}
\expandafter\def\csname res@luna-v4_partial_memory-validation-s0-epoch1-per-run-tokens-nocache-k\endcsname{58}
\expandafter\def\csname res@luna-v4_partial_memory-validation-s0-epoch2-token-runs\endcsname{105}
\expandafter\def\csname res@luna-v4_partial_memory-validation-s0-epoch2-tokens-M\endcsname{55.43}
\expandafter\def\csname res@luna-v4_partial_memory-validation-s0-epoch2-tokens-nocache-M\endcsname{5.76}
\expandafter\def\csname res@luna-v4_partial_memory-validation-s0-epoch2-cached-share\endcsname{91}
\expandafter\def\csname res@luna-v4_partial_memory-validation-s0-epoch2-reasoning-M\endcsname{0.16}
\expandafter\def\csname res@luna-v4_partial_memory-validation-s0-epoch2-per-run-tokens-k\endcsname{528}
\expandafter\def\csname res@luna-v4_partial_memory-validation-s0-epoch2-per-run-tokens-nocache-k\endcsname{55}
\expandafter\def\csname res@luna-v4_partial_memory-validation-s0-epoch3-token-runs\endcsname{105}
\expandafter\def\csname res@luna-v4_partial_memory-validation-s0-epoch3-tokens-M\endcsname{47.45}
\expandafter\def\csname res@luna-v4_partial_memory-validation-s0-epoch3-tokens-nocache-M\endcsname{5.34}
\expandafter\def\csname res@luna-v4_partial_memory-validation-s0-epoch3-cached-share\endcsname{90}
\expandafter\def\csname res@luna-v4_partial_memory-validation-s0-epoch3-reasoning-M\endcsname{0.16}
\expandafter\def\csname res@luna-v4_partial_memory-validation-s0-epoch3-per-run-tokens-k\endcsname{452}
\expandafter\def\csname res@luna-v4_partial_memory-validation-s0-epoch3-per-run-tokens-nocache-k\endcsname{51}
\expandafter\def\csname res@luna-v4_partial_memory-validation-all-token-runs\endcsname{420}
\expandafter\def\csname res@luna-v4_partial_memory-validation-all-tokens-M\endcsname{225.07}
\expandafter\def\csname res@luna-v4_partial_memory-validation-all-tokens-nocache-M\endcsname{23.35}
\expandafter\def\csname res@luna-v4_partial_memory-validation-all-cached-share\endcsname{91}
\expandafter\def\csname res@luna-v4_partial_memory-validation-all-reasoning-M\endcsname{0.63}
\expandafter\def\csname res@luna-v4_partial_memory-validation-all-per-run-tokens-k\endcsname{536}
\expandafter\def\csname res@luna-v4_partial_memory-validation-all-per-run-tokens-nocache-k\endcsname{56}
\expandafter\def\csname res@luna-v4_partial_memory-train-steps-token-runs\endcsname{240}
\expandafter\def\csname res@luna-v4_partial_memory-train-steps-tokens-M\endcsname{116.14}
\expandafter\def\csname res@luna-v4_partial_memory-train-steps-tokens-nocache-M\endcsname{11.50}
\expandafter\def\csname res@luna-v4_partial_memory-train-steps-cached-share\endcsname{91}
\expandafter\def\csname res@luna-v4_partial_memory-train-steps-reasoning-M\endcsname{0.27}
\expandafter\def\csname res@luna-v4_partial_memory-train-steps-per-run-tokens-k\endcsname{484}
\expandafter\def\csname res@luna-v4_partial_memory-train-steps-per-run-tokens-nocache-k\endcsname{48}
\expandafter\def\csname res@luna-v4_partial_memory-train-loop-validation-token-runs\endcsname{75}
\expandafter\def\csname res@luna-v4_partial_memory-train-loop-validation-tokens-M\endcsname{38.70}
\expandafter\def\csname res@luna-v4_partial_memory-train-loop-validation-tokens-nocache-M\endcsname{3.53}
\expandafter\def\csname res@luna-v4_partial_memory-train-loop-validation-cached-share\endcsname{92}
\expandafter\def\csname res@luna-v4_partial_memory-train-loop-validation-reasoning-M\endcsname{0.09}
\expandafter\def\csname res@luna-v4_partial_memory-train-loop-validation-per-run-tokens-k\endcsname{516}
\expandafter\def\csname res@luna-v4_partial_memory-train-loop-validation-per-run-tokens-nocache-k\endcsname{47}
\expandafter\def\csname res@sol-initial_skill-test-initial_skill-token-runs\endcsname{210}
\expandafter\def\csname res@sol-initial_skill-test-initial_skill-tokens-M\endcsname{78.70}
\expandafter\def\csname res@sol-initial_skill-test-initial_skill-tokens-nocache-M\endcsname{10.14}
\expandafter\def\csname res@sol-initial_skill-test-initial_skill-cached-share\endcsname{88}
\expandafter\def\csname res@sol-initial_skill-test-initial_skill-reasoning-M\endcsname{0.10}
\expandafter\def\csname res@sol-initial_skill-test-initial_skill-per-run-tokens-k\endcsname{375}
\expandafter\def\csname res@sol-initial_skill-test-initial_skill-per-run-tokens-nocache-k\endcsname{48}
\expandafter\def\csname res@sol-initial_skill-test_hard-initial_skill-token-runs\endcsname{105}
\expandafter\def\csname res@sol-initial_skill-test_hard-initial_skill-tokens-M\endcsname{45.53}
\expandafter\def\csname res@sol-initial_skill-test_hard-initial_skill-tokens-nocache-M\endcsname{5.35}
\expandafter\def\csname res@sol-initial_skill-test_hard-initial_skill-cached-share\endcsname{89}
\expandafter\def\csname res@sol-initial_skill-test_hard-initial_skill-reasoning-M\endcsname{0.07}
\expandafter\def\csname res@sol-initial_skill-test_hard-initial_skill-per-run-tokens-k\endcsname{434}
\expandafter\def\csname res@sol-initial_skill-test_hard-initial_skill-per-run-tokens-nocache-k\endcsname{51}
\expandafter\def\csname res@sol-initial_skill-test_easy-initial_skill-token-runs\endcsname{105}
\expandafter\def\csname res@sol-initial_skill-test_easy-initial_skill-tokens-M\endcsname{33.17}
\expandafter\def\csname res@sol-initial_skill-test_easy-initial_skill-tokens-nocache-M\endcsname{4.79}
\expandafter\def\csname res@sol-initial_skill-test_easy-initial_skill-cached-share\endcsname{86}
\expandafter\def\csname res@sol-initial_skill-test_easy-initial_skill-reasoning-M\endcsname{0.02}
\expandafter\def\csname res@sol-initial_skill-test_easy-initial_skill-per-run-tokens-k\endcsname{316}
\expandafter\def\csname res@sol-initial_skill-test_easy-initial_skill-per-run-tokens-nocache-k\endcsname{46}
\expandafter\def\csname res@sonnet-initial_skill-test-initial_skill-token-runs\endcsname{210}
\expandafter\def\csname res@sonnet-initial_skill-test-initial_skill-tokens-M\endcsname{86.25}
\expandafter\def\csname res@sonnet-initial_skill-test-initial_skill-tokens-nocache-M\endcsname{7.14}
\expandafter\def\csname res@sonnet-initial_skill-test-initial_skill-cached-share\endcsname{93}
\expandafter\def\csname res@sonnet-initial_skill-test-initial_skill-usd\endcsname{44.36}
\expandafter\def\csname res@sonnet-initial_skill-test-initial_skill-per-run-tokens-k\endcsname{411}
\expandafter\def\csname res@sonnet-initial_skill-test-initial_skill-per-run-tokens-nocache-k\endcsname{34}
\expandafter\def\csname res@sonnet-initial_skill-test-initial_skill-per-run-usd\endcsname{0.211}
\expandafter\def\csname res@sonnet-initial_skill-test_hard-initial_skill-token-runs\endcsname{105}
\expandafter\def\csname res@sonnet-initial_skill-test_hard-initial_skill-tokens-M\endcsname{49.48}
\expandafter\def\csname res@sonnet-initial_skill-test_hard-initial_skill-tokens-nocache-M\endcsname{3.95}
\expandafter\def\csname res@sonnet-initial_skill-test_hard-initial_skill-cached-share\endcsname{93}
\expandafter\def\csname res@sonnet-initial_skill-test_hard-initial_skill-usd\endcsname{25.00}
\expandafter\def\csname res@sonnet-initial_skill-test_hard-initial_skill-per-run-tokens-k\endcsname{471}
\expandafter\def\csname res@sonnet-initial_skill-test_hard-initial_skill-per-run-tokens-nocache-k\endcsname{38}
\expandafter\def\csname res@sonnet-initial_skill-test_hard-initial_skill-per-run-usd\endcsname{0.238}
\expandafter\def\csname res@sonnet-initial_skill-test_easy-initial_skill-token-runs\endcsname{105}
\expandafter\def\csname res@sonnet-initial_skill-test_easy-initial_skill-tokens-M\endcsname{36.77}
\expandafter\def\csname res@sonnet-initial_skill-test_easy-initial_skill-tokens-nocache-M\endcsname{3.19}
\expandafter\def\csname res@sonnet-initial_skill-test_easy-initial_skill-cached-share\endcsname{93}
\expandafter\def\csname res@sonnet-initial_skill-test_easy-initial_skill-usd\endcsname{19.36}
\expandafter\def\csname res@sonnet-initial_skill-test_easy-initial_skill-per-run-tokens-k\endcsname{350}
\expandafter\def\csname res@sonnet-initial_skill-test_easy-initial_skill-per-run-tokens-nocache-k\endcsname{30}
\expandafter\def\csname res@sonnet-initial_skill-test_easy-initial_skill-per-run-usd\endcsname{0.184}

%% file: data/cost.tex
\providecommand{\cost}[1]{\ifcsname cost@#1\endcsname\csname cost@#1\endcsname\else\textbf{??#1}\fi}
\expandafter\def\csname cost@haiku-v1-runs\endcsname{650}
\expandafter\def\csname cost@haiku-v1-batch-runs\endcsname{240}
\expandafter\def\csname cost@haiku-v1-probe-runs\endcsname{410}
\expandafter\def\csname cost@haiku-v1-input-M\endcsname{517}
\expandafter\def\csname cost@haiku-v1-output-M\endcsname{14.8}
\expandafter\def\csname cost@haiku-v1-per-run-k\endcsname{795}
\expandafter\def\csname cost@haiku-v1-with-tokens\endcsname{650}
\expandafter\def\csname cost@haiku-v1-steps\endcsname{12}
\expandafter\def\csname cost@haiku-v1-steps-with-tokens\endcsname{12}
\expandafter\def\csname cost@haiku-v3-runs\endcsname{240}
\expandafter\def\csname cost@haiku-v3-batch-runs\endcsname{240}
\expandafter\def\csname cost@haiku-v3-probe-runs\endcsname{0}
\expandafter\def\csname cost@haiku-v3-input-M\endcsname{220}
\expandafter\def\csname cost@haiku-v3-output-M\endcsname{5.8}
\expandafter\def\csname cost@haiku-v3-per-run-k\endcsname{918}
\expandafter\def\csname cost@haiku-v3-with-tokens\endcsname{240}
\expandafter\def\csname cost@haiku-v3-steps\endcsname{12}
\expandafter\def\csname cost@haiku-v3-steps-with-tokens\endcsname{12}
\expandafter\def\csname cost@haiku-v3_sample1-runs\endcsname{240}
\expandafter\def\csname cost@haiku-v3_sample1-batch-runs\endcsname{240}
\expandafter\def\csname cost@haiku-v3_sample1-probe-runs\endcsname{0}
\expandafter\def\csname cost@haiku-v3_sample1-input-M\endcsname{215}
\expandafter\def\csname cost@haiku-v3_sample1-output-M\endcsname{6.4}
\expandafter\def\csname cost@haiku-v3_sample1-per-run-k\endcsname{895}
\expandafter\def\csname cost@haiku-v3_sample1-with-tokens\endcsname{240}
\expandafter\def\csname cost@haiku-v3_sample1-steps\endcsname{12}
\expandafter\def\csname cost@haiku-v3_sample1-steps-with-tokens\endcsname{12}
\expandafter\def\csname cost@haiku-v4-runs\endcsname{240}
\expandafter\def\csname cost@haiku-v4-batch-runs\endcsname{240}
\expandafter\def\csname cost@haiku-v4-probe-runs\endcsname{0}
\expandafter\def\csname cost@haiku-v4-input-M\endcsname{191}
\expandafter\def\csname cost@haiku-v4-output-M\endcsname{5.8}
\expandafter\def\csname cost@haiku-v4-per-run-k\endcsname{794}
\expandafter\def\csname cost@haiku-v4-with-tokens\endcsname{240}
\expandafter\def\csname cost@haiku-v4-steps\endcsname{12}
\expandafter\def\csname cost@haiku-v4-steps-with-tokens\endcsname{12}
\expandafter\def\csname cost@luna-v1-runs\endcsname{801}
\expandafter\def\csname cost@luna-v1-batch-runs\endcsname{240}
\expandafter\def\csname cost@luna-v1-probe-runs\endcsname{561}
\expandafter\def\csname cost@luna-v1-input-M\endcsname{391}
\expandafter\def\csname cost@luna-v1-output-M\endcsname{4.4}
\expandafter\def\csname cost@luna-v1-per-run-k\endcsname{489}
\expandafter\def\csname cost@luna-v1-with-tokens\endcsname{801}
\expandafter\def\csname cost@luna-v1-steps\endcsname{12}
\expandafter\def\csname cost@luna-v1-steps-with-tokens\endcsname{12}
\expandafter\def\csname cost@luna-v3-runs\endcsname{240}
\expandafter\def\csname cost@luna-v3-batch-runs\endcsname{240}
\expandafter\def\csname cost@luna-v3-probe-runs\endcsname{0}
\expandafter\def\csname cost@luna-v3-input-M\endcsname{117}
\expandafter\def\csname cost@luna-v3-output-M\endcsname{1.2}
\expandafter\def\csname cost@luna-v3-per-run-k\endcsname{486}
\expandafter\def\csname cost@luna-v3-with-tokens\endcsname{240}
\expandafter\def\csname cost@luna-v3-steps\endcsname{12}
\expandafter\def\csname cost@luna-v3-steps-with-tokens\endcsname{12}
\expandafter\def\csname cost@luna-v3_sample1-runs\endcsname{240}
\expandafter\def\csname cost@luna-v3_sample1-batch-runs\endcsname{240}
\expandafter\def\csname cost@luna-v3_sample1-probe-runs\endcsname{0}
\expandafter\def\csname cost@luna-v3_sample1-input-M\endcsname{103}
\expandafter\def\csname cost@luna-v3_sample1-output-M\endcsname{1.2}
\expandafter\def\csname cost@luna-v3_sample1-per-run-k\endcsname{428}
\expandafter\def\csname cost@luna-v3_sample1-with-tokens\endcsname{240}
\expandafter\def\csname cost@luna-v3_sample1-steps\endcsname{12}
\expandafter\def\csname cost@luna-v3_sample1-steps-with-tokens\endcsname{12}
\expandafter\def\csname cost@luna-v4_full_memory-runs\endcsname{240}
\expandafter\def\csname cost@luna-v4_full_memory-batch-runs\endcsname{240}
\expandafter\def\csname cost@luna-v4_full_memory-probe-runs\endcsname{0}
\expandafter\def\csname cost@luna-v4_full_memory-input-M\endcsname{97}
\expandafter\def\csname cost@luna-v4_full_memory-output-M\endcsname{1.3}
\expandafter\def\csname cost@luna-v4_full_memory-per-run-k\endcsname{406}
\expandafter\def\csname cost@luna-v4_full_memory-with-tokens\endcsname{240}
\expandafter\def\csname cost@luna-v4_full_memory-steps\endcsname{12}
\expandafter\def\csname cost@luna-v4_full_memory-steps-with-tokens\endcsname{12}
\expandafter\def\csname cost@luna-v4_partial_memory-runs\endcsname{240}
\expandafter\def\csname cost@luna-v4_partial_memory-batch-runs\endcsname{240}
\expandafter\def\csname cost@luna-v4_partial_memory-probe-runs\endcsname{0}
\expandafter\def\csname cost@luna-v4_partial_memory-input-M\endcsname{115}
\expandafter\def\csname cost@luna-v4_partial_memory-output-M\endcsname{1.2}
\expandafter\def\csname cost@luna-v4_partial_memory-per-run-k\endcsname{479}
\expandafter\def\csname cost@luna-v4_partial_memory-with-tokens\endcsname{240}
\expandafter\def\csname cost@luna-v4_partial_memory-steps\endcsname{12}
\expandafter\def\csname cost@luna-v4_partial_memory-steps-with-tokens\endcsname{12}
\expandafter\def\csname cost@qwen-v1-runs\endcsname{758}
\expandafter\def\csname cost@qwen-v1-batch-runs\endcsname{240}
\expandafter\def\csname cost@qwen-v1-probe-runs\endcsname{518}
\expandafter\def\csname cost@qwen-v1-input-M\endcsname{2001}
\expandafter\def\csname cost@qwen-v1-output-M\endcsname{56.4}
\expandafter\def\csname cost@qwen-v1-per-run-k\endcsname{2640}
\expandafter\def\csname cost@qwen-v1-with-tokens\endcsname{758}
\expandafter\def\csname cost@qwen-v1-steps\endcsname{12}
\expandafter\def\csname cost@qwen-v1-steps-with-tokens\endcsname{12}
\expandafter\def\csname cost@qwen-v3-runs\endcsname{240}
\expandafter\def\csname cost@qwen-v3-batch-runs\endcsname{240}
\expandafter\def\csname cost@qwen-v3-probe-runs\endcsname{0}
\expandafter\def\csname cost@qwen-v3-input-M\endcsname{529}
\expandafter\def\csname cost@qwen-v3-output-M\endcsname{15.5}
\expandafter\def\csname cost@qwen-v3-per-run-k\endcsname{2205}
\expandafter\def\csname cost@qwen-v3-with-tokens\endcsname{240}
\expandafter\def\csname cost@qwen-v3-steps\endcsname{12}
\expandafter\def\csname cost@qwen-v3-steps-with-tokens\endcsname{12}
\expandafter\def\csname cost@qwen-v3_qwen_improver-runs\endcsname{240}
\expandafter\def\csname cost@qwen-v3_qwen_improver-batch-runs\endcsname{240}
\expandafter\def\csname cost@qwen-v3_qwen_improver-probe-runs\endcsname{0}
\expandafter\def\csname cost@qwen-v3_qwen_improver-input-M\endcsname{589}
\expandafter\def\csname cost@qwen-v3_qwen_improver-output-M\endcsname{16.3}
\expandafter\def\csname cost@qwen-v3_qwen_improver-per-run-k\endcsname{2453}
\expandafter\def\csname cost@qwen-v3_qwen_improver-with-tokens\endcsname{240}
\expandafter\def\csname cost@qwen-v3_qwen_improver-steps\endcsname{12}
\expandafter\def\csname cost@qwen-v3_qwen_improver-steps-with-tokens\endcsname{12}
\expandafter\def\csname cost@qwen-v3_sample1-runs\endcsname{240}
\expandafter\def\csname cost@qwen-v3_sample1-batch-runs\endcsname{240}
\expandafter\def\csname cost@qwen-v3_sample1-probe-runs\endcsname{0}
\expandafter\def\csname cost@qwen-v3_sample1-input-M\endcsname{598}
\expandafter\def\csname cost@qwen-v3_sample1-output-M\endcsname{16.8}
\expandafter\def\csname cost@qwen-v3_sample1-per-run-k\endcsname{2490}
\expandafter\def\csname cost@qwen-v3_sample1-with-tokens\endcsname{240}
\expandafter\def\csname cost@qwen-v3_sample1-steps\endcsname{12}
\expandafter\def\csname cost@qwen-v3_sample1-steps-with-tokens\endcsname{12}
\expandafter\def\csname cost@qwen-v4-runs\endcsname{240}
\expandafter\def\csname cost@qwen-v4-batch-runs\endcsname{240}
\expandafter\def\csname cost@qwen-v4-probe-runs\endcsname{0}
\expandafter\def\csname cost@qwen-v4-input-M\endcsname{601}
\expandafter\def\csname cost@qwen-v4-output-M\endcsname{16.9}
\expandafter\def\csname cost@qwen-v4-per-run-k\endcsname{2504}
\expandafter\def\csname cost@qwen-v4-with-tokens\endcsname{240}
\expandafter\def\csname cost@qwen-v4-steps\endcsname{12}
\expandafter\def\csname cost@qwen-v4-steps-with-tokens\endcsname{12}
\expandafter\def\csname cost@qwen-v4_sample1-runs\endcsname{240}
\expandafter\def\csname cost@qwen-v4_sample1-batch-runs\endcsname{240}
\expandafter\def\csname cost@qwen-v4_sample1-probe-runs\endcsname{0}
\expandafter\def\csname cost@qwen-v4_sample1-input-M\endcsname{586}
\expandafter\def\csname cost@qwen-v4_sample1-output-M\endcsname{16.6}
\expandafter\def\csname cost@qwen-v4_sample1-per-run-k\endcsname{2441}
\expandafter\def\csname cost@qwen-v4_sample1-with-tokens\endcsname{240}
\expandafter\def\csname cost@qwen-v4_sample1-steps\endcsname{12}
\expandafter\def\csname cost@qwen-v4_sample1-steps-with-tokens\endcsname{12}

%% file: data/dataset.tex
\providecommand{\ds}[1]{\ifcsname ds@#1\endcsname\csname ds@#1\endcsname\else\textbf{??#1}\fi}
\expandafter\def\csname ds@training-n\endcsname{80}
\expandafter\def\csname ds@training-one\endcsname{60}
\expandafter\def\csname ds@training-two\endcsname{15}
\expandafter\def\csname ds@training-three\endcsname{5}
\expandafter\def\csname ds@training-dock\endcsname{39}
\expandafter\def\csname ds@training-t10\endcsname{41}
\expandafter\def\csname ds@validation-n\endcsname{35}
\expandafter\def\csname ds@validation-one\endcsname{18}
\expandafter\def\csname ds@validation-two\endcsname{12}
\expandafter\def\csname ds@validation-three\endcsname{5}
\expandafter\def\csname ds@validation-dock\endcsname{19}
\expandafter\def\csname ds@validation-t10\endcsname{26}
\expandafter\def\csname ds@test_hard-n\endcsname{35}
\expandafter\def\csname ds@test_hard-one\endcsname{19}
\expandafter\def\csname ds@test_hard-two\endcsname{12}
\expandafter\def\csname ds@test_hard-three\endcsname{4}
\expandafter\def\csname ds@test_hard-dock\endcsname{20}
\expandafter\def\csname ds@test_hard-t10\endcsname{32}
\expandafter\def\csname ds@test_easy-n\endcsname{35}
\expandafter\def\csname ds@test_easy-one\endcsname{21}
\expandafter\def\csname ds@test_easy-two\endcsname{11}
\expandafter\def\csname ds@test_easy-three\endcsname{3}
\expandafter\def\csname ds@test_easy-dock\endcsname{13}
\expandafter\def\csname ds@test_easy-t10\endcsname{1}
\expandafter\def\csname ds@hard-unseen-kinds\endcsname{4}
\expandafter\def\csname ds@hard-unseen-prompts\endcsname{8}

%% file: data/results_metrics.tex
\providecommand{\metric}[1]{\ifcsname metric@#1\endcsname\csname metric@#1\endcsname\else\textbf{??#1}\fi}
\expandafter\def\csname metric@initial-haiku-validation-rate\endcsname{70.5}
\expandafter\def\csname metric@initial-haiku-test_hard-rate\endcsname{58.1}
\expandafter\def\csname metric@initial-haiku-test_hard-rate-range\endcsname{58.1\,{\scriptsize[51.4--65.7]}}
\expandafter\def\csname metric@initial-haiku-test_easy-rate\endcsname{97.1}
\expandafter\def\csname metric@initial-haiku-test_easy-rate-range\endcsname{97.1\,{\scriptsize[94.3--100.0]}}
\expandafter\def\csname metric@initial-luna-validation-rate\endcsname{47.6}
\expandafter\def\csname metric@initial-luna-test_hard-rate\endcsname{38.1}
\expandafter\def\csname metric@initial-luna-test_hard-rate-range\endcsname{38.1\,{\scriptsize[37.1--40.0]}}
\expandafter\def\csname metric@initial-luna-test_easy-rate\endcsname{96.2}
\expandafter\def\csname metric@initial-luna-test_easy-rate-range\endcsname{96.2\,{\scriptsize[94.3--100.0]}}
\expandafter\def\csname metric@initial-qwen-validation-rate\endcsname{57.1}
\expandafter\def\csname metric@initial-qwen-test_hard-rate\endcsname{53.3}
\expandafter\def\csname metric@initial-qwen-test_hard-rate-range\endcsname{53.3\,{\scriptsize[45.7--65.7]}}
\expandafter\def\csname metric@initial-qwen-test_easy-rate\endcsname{86.7}
\expandafter\def\csname metric@initial-qwen-test_easy-rate-range\endcsname{86.7\,{\scriptsize[82.9--91.4]}}
\expandafter\def\csname metric@direct-runs\endcsname{240}
\expandafter\def\csname metric@haiku-v1-final-rules\endcsname{4}
\expandafter\def\csname metric@haiku-v1-training-runs\endcsname{650}
\expandafter\def\csname metric@luna-v1-final-rules\endcsname{5}
\expandafter\def\csname metric@luna-v1-training-runs\endcsname{801}
\expandafter\def\csname metric@qwen-v1-final-rules\endcsname{4}
\expandafter\def\csname metric@qwen-v1-training-runs\endcsname{758}
\expandafter\def\csname metric@haiku-v3-final-rules\endcsname{10}
\expandafter\def\csname metric@luna-v3-final-rules\endcsname{9}
\expandafter\def\csname metric@qwen-v3-final-rules\endcsname{8}
\expandafter\def\csname metric@luna-v3-improver-share\endcsname{3.2}
\expandafter\def\csname metric@haiku-v3-improver-sonnet-requests\endcsname{12}
\expandafter\def\csname metric@luna-v3-improver-sol-requests\endcsname{8}
\expandafter\def\csname metric@configurations\endcsname{9}
\expandafter\def\csname metric@hard-gain-max\endcsname{87.5}
\expandafter\def\csname metric@difficulty-originals-pct\endcsname{62.5}
\expandafter\def\csname metric@difficulty-originals-min\endcsname{58.8}
\expandafter\def\csname metric@difficulty-originals-max\endcsname{65.0}
\expandafter\def\csname metric@difficulty-variants-pct\endcsname{63.5}
\expandafter\def\csname metric@difficulty-variants-min\endcsname{58.8}
\expandafter\def\csname metric@difficulty-variants-max\endcsname{68.8}
\expandafter\def\csname metric@haiku-v3-test_hard-rate\endcsname{86.7}
\expandafter\def\csname metric@haiku-v3-test_easy-rate\endcsname{97.1}
\expandafter\def\csname metric@haiku-v3_sample1-test_hard-rate\endcsname{81.0}
\expandafter\def\csname metric@haiku-v3_sample1-test_easy-rate\endcsname{97.1}
\expandafter\def\csname metric@luna-v3-test_hard-rate\endcsname{71.4}
\expandafter\def\csname metric@luna-v3-test_easy-rate\endcsname{91.4}
\expandafter\def\csname metric@luna-v3_sample1-test_hard-rate\endcsname{61.0}
\expandafter\def\csname metric@luna-v3_sample1-test_easy-rate\endcsname{96.2}
\expandafter\def\csname metric@qwen-v3-test_hard-rate\endcsname{67.6}
\expandafter\def\csname metric@qwen-v3-test_easy-rate\endcsname{97.1}
\expandafter\def\csname metric@qwen-v3_sample1-test_hard-rate\endcsname{80.0}
\expandafter\def\csname metric@qwen-v3_sample1-test_easy-rate\endcsname{92.4}
\expandafter\def\csname metric@haiku-v1-validation-s0-epoch1-rate\endcsname{79.0}
\expandafter\def\csname metric@haiku-v1-validation-s0-epoch2-rate\endcsname{86.7}
\expandafter\def\csname metric@haiku-v1-validation-s0-epoch3-rate\endcsname{96.2}
\expandafter\def\csname metric@haiku-v1-test_hard-best-rate-range\endcsname{86.7\,{\scriptsize[82.9--88.6]}}
\expandafter\def\csname metric@haiku-v1-test_easy-best-rate-range\endcsname{99.0\,{\scriptsize[97.1--100.0]}}
\expandafter\def\csname metric@haiku-v3-validation-s0-epoch1-rate\endcsname{74.3}
\expandafter\def\csname metric@haiku-v3-validation-s0-epoch2-rate\endcsname{94.3}
\expandafter\def\csname metric@haiku-v3-validation-s0-epoch3-rate\endcsname{96.2}
\expandafter\def\csname metric@haiku-v3-test_hard-best-rate-range\endcsname{86.7\,{\scriptsize[82.9--91.4]}}
\expandafter\def\csname metric@haiku-v3-test_easy-best-rate-range\endcsname{97.1\,{\scriptsize[94.3--100.0]}}
\expandafter\def\csname metric@haiku-v4-validation-s0-epoch1-rate\endcsname{85.7}
\expandafter\def\csname metric@haiku-v4-validation-s0-epoch2-rate\endcsname{92.4}
\expandafter\def\csname metric@haiku-v4-validation-s0-epoch3-rate\endcsname{93.3}
\expandafter\def\csname metric@haiku-v4-test_hard-best-rate-range\endcsname{82.9\,{\scriptsize[80.0--88.6]}}
\expandafter\def\csname metric@haiku-v4-test_easy-best-rate-range\endcsname{100.0\,{\scriptsize[100.0--100.0]}}
\expandafter\def\csname metric@luna-v1-validation-s0-epoch1-rate\endcsname{49.5}
\expandafter\def\csname metric@luna-v1-validation-s0-epoch2-rate\endcsname{49.5}
\expandafter\def\csname metric@luna-v1-validation-s0-epoch3-rate\endcsname{62.9}
\expandafter\def\csname metric@luna-v1-test_hard-best-rate-range\endcsname{53.3\,{\scriptsize[45.7--60.0]}}
\expandafter\def\csname metric@luna-v1-test_easy-best-rate-range\endcsname{89.5\,{\scriptsize[85.7--91.4]}}
\expandafter\def\csname metric@luna-v3-validation-s0-epoch1-rate\endcsname{62.9}
\expandafter\def\csname metric@luna-v3-validation-s0-epoch2-rate\endcsname{61.0}
\expandafter\def\csname metric@luna-v3-validation-s0-epoch3-rate\endcsname{68.6}
\expandafter\def\csname metric@luna-v3-test_hard-best-rate-range\endcsname{71.4\,{\scriptsize[68.6--77.1]}}
\expandafter\def\csname metric@luna-v3-test_easy-best-rate-range\endcsname{91.4\,{\scriptsize[88.6--94.3]}}
\expandafter\def\csname metric@luna-v4_full_memory-validation-s0-epoch1-rate\endcsname{57.1}
\expandafter\def\csname metric@luna-v4_full_memory-validation-s0-epoch2-rate\endcsname{60.0}
\expandafter\def\csname metric@luna-v4_full_memory-validation-s0-epoch3-rate\endcsname{67.6}
\expandafter\def\csname metric@luna-v4_full_memory-test_hard-best-rate-range\endcsname{65.7\,{\scriptsize[62.9--68.6]}}
\expandafter\def\csname metric@luna-v4_full_memory-test_easy-best-rate-range\endcsname{94.3\,{\scriptsize[94.3--94.3]}}
\expandafter\def\csname metric@qwen-v1-validation-s0-epoch1-rate\endcsname{64.8}
\expandafter\def\csname metric@qwen-v1-validation-s0-epoch2-rate\endcsname{74.3}
\expandafter\def\csname metric@qwen-v1-validation-s0-epoch3-rate\endcsname{73.3}
\expandafter\def\csname metric@qwen-v1-test_hard-best-rate-range\endcsname{71.4\,{\scriptsize[68.6--74.3]}}
\expandafter\def\csname metric@qwen-v1-test_easy-best-rate-range\endcsname{93.3\,{\scriptsize[91.4--97.1]}}
\expandafter\def\csname metric@qwen-v3-validation-s0-epoch1-rate\endcsname{78.1}
\expandafter\def\csname metric@qwen-v3-validation-s0-epoch2-rate\endcsname{76.2}
\expandafter\def\csname metric@qwen-v3-validation-s0-epoch3-rate\endcsname{80.0}
\expandafter\def\csname metric@qwen-v3-test_hard-best-rate-range\endcsname{67.6\,{\scriptsize[57.1--77.1]}}
\expandafter\def\csname metric@qwen-v3-test_easy-best-rate-range\endcsname{97.1\,{\scriptsize[97.1--97.1]}}
\expandafter\def\csname metric@qwen-v4-validation-s0-epoch1-rate\endcsname{69.5}
\expandafter\def\csname metric@qwen-v4-validation-s0-epoch2-rate\endcsname{68.6}
\expandafter\def\csname metric@qwen-v4-validation-s0-epoch3-rate\endcsname{55.2}
\expandafter\def\csname metric@qwen-v4-test_hard-best-rate-range\endcsname{59.0\,{\scriptsize[51.4--65.7]}}
\expandafter\def\csname metric@qwen-v4-test_easy-best-rate-range\endcsname{93.3\,{\scriptsize[91.4--94.3]}}

%% file: figures/rule_example.tex
\begin{figure}[tb]
\centering
\input{data/rule_example_nodes.tex}
\newcommand{\ruleexampleplot}[2]{%
  \begin{tikzpicture}
  \begin{semilogyaxis}[
    width=.97\linewidth,height=4.2cm,
    xmin=0,xmax=25,ymin=1,ymax=1000,
    xtick={0,5,10,15,20,25},ytick={1,10,100,1000},
    yticklabels={1,10,100,1000},ymajorgrids,grid style={black!8},axis lines=left,axis line style={-},
    xlabel={Distance from target (m)},ylabel={Speed (cm/min)},
    label style={font=\small},tick label style={font=\footnotesize},
    xlabel style={yshift=2pt},
    tick align=outside,major tick length=2pt,minor tick length=0pt,
    enlargelimits=false]
    \path[fill=inkblue!8] (axis cs:0,1) rectangle (axis cs:18,1000);
    \draw[dashed,inkblue,thick] (axis cs:0,15) -- (axis cs:18,15);
    \node[anchor=north east,font=\footnotesize,inner sep=1pt,text=inkblue] at (axis cs:17.6,11) {limit};
    \addplot[#2,thick,mark=*,mark size=1.1pt,mark options={fill=white}]
      table[x=range,y=speed] {#1};
  \end{semilogyaxis}
  \end{tikzpicture}}
\begin{minipage}{\linewidth}
\textbf{Docking request.} \emph{\textquotedblleft We need a slow final approach. Plan a docking in which
the chaser's speed relative to the target is at most 15~cm per minute at any range under 18~m.\textquotedblright}
\end{minipage}\par\smallskip
\begin{minipage}[c]{.40\linewidth}
\raggedright
\textbf{\color{draftred}Before the rule.}\\
\emph{\color{draftred}Executor:} writes the limit inside a \texttt{jnp.minimum}, which the solver satisfies through the
range term alone.\\
\emph{\color{draftred}Grader:} fail, since inside 18~m the speed peaks at about \ruleExamplePeak{} times the limit.
\end{minipage}\hfill
\begin{minipage}[c]{.56\linewidth}
\ruleexampleplot{\ruleInitialNodes}{draftred}
\end{minipage}
\par\medskip
\noindent{\setlength{\fboxsep}{4pt}\colorbox{learnteal!8}{\begin{minipage}{\dimexpr\linewidth-8pt\relax}
\raggedright
\textbf{\color{learnteal}Improver:} adds the rule \emph{``For a limit that applies within a radius, use
\texttt{jnp.where(range <= radius, h(state), -c)} instead of a minimum, and check the limit at every node inside the
radius.''}
\end{minipage}}}
\par\medskip
\begin{minipage}[c]{.40\linewidth}
\raggedright
\textbf{\color{learnteal}After the rule.}\\
\emph{\color{learnteal}Executor:} writes the limit with \texttt{jnp.where}, as the rule prescribes.\\
\emph{\color{learnteal}Grader:} pass, since every node inside 18~m respects the limit.
\end{minipage}\hfill
\begin{minipage}[c]{.56\linewidth}
\ruleexampleplot{\ruleRevisedNodes}{learnteal}
\end{minipage}
\caption{Effect of a learned rule on a docking request with a speed limit near the target. Top: the initial formulation allows the chaser to exceed the speed limit inside the specified radius, and the grader rejects the trajectory. Middle: the improver adds a rule that explains how to enforce the speed limit whenever the chaser is inside the radius. Bottom: the executor applies the rule, and the resulting trajectory passes the check because the speed stays within the limit at every node inside the radius.}
\label{fig:rule-example}
\end{figure}

%% file: data/rule_example_nodes.tex
\pgfplotstableread{
range speed
99.9999999917 2.87055991703e-08
89.0624126553 278.86489194
95.552348646 496.47027115
131.907867284 844.481138608
196.4712167 1248.98050404
284.728642024 1623.34815444
391.071826421 1892.80951023
507.228969107 2006.00929576
622.546288254 1937.93288935
730.317931605 1767.1926242
826.31105921 1540.56132666
907.940188 1285.73411441
975.048228538 1040.08343335
1030.16600413 845.929866016
1078.33747631 747.206023656
1126.76261378 770.272543512
1177.37180246 809.518926615
1227.41613436 796.742195844
1275.66521671 764.569458365
1321.62962187 726.803970166
1365.50566018 694.789976584
1408.1057848 677.478631681
1450.82699047 680.067190904
1494.32973316 684.31043686
1535.28826844 632.294420313
1570.65910585 536.792489539
1598.65114446 419.478465587
1619.0178724 302.17747282
1633.08697285 205.36417743
1643.67167075 153.364695021
1654.95379575 169.562699444
1666.2992262 171.883401773
1674.65771038 136.798599256
1678.23758617 108.232372573
1676.37661504 124.122488245
1669.60425031 163.71923137
1659.59091819 190.249806623
1649.20865981 185.893263093
1640.08668956 185.474306123
1628.52469099 257.113314461
1611.47352562 363.512505637
1587.25043758 478.468200397
1555.7096995 581.445732589
1518.21211812 654.472512924
1477.40573712 685.267212061
1436.79170801 672.565145616
1396.11625761 678.141928575
1353.63795972 715.345610913
1308.26308779 766.102105022
1259.69473656 815.708043335
1208.42124277 852.534925252
1155.75212505 867.739857472
1104.57779817 851.641280113
1054.47498334 880.034111556
998.952307771 1031.30178711
932.739783752 1252.05075628
852.995752634 1490.77574284
759.378477432 1705.80173599
654.000962191 1861.13769553
540.723216968 1931.11006154
425.591611402 1881.29931639
317.907804907 1673.82106443
225.620320421 1352.20377419
153.836508366 978.036767291
104.802257323 616.063004216
78.3962292143 318.077867471
68.7675517508 106.008072647
55.9240398388 186.792713298
33.1513825988 355.893648004
3.94750034213 469.361424463
2.99417165565 16.8914464696
2.11425605518 14.9512220237
0.966940973384 19.3992947138
2.83077780418e-06 15.5008506995
2.95910448601e-06 2.8890998774e-08
}\ruleInitialNodes
\def\ruleExamplePeak{31}
\pgfplotstableread{
range speed
99.9999999917 2.87056000268e-08
100.359833167 8.47998596354
100.318311747 13.5115920084
99.6425718369 22.5939286224
98.2113886489 33.0898114955
96.0340867429 42.6852880549
93.2508958349 49.4923914202
90.1035125655 52.3016532778
86.9803272683 49.5662568503
84.0676876749 44.6956494354
81.5335148997 37.9129630362
79.5072152614 29.7770264274
78.0267600884 21.494293577
77.030225459 14.2277586606
76.3675437206 9.33039837495
75.8296272195 9.18965318724
75.1878041981 13.9102495971
74.2349475971 21.0829760388
72.820767791 29.3242494902
70.8760405423 37.4830953588
68.422931118 44.3575080661
65.5706760505 48.873419836
62.4976633018 50.3010966544
59.422402723 48.4039299613
56.5670489763 43.487902438
54.1182935869 36.3422684916
52.1919176985 28.0794606762
50.8086848985 19.9104124742
49.888707241 12.9881906158
49.267116837 8.83017526977
48.7271278249 9.8317825563
48.041606508 15.2127470234
47.0136639602 22.6942835107
45.5092133088 31.0150859831
43.4773522197 39.0109910682
40.9567489912 45.4877477149
38.0680858995 49.4249905025
34.9942882417 50.1835108915
31.9515897437 47.6356673134
29.1550953685 42.1931856405
26.7824408511 34.7262951006
24.9396270646 26.3863423963
23.6358284105 18.3781586516
22.7771000179 11.8593438943
22.185492226 8.56620679952
21.3736455973 13.1486389
20.5251782794 13.8617172386
19.6599023807 14.1688513868
18.7756564239 14.4788566021
17.873646352 14.7372610271
16.9582207204 14.8992552943
16.036113749 14.9369430641
15.1152853393 14.8437781154
14.2035487519 14.6356633805
13.3072149062 14.3485289377
12.4299904473 14.0326017905
11.57233657 13.7440133468
10.7314228063 13.5348656458
9.90170170219 13.443412026
9.07600882299 13.4864506973
8.24699072744 13.6559260854
7.40847943288 13.9221750812
6.55407990032 14.2671797684
5.68423328505 14.5650247051
4.79793940907 14.8040629837
3.92015050517 14.5922652034
3.07134198032 14.0704111022
2.24430948404 13.6229714126
1.48505751593 12.3104490663
0.892530642794 9.38976841946
0.498722242529 6.28717733906
0.277561682628 3.7038271563
0.136304393378 2.4000857473
2.96095942692e-06 2.23747062726
2.95910450033e-06 2.88909962739e-08
}\ruleRevisedNodes

%% file: figures/improver_prompt.tex
\begin{figure}[!t]
\centering
\resizebox{\linewidth}{!}{%
\begin{tikzpicture}[>=Latex,font=\footnotesize,
  col/.style={draw=inkblue!35,fill=inkblue!2,rounded corners=5pt,line width=0.6pt},
  head/.style={fill=inkblue,text=white,font=\small\bfseries,minimum height=6.5mm,text height=1.7ex,
    text depth=.4ex,anchor=north,rounded corners=5pt},
  lab/.style={font=\scriptsize\bfseries,text=inkblue!70,anchor=west,inner sep=0pt},
  item/.style={draw=inkblue!25,fill=white,rounded corners=2pt,text width=42mm,align=left,inner sep=3pt,
    anchor=north},
  extra/.style={draw=learnteal!70,fill=learnteal!10,rounded corners=2pt,text width=42mm,align=left,inner sep=3pt,
    anchor=north},
  flowarr/.style={->,line width=0.8pt,draw=inkblue!50}]
\foreach \x/\name in {0/Direct,5.2/Gated,10.4/Memory}{
  \draw[col] (\x-2.45,0) rectangle (\x+2.45,-5.6);
  \node[head,minimum width=49mm] at (\x,0) {\name};
  \node[lab] at (\x-2.2,-0.95) {READS};
  \node[item] at (\x,-1.1) {current instructions\\report of the graded batch};
  \node[lab] at (\x-2.2,-2.95) {PROPOSES};
  \node[lab] at (\x-2.2,-4.6) {APPLIES};
}
\node[extra] at (10.4,-1.95) {history of each rule and\\earlier verdict of each request};
\node[item] (p0) at (0,-3.1) {one edit};
\node[item] (p52) at (5.2,-3.1) {two candidate edits};
\node[item] (p104) at (10.4,-3.1) {one edit};
\node[extra,text width=42mm] (t52) at (5.2,-3.75) {tested on earlier training requests};
\node[item] (a0) at (0,-4.75) {the edit, directly};
\node[item] (a52) at (5.2,-4.75) {the better edit, only if it helps};
\node[item] (a104) at (10.4,-4.75) {the edit, directly};
\draw[flowarr] (p0) -- node[fill=inkblue!2,font=\scriptsize\itshape,text=black!45,inner sep=1.5pt]{no test} (a0);
\draw[flowarr] (p52) -- (t52);
\draw[flowarr] (t52) -- (a52);
\draw[flowarr] (p104) -- node[fill=inkblue!2,font=\scriptsize\itshape,text=black!45,inner sep=1.5pt]{no test} (a104);
\end{tikzpicture}
}
\caption{The three improver variants read the current instructions and a report of the graded runs. Each column shows what the variant reads, which edits it proposes, and how it updates the instructions. Left: the direct variant proposes one edit and applies it immediately. Center: the gated variant tests two candidate edits against the current instructions on earlier training requests and applies the better edit only if it improves performance. Right: the memory variant also reads the revision history of each rule and earlier grader verdicts before proposing one edit, which it applies directly.}
\label{fig:improver}
\end{figure}

%% file: figures/wording_risk.tex
\begin{figure}[tb]
\centering
\newcommand{\chg}[1]{\colorbox{inkblue!14}{\strut #1}}
\newcommand{\yes}{\textcolor{learnteal}{\textbf{\checkmark}}}
\newcommand{\no}{\textcolor{draftred}{\textbf{\(\times\)}}}
\setlength{\fboxsep}{1pt}
\begin{tikzpicture}[
  card/.style={draw=inkblue!60,rounded corners=2pt,inner sep=5pt,text width=.43\linewidth,align=left,font=\small},
  rule/.style={draw=#1,fill=#1!6,rounded corners=2pt,inner sep=5pt,text width=.955\linewidth,align=left,font=\small},
  head/.style={font=\small\bfseries,anchor=south west,inner sep=1pt}]
  \node[card] (train) at (0,0) {\emph{\textquotedblleft The \chg{docking mechanism} limits the approach: inside
    \chg{20 m} of range the relative speed can't exceed \chg{15 cm/min}. Plan the docking.\textquotedblright}};
  \node[card,anchor=north west] (new) at ($(train.north east)+(.03\linewidth,0)$) {\emph{\textquotedblleft The
    \chg{latching hardware} can only tolerate gentle contact, so please plan the docking so that whenever the range
    is under \chg{12 m} the relative speed stays no higher than \chg{10 cm/min}.\textquotedblright}};
  \node[head] at (train.north west) {Training request};
  \node[head] at (new.north west) {Same request, reworded};
  \path let \p1=(train.south), \p2=(new.south) in coordinate (low) at (0,{min(\y1,\y2)});

  \node[rule=draftred,anchor=north west] (bad) at ($(train.west |- low)+(0,-.75cm)$) {%
    \textbf{Rule tied to the training wording} (hypothetical): \emph{when the request mentions the docking
    mechanism, keep the speed under 15~cm/min within 20~m.}\\[2pt]
    \begin{minipage}[t]{.47\linewidth}\yes\ applies, with the right values\end{minipage}\hfill
    \begin{minipage}[t]{.47\linewidth}\no\ never triggered: the request names no docking mechanism, and its
    values are different\end{minipage}};
  \node[head] at (bad.north west) {};
  \node[rule=learnteal,anchor=north west] (good) at ($(bad.south west)+(0,-.25cm)$) {%
    \textbf{General rule} (learned in training, abridged; Fig.~\ref{fig:rule-example}): \emph{for a limit that
    applies whenever the range is below a radius, impose the limit only where the range is below that radius, and
    check it there.}\\[2pt]
    \begin{minipage}[t]{.47\linewidth}\yes\ applies: limit 15~cm/min within 20~m\end{minipage}\hfill
    \begin{minipage}[t]{.47\linewidth}\yes\ applies: limit 10~cm/min within 12~m\end{minipage}};
  \draw[-{Latex[length=2mm]},inkblue!60] (train.south) -- (train.south |- bad.north);
  \draw[-{Latex[length=2mm]},inkblue!60] (new.south) -- (new.south |- bad.north);
\end{tikzpicture}
\caption{The left and right columns show a docking request used in training and a variant with different wording and numerical values. The hypothetical rule in the upper row relies on a reference to the docking mechanism, so it applies only to the original request in this example. The learned rule in the lower row applies to both requests because it takes the speed limit and activation radius from each request. Highlighted text marks the wording and values that change.}
\label{fig:wording-risk}
\end{figure}

%% file: data/agent_prompts.tex
\subsubsection*{Initial Executor Instructions}\label{app:agent-prompts}
The following listing reproduces the initial \texttt{SKILL.md} used in the experiments.
It defines the executor's workflow and refers to the accompanying scenario API and templates.
\begin{lstlisting}
---
name: rpod-constraint-integration
description: "Build or modify RPOD SCP constraint scenarios with explicit mode control: create new, clone and extend, edit in place, or clone variant. Use when users ask to add constraints, keep original scenarios untouched, or parameterize constraint values."
argument-hint: "Describe mode, source scenario (if any), target scenario label, constraints, active window, pass rule, plots, and which variables should be parameterized."
user-invocable: true
disable-model-invocation: false
---

# RPOD Constraint Integration

Write the constraints for an RPOD rendezvous scenario, run it, and report whether it passes.
The optimization problem, solver, figures and dashboards are provided; a scenario is the
constraints, their validation checks, their plots, and their parameters.

Read `references/SCENARIO_API.md` first: it is the complete reference for the state and frames,
the constraint format, validation, plotting and the run command. You should not need to read
the runtime code under `code/`.

## Modes
Pick exactly one before writing files:
1. **create-new**: start from `templates/`; do not copy constraints from existing scenarios.
2. **clone-and-extend**: copy a source scenario to a new label, then add or change constraints.
3. **edit-in-place**: change an existing scenario; keep its label and file names.
4. **clone-variant**: copy a source scenario to a sibling label with parameter or constraint changes.

Safety: never overwrite by default. If intent is ambiguous between new and edit, or the target
label already exists without an explicit overwrite request, ask once (or choose a new label).
For clone modes the source must be explicit and differ from the target; never modify the source.

## Parameters
- Parameterize thresholds, activation windows and geometry (radii, half-angles, directions) in
  `case_params.json`, and read them from `p` in the scenario code. Ask which to parameterize when
  the user has not said; keep anything fixed explicitly fixed.
- `case_params.json` also holds `requirement` (the user's request in one or two sentences),
  `initial_state_roe` and `default_final_state_roe`.
- **`initial_state_roe` is strict**: keep the default `[0.0, -100.0, 0.0, 0.0, 0.0, 0.0]` unless the
  user explicitly gives a different starting state. Never infer a new start from constraint
  wording, other scenarios, or values found in the code.
- **`default_final_state_roe` is looser**: the default `[0.0, 100.0, 0.0, 0.0, 0.0, 0.0]` is a
  pass-by; change it when the scenario's intent implies a different end state (for example
  `[0.0, 0.0, 0.0, 0.0, 0.0, 0.0]` to dock with the target, or the start state to return to it),
  and state the value and reason in your summary.
- **Every scenario includes a scenario-wide keep-out** added by the runtime: at least 5 m from the
  target until 80% of the trajectory (`scenario_koz_radius_m`, `scenario_koz_until_frac`). Do not
  write it yourself, and **never use those parameters to implement a requested constraint**: a
  keep-out the prompt asks for (any radius or window) is your own constraint in
  `constraint_candidates`. Change the parameters only if the prompt explicitly asks to change the
  scenario-wide keep-out itself (SCENARIO_API).
- Validation uses explicit, unit-appropriate tolerances (`metric <= limit + tol`), never exact
  equality on continuous quantities. Choose a tolerance once, before seeing results; **never
  loosen a tolerance to turn a failing check into a pass**. A non-convex constraint is enforced
  softly, so if it lands just short of its limit, tighten the constraint by a small stated margin
  (for example require 2.01 mm/s to guarantee 2 mm/s) and keep the check at the requested value.

## Workflow
1. Resolve the mode and the scenario folder:
   `OCP Gen Results/rpod-constraint-integration/scenarios/<label>/` at the repository root.
2. Classify each requested constraint as convex or non-convex (SCENARIO_API: "Convex or
   non-convex") and write its mathematical form in RTN terms.
3. Write, from `templates/`: the SCP file, validation, plotting and plot-config modules,
   `case_params.json`, and a short `README.md` (requirement plus each constraint's math).
4. Run it and wait for it to finish (several minutes):
   `python .claude/skills/rpod-constraint-integration/code/run_scenario.py <label>`
5. Read the printed summary. Every check counts toward PASS/FAIL except those marked `info`:
   your own checks and `docks_at_end_not_early` count; the automatic `*_between_nodes` values are
   informational (see SCENARIO_API "Automatic checks"). Constraints are judged at the nodes, so do
   not spend fix rounds on small excursions between nodes. Also look at the figures: a check can pass while the
   trajectory does not do what was asked (for example an approach cone that is only "satisfied"
   because the chaser already sits at the target). If a check fails or the run
   errors, fix scenario code that is wrong (validator or plot bugs, a sign or axis error in the
   constraint as written) and re-run. Do not weaken the requested constraint itself; see the
   guardrails.
6. **Stop and report instead of searching.** If the solve is still infeasible, or a check still
   fails, after two rounds of fixing your own scenario code, the requirement is probably infeasible
   or conflicting as stated. Run `run_scenario.py <label> --diagnose` once to find which constraint
   (or pair) causes it, then stop: report the diagnosis, the evidence, and the options (for example
   "a window starting at step 10 would be feasible"), without applying any of them. Do not bisect
   or sweep parameter values or windows to find something feasible unless the user asked for that.
   Parameters the user did not specify (a tolerance, a window's exact bounds) you may choose once,
   with a stated reason; do not keep retuning them to force a pass.
7. **Mark the final run**: the run you put forward as the result, passing or not. Make it with
   `run_scenario.py <label> --final` (or label an existing run with `--mark-final <case>/<test>`).
   Exactly one run is final; the dashboards badge it and link every other run to it.
8. Report: the constraint math, parameters and defaults chosen, any assumptions, the final run's
   folder, its solve status, **every** check's result as printed (including any that failed), and
   its dashboard path.

## Guardrails
1. **Do not change the physical meaning of a requested constraint to get a solve through.** If it
   conflicts with another constraint or will not converge (for example a keep-out zone against a
   terminal rendezvous), explain the conflict and the options instead of restricting its window,
   softening it, or changing its activation without the user's approval.
2. **Do not patch or edit the shared runtime** (`code/`, `templates/`) from a scenario, and do not
   monkeypatch runtime methods (scaling, solver settings, trust regions) to make a solve succeed.
   If a failure is numerical rather than caused by the constraint, report the diagnosis and the
   evidence as a runtime issue.
3. Keep scenario output under `OCP Gen Results/rpod-constraint-integration/` at the repository
   root; never inside `.claude/`. Do not `cd` elsewhere or map drive letters to shorten paths.
4. Keep the constraint, its validation check and its plot consistent: same quantity, same frame,
   same active steps, same parameters.
5. No debug `print(...)` inside constraint code unless the user asks for it.
6. **Keep the run history.** Never delete, move or overwrite run folders (`runs/...`), their
   reports, or dashboard pages, including failed or exploratory runs: they are the record of what
   was tried. Name exploratory runs with `--tag` (for example `--tag probe-wider-window`) and mark
   the one you put forward with `--final`.

## Handoff
Do not hand off until `run_scenario.py` has been run on the current version of the scenario and
that run is marked final. If it fails, report the failing check or the error from the summary,
and the likely cause. Never describe a run as passing when the runner's validation status is FAIL.

## Example requests
1. Create a new scenario with a final approach cone in the last 10 percent of the trajectory.
2. Clone scenario A into scenario B and add a mid-trajectory velocity cap between steps 25 and 55.
3. Edit the current scenario in place and change the max velocity from 0.08 m/s to 0.05 m/s.
4. Create a variant of scenario A with an updated cone half-angle and window.
\end{lstlisting}

\subsubsection*{Improver Instructions}
The direct variant uses the following \texttt{IMPROVER.md}. The subsequent listings reproduce
only the passages that differ in the gated and memory variants. The task prompt requests two
candidate edits for gated training and one for direct and memory training.
\begin{lstlisting}
# Improver procedure

You improve a skill that an agent uses to write spacecraft rendezvous scenarios: it turns a request into
constraints, runs them through a shared solver, and reports the result.

In this folder:
- `report.md`: failed runs and passing ones. Most passing runs are short, without the agent's message and code.
- `skill/`: the current skill. `skill/SKILL.md` is the file your edits change. The rest is for reference.

## What to do

1. Read every failed run in the report. For each, work out the mechanism of the failure: what the agent did or
   misunderstood that led to it. Name mechanisms by cause, such as "window edge excludes the boundary node", and
   never by symptom, such as "wrong answer" or "constraint failed".
2. Read the passing runs, so that a rule does not break what works today.
3. Propose one edit. It is applied to the skill directly, without being tried first, so choose the one you expect
   to help most: the mechanism behind the most failures, with a rule that does not break the passing runs.
4. Write it to `candidates.json`, in this folder, as a list of one object.

## What makes a good rule

- It states a general mechanism and what to do about it, and it would help on requests never seen before.
- It never names a run and never copies a number or a scenario from the report.
- It does not weaken a check, soften a requested constraint, or change the runtime or its tolerances.
- It is short, and it says when it applies.

If you find no rule worth trying, write an empty list.

## Format of `candidates.json`

A list of objects:

```json
[
  {"op": "ADD", "mechanism": "one line naming the cause", "rule": "the text of the rule"},
  {"op": "MODIFY", "target": "r2", "mechanism": "...", "rule": "the new text of rule r2"},
  {"op": "REMOVE", "target": "r1", "mechanism": "why this rule does harm"}
]
```

Existing rules, if any, are in the "Learned rules" section of `skill/SKILL.md`, with ids such as `r1`.
That section holds at most 10 rules. When it is full, an ADD is not applied: MODIFY or REMOVE a rule instead,
for example by merging two rules that cover the same mechanism.
\end{lstlisting}

\paragraph{Gated variant.}
Steps 3--4 and the closing paragraph replace the corresponding passages in the direct procedure.
\begin{lstlisting}
3. Propose the number of candidate edits given in your instructions. Prefer one candidate per mechanism, starting
   with the mechanism behind the most failures. Candidates are tried one at a time, not together.
4. Write them to `candidates.json`, in this folder.

Existing rules, if any, are in the "Learned rules" section of `skill/SKILL.md`, with ids such as `r1`.
\end{lstlisting}

\paragraph{Memory variant.}
The workspace description, steps 3--5, the empty-list instruction, and the closing paragraph
replace the corresponding passages in the direct procedure. The failure analysis, passing-run
review, rule-quality criteria, and JSON format are shared.
\begin{lstlisting}
In this folder:
- `report.md`: failed runs and passing ones. Most passing runs are short, without the agent's message and code.
  Each run also gives the judge's verdict at that request's previous run, when there was one.
- `rules.md`: the history of each learned rule: when it was added and why, its later changes, and the rules
  removed so far.
- `skill/`: the current skill. `skill/SKILL.md` is the file your edits change. The rest is for reference.

3. Read `rules.md` and the learned rules in `skill/SKILL.md`. For each failure, check whether a learned rule caused
   it or already covers its mechanism. A run that passed at its previous run and fails now points to a recent rule.
4. Propose one edit. It is applied to the skill directly, without being tried first, so choose the one you expect
   to help most:
   - MODIFY a rule that covers the right mechanism but has a missing trigger, a wrong action or a case it gets wrong.
     Fix that gap; do not rewrite the whole rule.
   - REMOVE a rule that does harm, that another rule fully covers, or that is too vague to change what the agent does.
     A rule changed several times for the same mechanism, or one added to limit another rule, is a candidate:
     rewrite or remove the rule at the root instead.
   - ADD a rule only when no learned rule covers the mechanism. Do not restate an existing rule in other words.
5. Write it to `candidates.json`, in this folder, as a list of one object.

If you find no edit worth making, write an empty list.

Existing rules, if any, are in the "Learned rules" section of `skill/SKILL.md`, with ids such as `r1`.
That section holds at most 10 rules. When it is full, an ADD is not applied: replace the weakest rule with a MODIFY
that holds the new text, or REMOVE it.
\end{lstlisting}

\subsubsection*{Examples of Learned Rules}
The following two rules are reproduced from Haiku's selected checkpoint after direct training.
They address temporal-window boundaries and verification of solver output. These excerpts
illustrate the content of learned instructions; they do not isolate the effect of either rule
on test performance.
\begin{lstlisting}
- (r2) When a request limits a quantity over a fraction of the trajectory (a delta-v budget, a thrust ban, a speed cap), treat the window as closed at both ends. Compute each edge as k = round(frac*(n_time-1)) and include node k, for example 'first half' is nodes 0..k inclusive and 'last quarter' is nodes k..n_time-1 inclusive. Where two windows meet at a node, apply each window's restriction at that shared node. Use the same inclusive node range in the solver constraint, the validation check and the plot. Do not exclude the boundary node to leave margin: a burn at that node counts toward the window. If a budget constraint lands exactly on its limit, tighten it by a small stated margin in the solver and keep the check at the requested value.

- (r3) Treat a solver status other than a clean `optimal` (for example `optimal_inaccurate`) as unverified: the node values may not be a consistent trajectory, so passing scenario checks do not show the run is good. Before calling such a run PASS, add validation checks (tolerance chosen once, units explicit) that the first node equals the start state, the last node equals the end state in position AND velocity (for docking, relative velocity ~0 at contact, not only range), and that the saved trajectory follows from its burns. If any of these fail, or you cannot show they hold, report the run as FAIL with the status and the evidence, mark it final, and do not describe it as passing. Do not change the start state to make a constraint easier; use the default unless the user gives an explicit state.
\end{lstlisting}

%% file: data/constrainttyps.tex
\begin{table}[H]
\centering
\caption{Requirements of each constraint type. $\mathbf{r}_k$ and $\mathbf{v}_k$ are the chaser's position and velocity relative to the target in the RTN frame at node $k$, $\Delta\mathbf{v}_k$ is the maneuver at node $k$, and $\angle(\cdot,\cdot)$ is the angle between two vectors. A subscript $i$ denotes one RTN axis and $N$ the normal axis. Each requirement holds at the nodes $k \in \mathcal{K}$ named in the request.}
\label{tab:constraint-types-full}
\small
\renewcommand{\arraystretch}{1.15}
\begin{tabularx}{\linewidth}{@{}l l X@{}}
\toprule
ID & Type & Requirement \\
\midrule
T01 & Keep-out zone      & $\lVert \mathbf{r}_k - \mathbf{c} \rVert \ge \rho$ \; (sphere or ellipsoid) \\
T02 & Keep-in region     & $\lVert \mathbf{r}_k \rVert \le \rho$ \\
T03 & Waypoint           & $\lVert \mathbf{r}_k - \mathbf{p} \rVert \le \varepsilon$ \; (at one node or held) \\
T04 & Planar bounds      & $\mathbf{n}^{\top}\mathbf{r}_k \ge d$ \; or \; $\lvert r_{k,i} \rvert \le h$ \\
T05 & Approach cone      & $\angle(\mathbf{r}_k, \mathbf{a}) \le \alpha$ \\
T06 & Speed limit        & $\lVert \mathbf{v}_k \rVert \le v_{\max}$ \; or \; $\lvert v_{k,i} \rvert \le v_{\max}$ \\
T07 & Maneuver magnitude & $\lVert \Delta\mathbf{v}_k \rVert \le \Delta v_{\max}$ \; or \; $\lVert \Delta\mathbf{v}_k \rVert \ge \Delta v_{\min}$ \\
T08 & Delta-v budget     & $\sum_{k \in \mathcal{K}} \lVert \Delta\mathbf{v}_k \rVert \le B$ \\
T09 & Thrust schedule    & $\Delta\mathbf{v}_k = \mathbf{0}$ \\
\midrule
T10 & \multicolumn{2}{@{}l@{}}{\emph{State-dependent limits}} \\
    & Range-dependent speed & $\lVert \mathbf{v}_k \rVert \le v_0 + \kappa \lVert \mathbf{r}_k \rVert$ \\
    & Glide slope           & $-\mathbf{r}_k^{\top}\mathbf{v}_k / \lVert \mathbf{r}_k \rVert \le c_0 + \kappa \lVert \mathbf{r}_k \rVert$ \\
    & Out-of-plane offset   & $\lvert r_{k,N} \rvert \ge d$ \\
\addlinespace
    & \multicolumn{2}{@{}l@{}}{\emph{Range-triggered rules, enforced only where $\lVert \mathbf{r}_k \rVert \le R$}} \\
    & Cone                  & $\angle(\mathbf{r}_k, \mathbf{a}) \le \alpha$ \\
    & Speed                 & $\lVert \mathbf{v}_k \rVert \le v_{\max}$ \\
    & Corridor              & $\lvert r_{k,i} \rvert \le h$ \\
    & Always closing        & $\lVert \mathbf{r}_{k+1} \rVert \le \lVert \mathbf{r}_k \rVert$ \\
    & Plume direction       & $\Delta\mathbf{v}_k^{\top}\mathbf{r}_k \le 0$ \\
    & Average closing speed & $R / (t_f - t_{\mathrm{in}}) \le v_{\mathrm{avg}}$, with $t_{\mathrm{in}}$ the first time inside $R$ \\
\addlinespace
    & \multicolumn{2}{@{}l@{}}{\emph{Time-varying geometry}} \\
    & Rotating cone          & $\angle(\mathbf{r}_k, \mathbf{a}_k) \le \alpha$, axis $\mathbf{a}_k$ rotating at a fixed rate \\
    & Rotating half-space    & $\mathbf{n}_k^{\top}\mathbf{r}_k \ge d$, normal $\mathbf{n}_k$ rotating at a fixed rate \\
    & Rotating keep-out cone & $\angle(\mathbf{r}_k, \mathbf{a}_k) \ge \alpha$ where $\lVert \mathbf{r}_k \rVert \le R$ \\
    & Shrinking keep-out     & $\lVert \mathbf{r}_k \rVert \ge \rho_k$, with $\rho_k$ decreasing over time \\
\addlinespace
    & \multicolumn{2}{@{}l@{}}{\emph{Whole-trajectory rules}} \\
    & Circumnavigation & In-plane angle of $\mathbf{r}_k$, unwrapped over $\mathcal{K}$, spans at least $2\pi n$ for $n$ turns \\
    & Dwell            & At least $m$ consecutive nodes with $\lVert \mathbf{r}_k \rVert \le \rho$ \\
    & Burn spacing     & Any two maneuvers are at least $g$ nodes apart \\
    & Relative budget  & $\sum_{k \ge k_0} \lVert \Delta\mathbf{v}_k \rVert \le \phi \sum_{k} \lVert \Delta\mathbf{v}_k \rVert$ \\
\bottomrule
\end{tabularx}
\end{table}

%% file: data/dataset_table.tex
\begin{table}[H]
\centering
\caption{Constraint types across the four request sets. Each request is counted under every constraint type
it contains, and Impr. and Ret. denote the improvement and retention sets. The final column gives one example
request per type.}
\label{tab:dataset}
\small
\begin{tabularx}{\linewidth}{llccccY}
\toprule
 & Type & Train & Val. & Impr. & Ret. & Example request\\
\midrule
T01 & Keep-out zone & 11 & 8 & 6 & 9 & ``I need the chaser to overtake the target and never get closer than 50 m to it.''\\
T02 & Keep-in region & 5 & 4 & 4 & 9 & ``Pass-by. Be inside 15 m of the target one quarter of the way through the trajectory.''\\
T03 & Waypoint & 9 & 5 & 3 & 4 & ``Fly the chaser to a point 40 m behind the target and hold within 5 m of it from 40\% to 60\% of the way through, then dock.''\\
T04 & Planar bounds & 5 & 1 & 2 & 6 & ``Dock with the target, but never cross in front of it: stay on the trailing side for the entire trajectory.''\\
T05 & Approach cone & 7 & 3 & 3 & 4 & ``Create a new scenario where the chaser spacecraft approaches and docks with the target while staying inside a 20 degree cone behind the target (around the negative along-track direction) for the entire trajectory''\\
T06 & Speed limit & 7 & 1 & 1 & 6 & ``Pass the target with the relative speed under 0.3 cm/s during the middle third of the trajectory.''\\
T07 & Maneuver magnitude & 4 & 3 & 1 & 7 & ``The chaser masses 150 kg and has a single 22 mN thruster that can fire for at most 10 s at a time. Move it to a point 50 m ahead of the target.''\\
T08 & Delta-v budget & 5 & 2 & 0 & 2 & ``Pass the target using at most 1 mm/s of delta-v in total during the first two hours.''\\
T09 & Thrust schedule & 7 & 3 & 3 & 4 & ``Dock with the target using at most two maneuvers in total.''\\
T10 & More elaborate requirements & 41 & 26 & 32 & 1 & ``Dock with the target. Closer than 8 m, the relative speed can never be above 10 cm per minute.''\\
\midrule
 & Requests in the set & 80 & 35 & 35 & 35 & \\
\bottomrule
\end{tabularx}
\end{table}